\documentclass[11pt,twoside]{article}
\usepackage{lmodern,microtype}
\usepackage{amsmath,amssymb,amsthm,mathtools,booktabs,array}
\let\originalproof\proof
\let\endoriginalproof\endproof
\usepackage[preprint]{jmlr2e}
\let\proof\originalproof
\let\endproof\endoriginalproof

\usepackage{placeins,xurl,lastpage}
\newcommand{\E}{\mathbb E}
\newcommand{\Pp}{\mathbb P}
\newcommand{\Var}{\operatorname{Var}}
\newcommand{\TV}{\operatorname{TV}}
\newcommand{\KL}{\operatorname{KL}}
\newcommand{\osc}{\operatorname{osc}}
\newcommand{\ind}{\mathbf 1}
\newcommand{\clip}{\operatorname{clip}}
\newcommand{\Lap}{\operatorname{Lap}}

\numberwithin{equation}{section}
\makeatletter
\let\c@example\c@theorem
\makeatother

\hypersetup{
  hidelinks,
  pdftitle={Optimal Private Learning and Prediction from Representations},
  pdfauthor={Mohit Kumar and Somayeh Kargaran}
}
\jmlrheading{}{2026}{1--\pageref{LastPage}}{}{}{}{Mohit Kumar and Somayeh Kargaran}
\ShortHeadings{Private Learning and Prediction}{Kumar and Kargaran}
\firstpageno{1}
\title{Optimal Private Learning and Prediction from Representations}
\author{\name Mohit Kumar \email mohit.kumar@uni-rostock.de\\
\addr University of Rostock, Rostock, Germany\\
Software Competence Center Hagenberg, Hagenberg, Austria
\AND
\name Somayeh Kargaran \email somayeh.kargaran@scch.at\\
\addr Software Competence Center Hagenberg, Hagenberg, Austria}
\begin{document}
\maketitle
\begin{abstract}%
We study which information representations must retain for optimal private prediction and how accurately predictors can be learned from private data. Summarizing representations can reduce sample requirements but may increase prediction error. Existing work lacks sharp error bounds for summarization and learning under separate training and prediction privacy budgets. We consider bounded scalar regression with a fixed public encoder, pure central differential privacy for complete training records, and pure local differential privacy for new inputs. We compare minimum expected squared errors using the original representation and its deterministic summary. Each error is minimized over the input randomization mechanism and decoder under the same local privacy budget. We identify summaries that preserve the original minimum error. We bound the worst-case prediction error added by summarization using mean squared reconstruction error of the conditional target mean. For representations with finitely many possible values (at least four), we bound the smallest worst-case expected gap between a learned predictor’s error and the optimal private error for a known distribution. For local privacy budgets at most $\log 4$, the upper and lower bounds differ only by universal constant factors. These results quantify prediction accuracy and sample requirements for learning from summaries of representations.
\end{abstract}

\section{Introduction} \label{intro:section}

A representation specifies the information available for prediction. Information
that improves prediction without privacy constraints may not reduce the minimum
prediction error under differential privacy. A deterministic summary of the
representation can discard such information without increasing the minimum private
prediction error. For a representation with finitely many possible values,
summarization can also simplify learning by reducing the number of possible values.
We ask how much a summary can increase the minimum private prediction error, and how
accurately a private predictor can be learned from protected training records. 

We predict a scalar target $Y\in[0,1]$ under squared loss.
A public encoder $f$ is fixed independently of the training data,
and $H=f(X)$ is the representation. The learner observes $n$
independent training pairs $(H_i,Y_i)$ drawn from the joint
distribution $P$ of $(H,Y)$ and releases an input randomization
channel $\widehat Q$ and a decoder $\widehat g$. For a new input,
the channel maps $H$ to a random output $Z$, and the prediction
is $\widehat g(Z)$. The algorithm releasing
$(\widehat Q,\widehat g)$ satisfies pure $\alpha$-central
differential privacy under replacement of one complete training
record $(H_i,Y_i)$. Every released channel $\widehat Q$ satisfies
pure $\varepsilon$-local differential privacy for all possible
representation values, including those absent from the training
data. We call $\varepsilon$ the query privacy budget.
Central differential privacy protects the training records, and
local differential privacy protects the representation of each
new input. For a known joint distribution $P$,
$V_\varepsilon(P;H)$ denotes the minimum expected squared
prediction error over all predictors $(Q,g)$ whose channel $Q$
satisfies pure $\varepsilon$-local differential privacy.
For a deterministic measurable summary map $T$,
$V_\varepsilon(P;T)$ is the corresponding minimum using $T(H)$.
Both minima jointly optimize the channel and decoder under the
same local privacy budget. The increase in minimum prediction
error is
\begin{equation}
 \Delta_\varepsilon(T;P)
 =V_\varepsilon(P;T)-V_\varepsilon(P;H).
 \label{intro:eq:deficiency}
\end{equation}
We call this nonnegative difference the \emph{private-task
deficiency} of $T$. Zero deficiency means that the summary
preserves the minimum prediction error for the specified
distribution and privacy budget. During prediction, the summary
$T(H)$ is used internally, and the released output is the
channel's randomized output $Z$.

Prior work on feature learning compares the minimum prediction
risks achievable using the original inputs and using features
extracted from those inputs~\citep{vanrooyen2014,vanrooyen2015}.
For bounded scalar targets with a known distribution,
\citet{ghazi2023} characterize a mechanism that minimizes the
mean squared error between original and privatized target values
at a fixed local privacy budget. An optimal mechanism partitions
the target values into consecutive bins and applies randomized
response over the bin representatives. Related work on binary
hypothesis testing between two known distributions on a finite
input set characterizes partition mechanisms that maximize a
chosen $f$-divergence between the privatized output distributions
under a fixed local privacy budget~\citep{spr2026}.
Prior work also uses a differentially private estimate of the
marginal distribution of target values to optimize a channel for
randomizing those values~\citep{ghazi2023}. We build on these
results to quantify the largest increase in minimum private
prediction error caused by a deterministic summary and the
minimax expected excess risk of learning under both privacy
requirements.

\emph{Information preserved by a summary.} Let $M=\mathbb{E}[Y\mid H]$ be the
conditional target mean given the representation, and let $M_T=\mathbb{E}[Y\mid
T(H)]=\mathbb{E}[M\mid T(H)]$ be the conditional target mean given its summary. An optimal
private predictor can use a decoder $g^\star$ represented by a finite ordered
list of prediction values, called a {\em decoder codebook}.
The channel selects the codebook value closest to $M$ and applies
randomized response to its index. The decoder maps the resulting index $Z$ to the
prediction $g^\star(Z)$. Theorem~\ref{rep:thm:exact} expresses the private-task deficiency
as the minimum sum of two nonnegative error terms over finite decoder codebooks. For
a fixed codebook, the first term is the predictor’s expected squared error using $H$
minus $V_\varepsilon(P;H)$. The second term is the increase in prediction error when
the channel uses $M_T$ instead of $M$ to select the nearest codebook value. For
every finite \(\varepsilon>0\), deficiency is zero if and only if there is an
optimal codebook for \(H\) such that replacing \(M\) with \(M_T\) leaves the
codebook index selected before randomization unchanged with probability one. The
summary can preserve the minimum private prediction error even when
\(\mathbb{E}[(M-M_T)^2]>0\).

\emph{Optimal bounds on the error caused by summarization.}
The quantity $\E[(M-M_T)^2]$ is the minimum mean squared error in
reconstructing $M$ from the summary. For $v\ge0$, let
$\Omega_\varepsilon(v)$ be the supremum of
$\Delta_\varepsilon(T;P)$ over all joint distributions $P$ and
deterministic summaries $T(H)$ satisfying $\E[(M-M_T)^2]\le v$.
Thus $\Omega_\varepsilon(v)$ is the largest possible increase in the
minimum private prediction error when the reconstruction error is at
most $v$. Set $a=\tanh^2(\varepsilon/2)$. For
$0<\varepsilon\le\log4$, Theorem~\ref{approx:thm:modulus} gives
\begin{equation}
 \Omega_\varepsilon(v)\asymp
 \min\{a,\ a\sqrt v,\ (av)^{2/3}\},
 \qquad v\ge0.
 \label{intro:eq:modulus}
\end{equation}
The notation $\asymp$ means that the left-hand side lies between
positive constant multiples of the expression on the right, with
constants independent of $v$ and $\varepsilon$. The upper bound applies
to every distribution and summary satisfying the reconstruction
constraint. The lower bound is established by specific distributions
and summaries whose deficiency is at least a universal constant times
the expression on the right. The upper bound controls changes in the codebook index selected before randomization
when $M_T$ replaces $M$. The proof combines the deficiency formula with a bound on
the range of optimal decoder values and a bound on a weighted sum of the
probabilities that $M$ lies near the midpoints between consecutive codebook values.
These midpoints separate the regions assigned to different codebook indices. The
weights depend on the gaps between decoder values and on the randomized-response
probabilities. The argument builds on methods for
controlling prediction error near decision
boundaries~\citep{audibert2007,levrard2018} and bounds on information retained under
local privacy~\citep{asoodeh2024}.

\emph{Optimal bounds on learning error.} We next consider learning when the representation \(H\) takes values in a fixed public set. Let \(d\) denote the number of distinct values in this set, and assume \(d\ge4\). The distribution $P$
is unknown. For a learner and a distribution $P$, expected excess risk is the
learned predictor's expected squared error minus $V_\varepsilon(P;H)$. The
expectation averages over training samples, the learner's randomness, an independent
test pair, and the channel's randomized output. For each learner, we take the
supremum of this excess risk over joint distributions on the specified
representation values and targets in $[0,1]$. We then take the infimum over learners
satisfying both privacy requirements. Denote this minimax expected excess risk by
$\mathfrak R_{n,d}(\alpha,\varepsilon)$. For $n\ge1$, $d\ge4$, finite $\alpha\ge0$, and
$0\le\varepsilon\le\log4$, Theorem~\ref{learn:thm:minimax} gives
upper and lower bounds that differ only by universal constant factors.
Writing $t=n\tanh(\alpha/2)$ and
$\Gamma_a(x)=\min\{a,a\sqrt x,(ax)^{2/3}\}$, the result is
\begin{align}
 \mathfrak R_{n,d}(\alpha,\varepsilon)\asymp{}&
 \frac1n+\frac a{\sqrt n}+\Gamma_a(d/n) +\min\{1,t^{-2}\}+a\min\{1,d/t\}.
 \label{intro:eq:learning-rate}
\end{align}
The constants are independent of $n$, $d$, $\alpha$, and
$\varepsilon$. At $t=0$, the last two terms are defined as $1$
and $a$, respectively. The five terms describe distinct sources
of worst-case expected excess risk. The term $1/n$ arises from
estimating the overall target mean $\E[Y]$. The term
$a/\sqrt n$ arises from choosing between partitions of the
representation values whose private predictors have nearly
equal risks. The term $\Gamma_a(d/n)$ reflects uncertainty in
the conditional target means used to assign representation
values to groups. Training privacy adds the last two terms:
one for estimating the overall target mean and the other for
learning predictions that depend on the representation value.
The learner attaining the upper bound returns the constant
prediction $1/2$ when $n=1$ or $t<1$. Otherwise, it splits the
training records into two independent subsamples. Using the
first subsample, it privately estimates the conditional target
means and orders the representation values by these estimates.
Using the second, it privately estimates expected squared
prediction error and minimizes this estimate over consecutive
groups in the learned order and their decoder values. This
calibration step estimates the overall target mean separately
from the target sums for individual representation values, so
the privacy noise in the mean estimate does not grow with $d$.
The lower bound applies to every learner satisfying both
privacy requirements, regardless of the form of its channel
or decoder. For $0\le\varepsilon\le\log4$, an optimal private
predictor can be chosen with at most nine channel outputs.
The learner's search over ordered groups can also be restricted
to nine outputs, while still assigning each of the $d$
representation values to a group.
Proposition~\ref{learn:prop:algorithm} gives a computation bound
of $O(n+d^2\log(d+1))$ arithmetic operations and comparisons,
with $O(d^2)$ working storage. When $d\ge4$,
$0<\alpha<\infty$, and $0<\varepsilon\le\log4$ are fixed,
the minimax expected excess risk has order $n^{-1/2}$.
Equation~\eqref{intro:eq:learning-rate} also covers cases in
which $d$, $\alpha$, and $\varepsilon$ change with $n$.
The benchmark $V_\varepsilon(P;H)$ depends on $\varepsilon$:
stronger query privacy can increase this minimum prediction
error, so a smaller excess risk can accompany a larger
expected squared prediction error.

\emph{Learning from a fixed summary.} Let $T$ be a public deterministic map, fixed
independently of the training data, such that the summary $T(H)$ has $d_T\ge1$
possible values. We apply the learner to the pairs $(T(H_i),Y_i)$ and use the
learned channel on $T(H)$ during prediction. For $0\le\varepsilon\le\log4$,
Corollary~\ref{learn:cor:fixed-statistic} bounds the resulting expected excess risk
over $V_\varepsilon(P;H)$ by $\Delta_\varepsilon(T;P)$ plus $512$ times the sum on
the right-hand side of \eqref{intro:eq:learning-rate}, with $d_T$ replacing $d$. The
first term measures the increase in minimum private prediction error caused by
summarization. The second bounds the learned predictor's expected error above
$V_\varepsilon(P;T)$. The learning algorithm satisfies pure $\alpha$-central
differential privacy for the original training records. The channel that maps $H$
through $T$ to $Z$ satisfies pure $\varepsilon$-local differential privacy for all
original representation values. Selecting the summary from the same protected
training records requires additional privacy and statistical analysis.

\emph{Experiments and scope.} Section~\ref{sec:experiments} computes minimum private
prediction errors exactly for selected finite distributions. The examples show that
a summary can preserve the minimum error despite positive reconstruction error for
$M$. They also show that reoptimizing the channel and decoder for the summary can
give lower error than retaining a codebook optimal for $H$ and replacing $M$ with
$M_T$ in the index selection step. In simulations with binary targets, we compare
our learner with a baseline that estimates the joint distribution of $(H,Y)$ using a
differentially private histogram of all training records, under the same privacy
budgets as our learner. This baseline then optimizes the channel and decoder using
the estimated distribution. On the tested distribution with equally probable
representation values, the histogram baseline has lower estimated prediction error
at every tested sample size from $128$ to $16{,}384$. On the tested distribution
with unequal representation probabilities and a low target mean, rescaling the
histogram to match a separate private estimate of $\E[Y]$ lowers estimated
prediction error at $n=2048$. The comparison is with a version of the learner that
allocates the entire calibration privacy budget to the histogram. These experiments
compare performance on specific distributions; the worst-case guarantees follow from
the theoretical results. The analysis concerns one bounded scalar target under squared loss and an encoder
fixed independently of the training data. Learning the encoder or a representation
shared by several prediction tasks requires further analysis. For query privacy
budgets above $\log4$, upper and lower learning bounds that differ only by universal
constant factors also remain to be established.

\section{Problem Formulation}
\label{sec:problem}

\emph{Data and prediction.}
Let $f$ be a public measurable encoder, fixed independently of the training
data, and let $H=f(X)$ be the representation. The representation space
$\mathcal H$ is standard Borel, the target satisfies $Y\in[0,1]$, and $P$
denotes the joint distribution of $(H,Y)$. A trusted learner observes the
training sample $D=((H_i,Y_i))_{i=1}^n\sim P^n$, consisting of $n\ge1$
independent records. A randomized learning algorithm $\mathcal A$ releases
a predictor $\Theta=\mathcal A(D)$, which specifies an input randomization
channel $Q_\Theta$ and a decoder $g_\Theta$. For each released predictor
$\theta$, let $\mathcal Z_\theta$ be its standard Borel output space.
For each representation value $h$, the channel $Q_\theta(\cdot\mid h)$
specifies a probability distribution on $\mathcal Z_\theta$.
For every measurable set $B\subseteq\mathcal Z_\theta$, the probability
$Q_\theta(B\mid h)$ is a measurable function of $h$.
The decoder $g_\theta:\mathcal Z_\theta\to[0,1]$ is also measurable.
For a new pair $(H,Y)\sim P$, independent of the training sample and the
learner's randomness, the channel generates
$Z\mid(H,Y,\Theta)\sim Q_\Theta(\cdot\mid H)$ and the prediction is
$g_\Theta(Z)$. Thus the randomized output $Z$ is conditionally independent
of $Y$ given $(H,\Theta)$. For a fixed predictor $(Q,g)$ with output space
$\mathcal Z$, define its risk
as the expected squared prediction error:
\begin{equation}\label{eq:risk}
\begin{aligned}
R_P(Q,g)
&=\E_{(H,Y)\sim P}\left[
  \E_{Z\sim Q(\cdot\mid H)}
  \left[(Y-g(Z))^2\right]\right]\\
&=\E_{(H,Y)\sim P}\left[
  \int_{\mathcal Z}(Y-g(z))^2\,Q(dz\mid H)\right].
\end{aligned}
\end{equation}

\emph{Training and prediction privacy.}
The learning algorithm $\mathcal A$ must satisfy pure $\alpha$-central
differential privacy. Two training datasets are neighboring if one can
be obtained from the other by replacing one complete record $(H_i,Y_i)$.
For every such pair $D,D'$ and every measurable set $E$ of released
predictors,
\begin{equation}\label{eq:training-privacy}
 \Pp\{\mathcal A(D)\in E\}
 \le e^\alpha\Pp\{\mathcal A(D')\in E\}.
\end{equation}
The probabilities in \eqref{eq:training-privacy} are over the learning
algorithm's randomness, with $D$ and $D'$ fixed. For every predictor $\theta$ that the algorithm can release, the channel
$Q_\theta$ must satisfy pure $\varepsilon$-local differential privacy:
\begin{equation}\label{eq:query-privacy}
 Q_\theta(B\mid h)\le e^\varepsilon Q_\theta(B\mid h')
 \quad\text{for all }h,h'\in\mathcal H
 \text{ and measurable }B\subseteq\mathcal Z_\theta.
\end{equation}
This requirement includes representation values absent from the training
data or having zero probability under $P$. It applies to every realized
predictor and to each individual randomized output $Z$. The budget
$\alpha$ protects the training records through the predictor release;
the query privacy budget $\varepsilon$ protects the representation of
each new input through the release of $Z$. Privacy of any data used to
train the fixed encoder $f$ is outside this formulation.

\emph{Optimal private prediction and learning error.}
Let $\mathcal Q_\varepsilon(\mathcal H)$ be the set of all measurable channels satisfying \eqref{eq:query-privacy}. Their standard Borel output spaces may vary across channels. For a known joint distribution $P$, define
\begin{equation}\label{eq:oracle}
V_\varepsilon(P;H)
=
\inf_{\substack{
Q\in\mathcal Q_\varepsilon(\mathcal H)\\
g\ \text{measurable},\;0\le g\le1
}}
R_P(Q,g).
\end{equation}
This benchmark imposes no training privacy constraint and does
not restrict the predictor to a family chosen by the learning algorithm.
For $\Theta=\mathcal A(D)$, the expected excess risk is the learned
predictor's expected squared error minus $V_\varepsilon(P;H)$:
\begin{equation}\label{eq:excess}
\mathcal E_n(\mathcal A,P)
=
\E_{D\sim P^n}
\left[
\E\left[
R_P(Q_\Theta,g_\Theta)\mid D
\right]
\right]
-
V_\varepsilon(P;H).
\end{equation}
The risk $R_P(Q_\Theta,g_\Theta)$ already averages over an
independent test pair and the channel's randomized output.

\emph{Information retained by a deterministic summary.}
Let $T:\mathcal H\to\mathcal T$ be a deterministic measurable summary
map, where $\mathcal T$ is a standard Borel space. Define 
\begin{equation}\label{eq:summary-oracle}
V_\varepsilon(P;T)
=
\inf_{\substack{
Q\in\mathcal Q_\varepsilon(\mathcal T)\\
g\ \text{measurable},\;0\le g\le1
}}
\E_{(H,Y)\sim P}
\left[
\E_{Z\sim Q(\cdot\mid T(H))}
\left[(Y-g(Z))^2\right]
\right].
\end{equation}
The private-task deficiency of $T$ is
\begin{equation}\label{eq:deficiency}
 \Delta_\varepsilon(T;P)=
 V_\varepsilon(P;T)-V_\varepsilon(P;H)\ge0.
\end{equation}
A predictor given $H$ can compute $T(H)$ and then use any
admissible predictor for the summary. The resulting predictor
has the same expected squared prediction error as the summary
predictor. Its channel satisfies $\varepsilon$-local
differential privacy because the summary channel's privacy
inequality applies to $T(h)$ and $T(h')$ for every
$h,h'\in\mathcal H$. The minimum private prediction error using
$H$ is therefore no larger than that using $T(H)$.
We call $T$ sufficient for this private prediction task if its
deficiency is zero. Choose measurable functions $m:\mathcal H\to[0,1]$ and
$m_T:\mathcal T\to[0,1]$ for the conditional target means, and write
\[
 \begin{aligned}
 M&=m(H)=\E[Y\mid H],\\
 M_T&=m_T(T(H))=\E[Y\mid T]=\E[M\mid T],\\
 \mu&=\E[Y].
 \end{aligned}
\]
Here conditioning on $T$ means conditioning on $T(H)$. The displayed equalities involving conditional expectations hold with probability one under $P$. 

\emph{Minimax learning error.}
For learning with finitely many representation values, let
$\mathcal H=[d]=\{1,\ldots,d\}$ be a fixed public set, with $d\ge1$. Let $\mathcal P_d$ be the set of all
joint distributions on $[d]\times[0,1]$. Let
$\mathfrak A_{\alpha,\varepsilon}$ be the class of randomized learning
algorithms satisfying both \eqref{eq:training-privacy} and
\eqref{eq:query-privacy}. Define the minimax expected excess risk by
\begin{equation}\label{eq:minimax}
 \mathfrak R_{n,d}(\alpha,\varepsilon)=
 \inf_{\mathcal A\in\mathfrak A_{\alpha,\varepsilon}}
 \sup_{P\in\mathcal P_d}\mathcal E_n(\mathcal A,P).
\end{equation}
For each learner, the supremum gives its worst-case expected excess
risk over $\mathcal P_d$. The infimum is taken over all learners
satisfying both privacy requirements. 

\section{Related Work}
\label{rw:section}

\emph{Information retained for prediction.}
\citet{vanrooyen2014,vanrooyen2015} assess feature maps by comparing
the minimum expected loss using the original inputs with the minimum
expected loss using the extracted features. For a fixed loss,
\citet[Theorem~1]{vanrooyen2015} express this difference as the expected
additional loss from using the decision optimal for the features instead
of the decision optimal for the original inputs. In our setting, this
identity applies to a fixed decoder codebook after averaging squared
loss over randomized response. Our deficiency identity also minimizes
over codebooks and identifies the additional error caused by replacing
$M$ with $M_T$ when selecting the codebook index before randomization. An anonymous manuscript~\citep{universal2027} studies whether a release
can be generated by randomized post-processing from every alternative
release meeting a specified task-utility requirement. One alternative mechanism considered in that manuscript reveals a sufficient summary exactly with positive probability and otherwise returns an erasure symbol. For a
nonconstant summary, this mechanism fails local differential privacy at
every finite budget: some outputs have positive probability for one
input and zero probability for another. Our deficiency compares minimum
squared prediction errors within a class of channels satisfying one
fixed local privacy budget.

\emph{Optimal locally private mechanisms.}
For finite input sets, \citet{kairouz2016} reduce the optimization
of a class of utilities, including mutual information and
$f$-divergences, over locally private channels to a finite linear
program. For any distribution on a bounded scalar interval,
\citet[Theorem~15]{ghazi2023} show that the minimum expected squared
error between an input and its privatized output is attained by
partitioning the interval into finitely many consecutive bins and
applying randomized response to the bin representatives. We apply
this result to the conditional target mean $M$ after reducing our
prediction problem to scalar randomization. \citet{spr2026} study
binary hypothesis testing between two known distributions on a
finite input set. They maximize an $f$-divergence between the
private output distributions by sorting inputs by their likelihood
ratios, partitioning this order into consecutive groups, and
applying randomized response to the group index. This result also
applies to $V_\varepsilon(P;H)$ for finite representation spaces:
with the conditional-mean decoder, minimizing squared prediction
error is equivalent to maximizing a $\chi^2$-divergence between
two output distributions.\footnote{For $H\in[d]$ and $\mu>0$,
define the input law $P_1(i)=m(i)P_H(i)/\mu$.
Write $P_1Q$ and $P_HQ$ for the output distributions after
applying $Q$ to these input laws. Their density ratio is
$d(P_1Q)/d(P_HQ)(z)=\E[Y\mid Z=z]/\mu$ for $P_HQ$-almost every
$z$. Consequently,
$\Var(\E[Y\mid Z])=\mu^2\chi^2(P_1Q\Vert P_HQ)$, and the
conditional-mean decoder has risk
$\Var(Y)-\Var(\E[Y\mid Z])$.
On the support of $P_H$, the likelihood ratio
$P_1(i)/P_H(i)=m(i)/\mu$ orders inputs by their conditional
target means. If $\mu=0$, then $Y=0$ with probability one and
the minimum prediction error is zero.}
For finite input sets, \citet{nam2026} use convexity and symmetry
to simplify the optimization of Bayesian and minimax decision
risks over locally private channels.

\emph{Approximation and quantization.}
\citet{audibert2007} bound excess classification risk using the error in
estimating the conditional class probability. Their margin condition
controls probability mass near the classification boundary.
\citet{levrard2018} studies margin conditions that bound probability
mass near the boundaries of optimal quantization cells. Our proof derives the required
weighted bound on probability mass near codebook boundaries from
codebook optimality. \citet{asoodeh2024} show that the $\chi^2$-divergence
between the output distributions of an $\varepsilon$-locally private
channel is at most $\tanh^2(\varepsilon/2)$ times the divergence between
the corresponding input distributions. \citet{zhang2020} minimize the error in reconstructing observations
from quantized releases, subject to privacy constraints between
alternative source distributions. These constraints protect which
source generated an observation; our query privacy condition compares
the channel's output distributions for every pair of representation
values. Our approximation theorem bounds the largest increase in
optimal private prediction error over distributions and deterministic summaries satisfying $\E[(M-M_T)^2]\le v$. \citet{bartlett1998} establish an $n^{-1/2}$ worst-case rate for excess
squared reconstruction error in empirical quantizer design.

\emph{Learning private mechanisms.}
\citet{cheng2022} learn encoders and decoders to minimize task loss
after locally private randomization of multidimensional inputs. Their
formulation does not protect the data used for offline training.
\citet{diaz2020} study how replacing a joint data distribution by its
empirical estimate affects information-theoretic privacy and utility
guarantees for mechanisms applied to new observations. \citet[Theorem~7]{ghazi2023} bound the expected additional randomization
loss when a finite scalar label distribution is estimated privately
before optimizing its randomizer. Their procedure divides one total
label-privacy budget between distribution estimation and label
randomization. \citet{blockrr2026} estimate the label distribution on
one subsample and randomize labels in a disjoint subsample, using
parallel composition. \citet{liu2026} design continuous response
randomizers to maximize the probability that a randomized response
remains within a specified distance of its original value, averaged
over a selected interval. Their Theorems~3.6 and~4.2 establish label
privacy for the randomizer with a known response distribution and for
its composition with private histogram estimation. \citet{chua2026} give upper and lower bounds on excess population risk
in stochastic convex optimization with public features and locally
private training labels, covering all privacy regimes for sufficiently
large samples. \citet{ghazi2024} study empirical risk minimization
when designated record attributes are protected and the remaining
attributes are public. Their principal upper bounds use approximate
differential privacy. Our learner protects complete training records
with pure central differential privacy and must estimate the
representation probabilities and the ordering of conditional target
means. The privacy budget for new representations is specified
separately. Theorem~\ref{learn:thm:minimax} gives upper and lower bounds
on the minimax expected excess risk relative to $V_\varepsilon(P;H)$
that differ only by universal constant factors, with explicit dependence
on $n,d,\alpha,\varepsilon$ in the stated parameter range. Our lower
bounds use coupling and hypothesis-testing arguments related to
private versions of the Le Cam and Assouad methods~\citep{acharya2021,lalanne2023}.

\emph{Privacy during training and prediction.}
\citet{dwork2018} study differential privacy for training records when
the fitted model is withheld and predictions are released through a
private query interface.
\citet{naor2023} study an unlimited sequence of classification queries
and protect both the initial training records and the query inputs.
Their query privacy definition excludes the response to the protected
query from the adversary's observations.
\citet{du2023} perturb language-model embeddings during fine-tuning
and inference to protect training and test sequences under approximate
local differential privacy. In our setting, releasing the learned
channel and decoder must satisfy pure $\alpha$-central differential
privacy under replacement of one complete training record. Each
released channel must also satisfy pure $\varepsilon$-local differential
privacy for every possible representation value.
\section{Summaries That Preserve Optimal Private Prediction}
\label{sec:representation}
We characterize when a deterministic summary $T(H)$ preserves the
minimum private prediction error $V_\varepsilon(P;H)$. 
\subsection{Optimal Predictors with Finite Codebooks}
Define
\[
r=e^\varepsilon,\qquad c=r-1,\qquad
K_\varepsilon=
\max\left\{
2,\left\lceil\frac{r^2+3}{2}\right\rceil-1
\right\}.
\]
For $k\ge1$, let $g:\{1,\ldots,k\}\to[0,1]$ be a decoder and write
$g_j=g(j)$. We represent $g$ by the ordered list
$(g_1,\ldots,g_k)$, called its decoder codebook. Define
\[
\begin{aligned}
\mathcal G_k
&=\{g\in[0,1]^k:g_1\le\cdots\le g_k\},
\qquad
\mathcal G_\varepsilon
=\bigsqcup_{k=1}^{K_\varepsilon}\mathcal G_k,\\[4pt]
B_g(x)
&=
\min\!\left(
\operatorname*{arg\,min}_{j\in\{1,\ldots,k\}}
(x-g_j)^2
\right),
\qquad g\in\mathcal G_k,\quad x\in\mathbb R.
\end{aligned}
\]
For $A=H$ or $A=T(H)$, write $M_A=m_A(A)=\E[Y\mid A]$, with
$m_A=m$ when $A=H$ and $m_A=m_T$ when $A=T(H)$, using the
functions defined in Section~\ref{sec:problem}. Given $A=a$, the
channel selects the codebook index $B_g(m_A(a))$. It then applies
randomized response by sampling an output index $Z\in\{1,\ldots,k\}$
with probabilities
\begin{equation}\label{rep:eq:rr}
Q_{A,g}(j\mid a)
=
\begin{cases}
\dfrac{e^\varepsilon}{k+e^\varepsilon-1},
& \text{if } j=B_g(m_A(a)),\\[6pt]
\dfrac{1}{k+e^\varepsilon-1},
& \text{if } j\ne B_g(m_A(a)),
\end{cases}
\qquad j=1,\ldots,k.
\end{equation}
For any two possible values $a,a'$ of $A$ and every output index
$j\in\{1,\ldots,k\}$,
\[
\frac{Q_{A,g}(j\mid a)}{Q_{A,g}(j\mid a')}
\le
\frac{r/(k+c)}{1/(k+c)}
=r=e^\varepsilon.
\]
Summing the inequalities
$Q_{A,g}(j\mid a)\le e^\varepsilon Q_{A,g}(j\mid a')$
over $j\in B$ gives the local privacy inequality for every
$B\subseteq\{1,\ldots,k\}$. Thus the channel satisfies pure
$\varepsilon$-local differential privacy for all possible values
of $A$, including values with zero probability. The decoder returns the prediction $g(Z)$. For $A=H$ or $A=T(H)$, define the expected squared prediction
error of the channel $Q_{A,g}$ and decoder $g$ by
\[
L_A(g)
=
\E_{(H,Y)\sim P}
\left[
\sum_{j=1}^k
(Y-g(j))^2\,Q_{A,g}(j\mid A)
\right].
\]
When $A=T(H)$, we write $Q_{T,g}$, $L_T(g)$, and
$V_\varepsilon(P;T)$ for $Q_{A,g}$, $L_A(g)$, and
$V_\varepsilon(P;A)$, respectively.
For each of $H$ and $T(H)$, Lemma~\ref{rep:lem:finite} shows that
an optimal private predictor can be chosen with at most
$K_\varepsilon$ channel outputs. 
\begin{lemma}[Optimal prediction with a finite codebook]
\label{rep:lem:finite}
Fix $0<\varepsilon<\infty$, and let $A$ denote either
$H$ or $T(H)$. There exist an integer $k\ge1$ and a
codebook $g^\star=(g_1^\star,\ldots,g_k^\star)\in\mathcal G_k$
such that the predictor $(Q_{A,g^\star},g^\star)$ has
the following properties.
\begin{enumerate}
\item[(i)] \emph{Optimality of a finite codebook.}
The channel $Q_{A,g^\star}$ in \eqref{rep:eq:rr} and
decoder $g^\star$ attain the minimum private prediction
error:
\[
L_A(g^\star)=V_\varepsilon(P;A).
\]

\item[(ii)] \emph{Conditional-mean decoder.}
Let $Z$ denote the randomized output of $Q_{A,g^\star}$.
The decoder $g^\star$ predicts the conditional mean of
$Y$ given $Z$:
\[
g^\star(j)=g_j^\star=\E[Y\mid Z=j],
\qquad j=1,\ldots,k.
\]

\item[(iii)] \emph{Positive selection probabilities and distinct prediction values.}
Every index of $g^\star$ is selected with positive
probability before randomization, and its prediction
values are distinct:
\[
\Pp\{B_{g^\star}(M_A)=j\}>0,
\quad j=1,\ldots,k,
\qquad
g_1^\star<\cdots<g_k^\star.
\]

\item[(iv)] \emph{Bound on the number of outputs.}
The channel $Q_{A,g^\star}$ has $k$ possible outputs,
with $k\le K_\varepsilon$. Thus
$g^\star\in\mathcal G_\varepsilon$.
Together with part~(i), this gives
\begin{equation}\label{rep:eq:finite_oracle}
V_\varepsilon(P;A)
=
L_A(g^\star)
=
\min_{g\in\mathcal G_\varepsilon}L_A(g).
\end{equation}
If $0<\varepsilon\le\log4$, then
$k\le K_\varepsilon\le9$.
\end{enumerate}
\end{lemma}
The proof of Lemma~\ref{rep:lem:finite} is given in Appendix~\ref{rep:app:reduction}.

\subsection{An Exact Expression for Private-Task Deficiency}

For a fixed codebook $g$, the predictor using $H$ selects
$B_g(M)$ before randomization, and the predictor using
$T(H)$ selects $B_g(M_T)$. We first express the difference
$L_T(g)-L_H(g)$ in their expected squared prediction errors. For $g\in\mathcal G_k$, define
\begin{equation}\label{rep:eq:boundary_notation}
\gamma_k=\frac{c}{k+c},\qquad
b_j=\frac{g_j+g_{j+1}}2,\qquad
d_j=g_{j+1}-g_j,
\quad j=1,\ldots,k-1.
\end{equation}
Here $b_j$ is the midpoint between consecutive prediction
values, and $d_j$ is their distance. With
$(x)_+=\max\{x,0\}$, define
\begin{equation}\label{rep:eq:jensen_gap}
J_g(T)
=
2\gamma_k\sum_{j=1}^{k-1}d_j
\left\{
\E[(M-b_j)_+]-\E[(M_T-b_j)_+]
\right\}.
\end{equation}
Theorem~\ref{rep:thm:exact} shows that
$J_g(T)=L_T(g)-L_H(g)$.
Thus $J_g(T)$ is the increase in expected squared prediction
error when the channel uses $M_T$ instead of $M$ to select
the codebook index before randomization, with the decoder
$g$ fixed. Since $x\mapsto(x-b_j)_+$ is convex and
$M_T=\E[M\mid T]$, conditional Jensen's inequality,
followed by taking expectations, gives
\[
\E[(M_T-b_j)_+]\le\E[(M-b_j)_+].
\]
Thus $J_g(T)\ge0$. When $k=1$, the sum is empty and
$J_g(T)=0$.

\begin{theorem}[Exact deficiency and sufficient summaries]
\label{rep:thm:exact}
Fix $0<\varepsilon<\infty$. Let
$T:\mathcal H\to\mathcal T$ be a deterministic measurable
summary map, where $\mathcal T$ is a standard Borel space.
\begin{enumerate}
\item[(i)] \emph{Prediction error and private-task deficiency.}
For every integer $k\ge1$ and codebook $g\in\mathcal G_k$,
\[
J_g(T)=L_T(g)-L_H(g)\ge0.
\]
The private-task deficiency satisfies
\begin{equation}\label{rep:eq:deficiency_identity}
\Delta_\varepsilon(T;P)
=
\min_{g\in\mathcal G_\varepsilon}
\left\{
L_H(g)-V_\varepsilon(P;H)+J_g(T)
\right\}.
\end{equation}
The terms $L_H(g)-V_\varepsilon(P;H)$ and $J_g(T)$ are
nonnegative.

\item[(ii)] \emph{Conditional identity.}
For every $b\in\mathbb R$,
\begin{equation}\label{rep:eq:conditional_gap}
\E[(M-b)_+]-\E[(M_T-b)_+]
=\E\!\left[
\min\left\{
\E[(M-b)_+\mid T],
\E[(b-M)_+\mid T]
\right\}
\right].
\end{equation}

\item[(iii)] \emph{Summaries that preserve the minimum prediction error.}
The deficiency $\Delta_\varepsilon(T;P)$ is zero if and only
if there are a codebook
$g^\star=(g_1^\star,\ldots,g_k^\star)\in\mathcal G_\varepsilon$ with
distinct prediction values and a measurable map
$\beta:\mathcal T\to\{1,\ldots,k\}$ such that
$L_H(g^\star)=V_\varepsilon(P;H)$ and
\begin{equation}\label{rep:eq:sufficiency}
B_{g^\star}(M)=\beta(T(H))=B_{g^\star}(M_T)
\quad\text{with probability one}.
\end{equation}
For a fixed codebook $g^\star$ that is optimal for $H$ and has
distinct prediction values, let
$b_j^\star=(g_j^\star+g_{j+1}^\star)/2$ for $j=1,\ldots,k-1$.
Condition~\eqref{rep:eq:sufficiency} holds for some measurable
$\beta$ if and only if, for every $j=1,\ldots,k-1$,
\begin{equation}\label{rep:eq:no_crossing}
\Pp(M<b_j^\star\mid T)\,\Pp(M>b_j^\star\mid T)=0
\quad\text{with probability one}.
\end{equation}
\end{enumerate}
\end{theorem}
The proof of Theorem~\ref{rep:thm:exact} is given in
Appendix~\ref{rep:app:identity}. At $\varepsilon=0$, every private channel has the same
output distribution for all input values. Its output is
therefore independent of $Y$, so the constant prediction
$\mu$ is optimal and
\[
V_0(P;H)=V_0(P;T)=\Var(Y).
\]
Thus every deterministic summary has zero deficiency. If $M=\mu$ with probability one, then $M_T=\mu$ with
probability one. For any prediction $U$ generated by
a channel and decoder using $A=H$ or $A=T(H)$,
the squared-error decomposition
\eqref{rep:eq:mean_reduction} gives
\[
\E[(Y-U)^2]
=
\Var(Y)+\E[(U-\mu)^2]
\ge\Var(Y).
\]
The constant prediction $\mu$ attains equality and
satisfies local differential privacy for every query
privacy budget. Hence
\[
V_\varepsilon(P;H)
=
V_\varepsilon(P;T)
=
\Var(Y).
\]
For a fixed decoder codebook $g\in\mathcal G_k$, the
channel applies randomized response to the selected
index $j\in\{1,\ldots,k\}$ and produces an output
index $Z$. For a target value $y\in[0,1]$, averaging
the squared prediction error $(y-g(Z))^2$ over $Z$
gives
\begin{equation}\label{rep:eq:induced_loss}
\ell_{\varepsilon,g}(y,j)
=
\frac{
\sum_{z=1}^k(y-g(z))^2+c(y-g(j))^2
}{k+c}.
\end{equation}
For $A=H$ or $A=T(H)$, a measurable rule $b$ assigns
an index in $\{1,\ldots,k\}$ to each possible value
of $A$. The conditional-error calculation in part~(i) of the proof of
Lemma~\ref{rep:lem:finite} shows that the minimum expected
squared prediction error over these rules is
\begin{equation}\label{rep:eq:fixed_codebook_minimization}
\begin{aligned}
L_A(g)
&=
\min_b
\E_{(H,Y)\sim P}
\left[
\ell_{\varepsilon,g}(Y,b(A))
\right]\\
&=
\E_{(H,Y)\sim P}
\left[
\ell_{\varepsilon,g}(Y,B_g(M_A))
\right].
\end{aligned}
\end{equation}
Thus $J_g(T)=L_T(g)-L_H(g)$ is the increase in
minimum expected squared prediction error when
index selection uses $T(H)$ instead of $H$, with
the codebook $g$ fixed. The comparison uses the
same loss $\ell_{\varepsilon,g}$ for $H$ and
$T(H)$, as in
\citet[Theorem~1]{vanrooyen2015}.
For any finite codebook $g^\star$ that is optimal
for $H$, we have
$L_H(g^\star)=V_\varepsilon(P;H)$.
The summary predictor $(Q_{T,g^\star},g^\star)$
selects $B_{g^\star}(M_T)$ before randomization
and has expected squared prediction error
$L_T(g^\star)$.
Its channel satisfies pure $\varepsilon$-local
differential privacy, so
$V_\varepsilon(P;T)\le L_T(g^\star)$.
Consequently,
\begin{equation}\label{rep:eq:fixed_codebook_bound}
0\le\Delta_\varepsilon(T;P)
\le L_T(g^\star)-L_H(g^\star)
=J_{g^\star}(T).
\end{equation}
The upper bound is strict exactly when optimizing
the codebook for $T(H)$ reduces the expected squared
prediction error below $L_T(g^\star)$. Example~\ref{rep:ex:three_point} shows that a summary
can preserve the minimum private prediction error
even when it does not determine the conditional
target mean $M$ exactly.
It also shows that optimizing the codebook for the
summary can give lower prediction error than retaining
a codebook that is optimal for $H$.
\begin{example}[Preserving minimum prediction error and reoptimizing the codebook]
\label{rep:ex:three_point}
The representation $H$ is uniform on $\{0,1/2,1\}$,
with $Y=H$ and $\varepsilon=\log2$.
Thus the conditional target mean is $M=H$.
Appendix~\ref{rep:app:examples} derives the optimal
codebooks and the prediction errors, reconstruction
errors, deficiencies, and values of $J_g(T)$ reported
in this example. The minimum private prediction error is
\[
V_\varepsilon(P;H)=\frac{37}{240}.
\]
Among predictors of the form \eqref{rep:eq:rr},
the only codebooks with distinct prediction values
that attain this minimum are
\[
g_L^\star=(3/8,3/5),
\qquad
g_R^\star=(2/5,5/8).
\]
The summary maps are
\[
T_{\rm good}(h)=\ind\{h>0\},
\qquad
T_{\rm cross}(h)=\ind\{h\ne1/2\},
\qquad h\in\{0,1/2,1\}.
\]
The map $T_{\rm good}$ assigns the same summary value
$1$ to $h=1/2$ and $h=1$.
The map $T_{\rm cross}$ assigns the same summary value
$1$ to $h=0$ and $h=1$.
\begin{center}
\begin{tabular}{@{}lccc@{}}
\toprule
Summary & $\E[(M-M_T)^2]$ & $V_\varepsilon(P;T)$ &
$\Delta_\varepsilon(T;P)$\\
\midrule
$T_{\rm good}$ & $1/24$ & $37/240$ & $0$\\
$T_{\rm cross}$ & $1/6$ & $1/6$ & $1/80$\\
\bottomrule
\end{tabular}
\end{center}
Both $T_{\rm good}(H)$ and $T_{\rm cross}(H)$ take
the values $0$ and $1$ with probabilities $1/3$
and $2/3$, respectively. They therefore have the
same entropy but different private-task deficiencies. The conditional target mean given $T_{\rm good}(H)$
is $0$ when $T_{\rm good}(H)=0$ and $3/4$ when
$T_{\rm good}(H)=1$.
The midpoints of $g_L^\star$ and $g_R^\star$ are
$39/80$ and $41/80$, respectively.
Replacing $M$ with $M_{T_{\rm good}}$ leaves the
index selected before randomization unchanged
for $g_L^\star$ at every representation value.
For $g_R^\star$, it changes the selected index
from $1$ to $2$ when $H=1/2$.
The corresponding increases in expected squared
prediction error are
\[
J_{g_L^\star}(T_{\rm good})=0,
\qquad
J_{g_R^\star}(T_{\rm good})=\frac{1}{1600}.
\]
By Theorem~\ref{rep:thm:exact}(iii), preserving the
index selected before randomization for $g_L^\star$
gives $T_{\rm good}$ zero deficiency, even though
\[
\E[(M-M_{T_{\rm good}})^2]=\frac{1}{24}>0.
\]
The conditional target mean given $T_{\rm cross}(H)$
is $1/2$ for both summary values.
The constant prediction $1/2$ attains the minimum
private prediction error $1/6$.
Using either $g_L^\star$ or $g_R^\star$ with indices
selected using $M_{T_{\rm cross}}$ gives a larger
increase in prediction error than using the optimal
constant prediction:
\[
\Delta_\varepsilon(T_{\rm cross};P)
=\frac{20}{1600}
<\frac{39}{1600}
=J_{g_L^\star}(T_{\rm cross})
=J_{g_R^\star}(T_{\rm cross}).
\]
The summary map $T_{\rm right}(h)=\ind\{h=1\}$
preserves the selected index $B_{g_R^\star}(M)$
when $M$ is replaced by $M_{T_{\rm right}}$.
Theorem~\ref{rep:thm:exact}(iii) therefore gives
$\Delta_\varepsilon(T_{\rm right};P)=0$.
For any deterministic summary map $S$, if $S(H)$
is determined by $T_{\rm good}(H)$ alone, then
$S(1/2)=S(1)$.
If $S(H)$ is also determined by $T_{\rm right}(H)$
alone, then $S(0)=S(1/2)$.
Consequently,
\[
S(0)=S(1/2)=S(1).
\]
Thus any summary determined by each of these two
summaries separately is constant on $\{0,1/2,1\}$.
Its minimum private prediction error is
$\Var(Y)=1/6$, so
\[
\Delta_\varepsilon(S;P)
=
\frac16-\frac{37}{240}
=
\frac1{80}.
\]
\end{example}

\section{Prediction Error Caused by Summarization}
\label{sec:approximation}

We bound the increase in minimum private prediction error caused by
a deterministic summary using the error in reconstructing the
conditional target mean $M$. Throughout this section,
$0<\varepsilon<\infty$, except when we discuss $\varepsilon=0$.
Define
\begin{equation}\label{approx:eq:privacy_scale}
\rho=\frac{e^\varepsilon-1}{e^\varepsilon+1}
     =\tanh(\varepsilon/2),
\qquad a=\rho^2.
\end{equation}
For a deterministic measurable summary map
$T:\mathcal H\to\mathcal T$ as in Section~\ref{sec:problem}, define
\[
v_T=\E[(M-M_T)^2],
\qquad
u_T=\E|M-M_T|,
\qquad
\delta_T=\|M-M_T\|_\infty,
\]
where the norm is the essential supremum under $P$.

\subsection{Bounds on Decoder Values and Boundary Probabilities}

Fix any codebook
$g^\star=(g_1^\star,\ldots,g_k^\star)\in\mathcal G_k$
with distinct prediction values satisfying
$L_H(g^\star)=V_\varepsilon(P;H)$.
Lemma~\ref{rep:lem:finite} ensures that such a codebook exists.
For this codebook, write
\[
\gamma=\gamma_k=\frac{c}{k+c},
\qquad
b_j=\frac{g_j^\star+g_{j+1}^\star}{2},
\qquad
d_j=g_{j+1}^\star-g_j^\star,
\quad j=1,\ldots,k-1,
\]
and
\[
W=g_k^\star-g_1^\star=\sum_{j=1}^{k-1}d_j.
\]
The midpoints $b_j$ separate the regions assigned to consecutive
codebook indices before randomization.

\begin{lemma}[Range of the conditional-mean decoder]
\label{approx:lem:contraction}
Let $Q$ be any input randomization channel satisfying pure
$\varepsilon$-local differential privacy, and let $Z$ be its output
when applied to $H$. The conditional-mean prediction $\E[Y\mid Z]$
lies with probability one in an interval of length at most $\rho$.
Consequently, $W\le\rho$ for the optimal codebook $g^\star$.
If $k\ge2$, then $\gamma\le\rho$; if $k=1$, then $W=0$.
Thus $\gamma W\le a$.
For every deterministic measurable summary $T$,
\begin{equation}\label{approx:eq:cap}
\Delta_\varepsilon(T;P)\le a/4.
\end{equation}
\end{lemma}
The proof of Lemma~\ref{approx:lem:contraction} is given in
Appendix~\ref{approx:app:contraction}.
The proof establishes the range bound for arbitrary standard
Borel output spaces by comparing the conditional distributions
of $H$ given different values of $Z$. Its bound on total variation
in terms of the likelihood-ratio range also follows from
\citet[Corollary~5.2.1]{cohen2024}.
For the output $Z$ of $Q_{H,g^\star}$, part~(ii) of the proof in
Appendix~\ref{rep:app:reduction} gives
$g^\star(Z)=\E[Y\mid Z]$.
The law of total variance and the feasibility of the constant
prediction $\mu$ using $T(H)$ therefore give
\[
\Delta_\varepsilon(T;P)
\le \Var(Y)-V_\varepsilon(P;H)
=\Var(g^\star(Z))
\le W^2/4
\le a/4.
\]
The next lemma bounds a weighted sum of the probabilities that $M$
lies near the codebook midpoints.
\begin{lemma}[Probability near optimal codebook midpoints]
\label{approx:lem:boundary}
Let $g^\star\in\mathcal G_k$ be any codebook with distinct prediction
values satisfying $L_H(g^\star)=V_\varepsilon(P;H)$.
For its midpoints $b_j$, gaps $d_j$, and weight $\gamma=c/(k+c)$,
the following inequalities hold for every $h,t>0$:
\begin{align}
\gamma\sum_{j=1}^{k-1}d_j\E[(h-|M-b_j|)_+]
&\le h^2,
\label{approx:eq:integral_boundary}\\
\gamma\sum_{j=1}^{k-1}d_j\Pp(|M-b_j|\le t)
&\le4t.
\label{approx:eq:boundary}
\end{align}
In particular, $\Pp(M=b_j)=0$ for every $j=1,\ldots,k-1$.
When $k=1$, the sums and midpoint conditions are empty.
\end{lemma}
The proof of Lemma~\ref{approx:lem:boundary} is given in
Appendix~\ref{rep:app:boundary}. To establish \eqref{approx:eq:integral_boundary}, the proof
compares $L_H(g^\star)$ with
$L_H(g^\star+h\mathbf 1)$ and
$L_H(g^\star-h\mathbf 1)$.
Taking $h=2t$ and using
$(2t-|M-b_j|)_+\ge t\ind\{|M-b_j|\le t\}$
gives \eqref{approx:eq:boundary}.
For ordinary squared-error quantization,
\citet[Proposition~4]{levrard2018} derives an integrated bound on
probability near the boundaries of an optimal codebook.
Here the weights $\gamma d_j$ arise from the randomized-response
prediction error.

\subsection{Approximation Bounds for Summaries and Scores}
We also consider predictors that select a codebook index using a
measurable approximation to $M$.
For a codebook $g\in\mathcal G_k$ and a measurable score
$s:\mathcal H\to\mathbb R$, define
\begin{equation}\label{approx:eq:score_channel}
Q_{g,s}(j\mid h)
=\frac{1+c\ind\{j=B_g(s(h))\}}{k+c},
\qquad h\in\mathcal H,\quad j=1,\ldots,k.
\end{equation}
The channel applies randomized response to the index selected
using $s(h)$ and satisfies pure $\varepsilon$-local differential
privacy on all of $\mathcal H$. Define its expected squared prediction error and its excess over the
optimal private error by
\[
R_g(s)=R_P(Q_{g,s},g),
\qquad
\mathcal E_g(s)=R_g(s)-V_\varepsilon(P;H).
\]
For a score $s=\varphi\circ T$, where
$\varphi:\mathcal T\to\mathbb R$ is measurable,
\eqref{rep:eq:fixed_codebook_minimization} with $A=T(H)$ and
$g=g^\star$ shows that selecting $B_{g^\star}(M_T)$ minimizes
expected squared prediction error over all measurable index
assignments based on $T(H)$ followed by randomized response,
with decoder $g^\star$ fixed. Since
$(Q_{T,g^\star},g^\star)$ is admissible in the definition of
$V_\varepsilon(P;T)$, we obtain
\[
 V_\varepsilon(P;T)
 \le L_T(g^\star)
 \le R_{g^\star}(s).
\]
Subtracting $V_\varepsilon(P;H)=L_H(g^\star)$ and using
part~(i) of Theorem~\ref{rep:thm:exact} gives
\begin{equation}\label{approx:eq:comparison}
 0\le\Delta_\varepsilon(T;P)
 \le J_{g^\star}(T)
 \le\mathcal E_{g^\star}(s).
\end{equation}

\begin{theorem}[Approximation bounds]
\label{approx:thm:upper}
For every deterministic measurable summary $T$ and every finite
$\varepsilon>0$,
\begin{equation}\label{approx:eq:intrinsic_upper}
0\le\Delta_\varepsilon(T;P)
\le\min\{a/4,\ a u_T,\ 6(a v_T)^{2/3},\ 8\delta_T^2\}.
\end{equation}
For a measurable score $s:\mathcal H\to\mathbb R$, define
$v_s=\E[(M-s(H))^2]$ and
$\delta_s=\|M-s(H)\|_\infty\in[0,\infty]$.
If $v_s<\infty$, the predictor $(Q_{g^\star,s},g^\star)$
with the fixed optimal codebook $g^\star$ satisfies
\begin{equation}\label{approx:eq:routing_upper}
0\le\mathcal E_{g^\star}(s)
\le\min\{2a\E|M-s(H)|,\ 6(a v_s)^{2/3},\ 8\delta_s^2\}.
\end{equation}
If, in addition, $s=\varphi\circ T$ for a measurable map
$\varphi:\mathcal T\to\mathbb R$, then
\begin{equation}\label{approx:eq:score_upper}
\Delta_\varepsilon(T;P)
\le\min\{a/4,\ a\sqrt{v_s},\ 6(a v_s)^{2/3},\ 8\delta_s^2\}.
\end{equation}
At $\varepsilon=0$,
$V_0(P;H)=V_0(P;T)=\Var(Y)$.
Using the one-output codebook $g^\star=(\mu)$ gives
$\Delta_0(T;P)=\mathcal E_{g^\star}(s)=0$
for every summary and score.
\end{theorem}
The proof of Theorem~\ref{approx:thm:upper}, including the endpoint cases, is given in Appendix~\ref{approx:app:routing}.

\emph{Proof outline.}
The identity \eqref{approx:eq:crossing} expresses
$\mathcal E_{g^\star}(s)$ as the expected sum of
$2\gamma d_j|M-b_j|$ over the midpoints crossed when
$B_{g^\star}(s(H))$ replaces $B_{g^\star}(M)$.
A crossing of $b_j$ requires $|M-b_j|\le|M-s(H)|$.
Splitting this expectation over the event
$\{|M-s(H)|\le\tau\}$ and its complement, and applying
\eqref{approx:eq:boundary} and $\gamma W\le a$, gives
\[
\mathcal E_{g^\star}(s)
\le8\tau^2+\frac{2av_s}{\tau},
\qquad \tau>0.
\]
For $\varepsilon>0$ and $v_s>0$, choosing
$\tau=(av_s)^{1/3}/2$ gives
$\mathcal E_{g^\star}(s)\le6(av_s)^{2/3}$.
The crossing identity and $\gamma W\le a$ also give the bound
$2a\E|M-s(H)|$, and \eqref{approx:eq:boundary} gives the
bound $8\delta_s^2$.
These are the three upper bounds in
\eqref{approx:eq:routing_upper}. For $s=m_T\circ T$, we have $s(H)=M_T$, and
\eqref{approx:eq:conditional_l1} gives
$J_{g^\star}(T)\le a u_T$.
Combining this bound with \eqref{approx:eq:routing_upper}
applied to $s=m_T\circ T$, the comparison
\eqref{approx:eq:comparison}, and the cap
\eqref{approx:eq:cap} proves
\eqref{approx:eq:intrinsic_upper}. If $s=\varphi\circ T$, the projection identity
\eqref{approx:eq:projection} and the Cauchy--Schwarz inequality
give
\[
u_T\le\sqrt{v_T}\le\sqrt{v_s}.
\]
Thus \eqref{approx:eq:intrinsic_upper} gives
$\Delta_\varepsilon(T;P)\le a\sqrt{v_s}$.
The remaining upper bounds in \eqref{approx:eq:score_upper}
follow from the cap \eqref{approx:eq:cap} and the inequalities
\eqref{approx:eq:comparison} and
\eqref{approx:eq:routing_upper}.
The exponent $2/3$ also occurs in the bound relating excess
classification risk to mean squared regression error in
\citet[Lemma~5.2]{audibert2007}, under a linear margin condition.
Here the weighted boundary bound follows from optimality of the
private predictor.

\subsection{Upper and Lower Bounds on the Largest Deficiency}
For $v\ge0$, define
\begin{equation}\label{approx:eq:gamma}
\Gamma_a(v)=\min\{a,\ a\sqrt v,\ (av)^{2/3}\},
\end{equation}
\begin{equation}\label{approx:eq:modulus_definition}
\Omega_\varepsilon(v)
=
\sup_{\substack{P,T:\,Y\in[0,1]\\
                 \E[(M-M_T)^2]\le v}}
\Delta_\varepsilon(T;P).
\end{equation}
The supremum ranges over the standard Borel representation and
summary spaces, joint distributions $P$, and deterministic
measurable summary maps $T$ in Section~\ref{sec:problem}.
Thus $\Omega_\varepsilon(v)$ is the worst-case increase in
minimum private prediction error caused by summarization,
subject to a mean squared error of at most $v$ in approximating
$M$ by $M_T$.

\begin{theorem}[Worst-case deficiency under a reconstruction-error constraint]
\label{approx:thm:modulus}
For $0<\varepsilon\le\log4$ and every $v\ge0$,
\begin{equation}\label{approx:eq:modulus}
\frac{37}{1920}\Gamma_a(v)
\le\Omega_\varepsilon(v)
\le\min\{a/4,\ a\sqrt v,\ 6(av)^{2/3}\}
\le6\Gamma_a(v).
\end{equation}
The constants are independent of $v$ and $\varepsilon$.
For $v>0$, the lower bound is established using distributions
with four representation values, Bernoulli targets, and a
deterministic summary with three possible values.
At $\varepsilon=0$, $\Omega_0(v)=0$ for every $v\ge0$.
\end{theorem}

\emph{Proof outline.}
The proof of Theorem~\ref{approx:thm:modulus} is given in
Appendix~\ref{approx:app:lower}. Taking the supremum in \eqref{approx:eq:intrinsic_upper} over
distributions and summaries satisfying $v_T\le v$, and using
$u_T\le\sqrt{v_T}\le\sqrt v$, gives the upper bound in
\eqref{approx:eq:modulus}.
The bound by $6\Gamma_a(v)$ follows by comparing the three terms
with those in \eqref{approx:eq:gamma}. For the lower bound, assume $0<\varepsilon\le\log4$ and take
$0<w,h\le1/4$ with $h\ge aw$.
Let $H$ take values in $\{1,2,3,4\}$ with probabilities
$((1-w)/2,w/2,w/2,(1-w)/2)$, respectively.
The conditional distributions of $Y$ given these four values
are Bernoulli with respective means
\[
\left(\frac14,\ \frac12-h,\ \frac12+h,\ \frac34\right).
\]
Define the summary map by
$T(1)=1$, $T(2)=T(3)=2$, and $T(4)=3$.
Equation~\eqref{approx:eq:lower_errors} gives $v_T=wh^2$.
The calculation leading to \eqref{approx:eq:lower_gap} computes
$V_\varepsilon(P;T)$ exactly and bounds
$V_\varepsilon(P;H)$ above by the error of a feasible binary
randomized-response predictor.
Subtracting this upper bound from $V_\varepsilon(P;T)$ gives
\[
\Delta_\varepsilon(T;P)\ge\frac{37}{120}awh.
\]
For $v>0$, choose the parameters in
\eqref{approx:eq:lower_parameters}:
\[
w=\min\{1/4,(v/a^2)^{1/3}\},
\qquad
h=\min\{1/4,\sqrt{v/w}\}.
\]
The case analysis following \eqref{approx:eq:lower_parameters}
shows that these choices satisfy $0<w,h\le1/4$, $h\ge aw$, and
\[
wh^2\le v,
\qquad
awh\ge\Gamma_a(v)/16.
\]
The resulting distribution and summary therefore give the lower
bound with constant $37/1920$.
At $v=0$, every admissible pair $(P,T)$ satisfies $v_T=0$,
so \eqref{approx:eq:intrinsic_upper} gives
$\Omega_\varepsilon(0)=0$. For $0<v\le a^2$, we have $\Gamma_a(v)=(av)^{2/3}$.
Hence, for each fixed $0<\varepsilon\le\log4$,
\eqref{approx:eq:modulus} gives
$\Omega_\varepsilon(v)\asymp(av)^{2/3}$ as $v\downarrow0$,
with comparison constants independent of $\varepsilon$.
Since $M_T=\E[M\mid T]$ and $0\le M\le1$, the law of total
variance gives
\[
v_T=\Var(M)-\Var(M_T)\le\Var(M)\le1/4.
\]
Consequently,
$\Omega_\varepsilon(v)=\Omega_\varepsilon(1/4)$ for $v\ge1/4$.
The comparison function $\Gamma_a$ becomes constant at $v=1$;
the bounds in \eqref{approx:eq:modulus} compare the two functions
up to universal constant factors. For $0<\varepsilon\le\log4$, the subfamily $h=aw$,
$0<w\le1/4$, satisfies
\[
 \Delta_\varepsilon(T;P)
 \ge\frac{37}{120}a u_T
 =\frac{37}{120}(a v_T)^{2/3}
 =\frac{37}{120}\delta_T^2
\]
by \eqref{approx:eq:lower_errors} and
\eqref{approx:eq:lower_gap}. Thus this family also attains,
up to universal constant factors, the absolute-error and
uniform-error bounds in \eqref{approx:eq:intrinsic_upper}.
These lower bounds concern particular distributions and
summaries. Example~\ref{rep:ex:three_point} shows that other
summaries can have positive reconstruction error and zero
deficiency.

The following example gives an exact asymptotic coefficient for
the $v_T^{2/3}$ dependence of the deficiency at a fixed privacy budget.
\begin{example}[An exact small-error coefficient]
\label{approx:ex:four_point}
Let $\varepsilon=\log2$ and $0<t\le1/8$.
The representation $H$ takes the values
$0,1/2-t,1/2+t,1$ with probabilities
$((1-t)/2,t/2,t/2,(1-t)/2)$, respectively, and $Y=H$.
Define the summary map by
\[
T(0)=0,\qquad
T(1/2-t)=T(1/2+t)=1/2,\qquad
T(1)=1.
\]
Since $Y=H$, we have $M=H$.
The equal probabilities of the two middle values give
$M_T=T(H)$. Hence
\[
v_T=\frac t2\,t^2+\frac t2\,t^2=t^3.
\]
Appendix~\ref{approx:app:four_point} computes the minimum private
prediction errors using $H$ and $T(H)$ and gives
\[
\Delta_{\log2}(T;P)
=\frac{(1-t+2t^2)^2}{36}
 -\frac{(1-t)^2}{4(9-t^2)}.
\]
Factoring this difference as in \eqref{approx:eq:four_point_gap}
and using $v_T^{2/3}=t^2$ gives
\[
\lim_{t\downarrow0}
\frac{\Delta_{\log2}(T;P)}{v_T^{2/3}}
=\frac{35}{324}.
\]
The left panel of Figure~\ref{exp:fig:geometry} compares this
exact deficiency with $(35/324)v_T^{2/3}$.
\end{example}
\section{Learning with Finitely Many Representation Values}
\label{sec:learning}

We study the minimax expected excess risk in \eqref{eq:minimax}
when the learner estimates both the channel and the decoder.
The encoder is public and fixed independently of the training data.
The representation $H$ takes values in the public set $[d]$.
The class $\mathcal P_d$ consists of all joint distributions
on $[d]\times[0,1]$. Some representation values may have
probability zero.

\subsection{Minimax Expected Excess Risk}
\label{learn:sec:benchmark}

Recall that $a=\rho^2=\tanh^2(\varepsilon/2)$. For the training
privacy budget $\alpha$, define
\begin{equation}\label{learn:eq:scales}
 \kappa=\tanh(\alpha/2),\qquad t=n\kappa,\qquad
 B(t)=\min\{1,t^{-2}\},\qquad L_d(t,a)=a\min\{1,d/t\},
\end{equation}
where the last two formulas apply for $t>0$.
At $t=0$, set $B(0)=1$ and $L_d(0,a)=a$.
Using the comparison function $\Gamma_a$ in
\eqref{approx:eq:gamma}, define
\begin{equation}\label{learn:eq:rate}
 S_{n,d}(\alpha,\varepsilon)
 =\frac1n+\frac a{\sqrt n}+\Gamma_a(d/n)+B(t)+L_d(t,a).
\end{equation}

\begin{theorem}[Minimax learning on a finite representation space]
\label{learn:thm:minimax}
For integers $d\ge4$ and $n\ge1$, finite $\alpha\ge0$, and
$0\le\varepsilon\le\log4$,
\begin{equation}\label{learn:eq:minimax}
 \frac{S_{n,d}(\alpha,\varepsilon)}{16384}
 \le \mathfrak R_{n,d}(\alpha,\varepsilon)
 \le \min\left\{\frac14,\,512S_{n,d}(\alpha,\varepsilon)\right\}.
\end{equation}
The lower bound allows any channel in
$\mathcal Q_\varepsilon([d])$ and any measurable decoder with
values in $[0,1]$. It remains valid for Bernoulli targets even
when the learner knows the input marginal.
Without prior knowledge of the input marginal or the conditional
target distribution, the learner in Section~\ref{learn:sec:algorithm}
has expected excess risk at most
$512S_{n,d}(\alpha,\varepsilon)$ uniformly over $\mathcal P_d$.
The constant prediction $1/2$ gives the bound $1/4$.
\end{theorem}
The upper and lower bounds in Theorem~\ref{learn:thm:minimax}
are proved in Appendices~\ref{learn:app:calibration} and
\ref{learn:app:lower}, respectively. The five terms in \eqref{learn:eq:rate} describe distinct sources
of worst-case expected excess risk. Estimating the overall target
mean contributes $n^{-1}$, even when the input is independent of
the target. Selecting among partitions whose private predictors
have nearly equal risks contributes $a n^{-1/2}$.
Uncertainty in the conditional means used to assign representation
values to groups contributes $\Gamma_a(d/n)$.
Training privacy adds the mean-estimation term $B(t)$ and the
term $L_d(t,a)$ for predictions that depend on the representation
value. These terms need not form an additive decomposition of a
particular learner's excess risk under a fixed distribution. The restriction $\varepsilon\le\log4$ is used to identify the
unrestricted optima needed in the lower-bound constructions.
The learner's $512S_{n,d}(\alpha,\varepsilon)$ guarantee and the
upper bound in \eqref{learn:eq:minimax} hold for every finite
$\varepsilon\ge0$ and every $d\ge1$.
The lower bounds involving $\Gamma_a(d/n)$ and $L_d(t,a)$ use
$d\ge4$.

\subsection{Learning the Channel and Decoder}
\label{learn:sec:algorithm}

Fix integers $n,d\ge1$ and finite $\alpha,\varepsilon\ge0$.
If $n=1$ or $t<1$, including $\alpha=0$, the learner releases
a one-output channel with decoder value $1/2$ and stops. Otherwise, the first $n_1=\lfloor n/2\rfloor$ records form the
pilot block. The learner uses this block to estimate the
conditional target means and order the representation values
by these estimates. It uses the remaining $N=\lceil n/2\rceil$
records for calibration, choosing the number of channel outputs,
the interval boundaries on the score range, and the decoder
values to minimize a private estimate of expected squared
prediction error. Only the fitted predictor is released. Set $\bar\alpha=\min\{1,\alpha\}$. On this branch,
$t\ge1$, so $0<\kappa\le\bar\alpha\le\alpha$.
Write $\Lap(b)$ for the centered Laplace distribution with
scale $b$. All noise variables below are mutually independent
and independent of the training data.

\emph{Private pilot.}
For each $i\in[d]$, compute
\[
 A_i=\sum_{\ell=1}^{n_1}Y_\ell\ind\{H_\ell=i\},\qquad
 B_i=\sum_{\ell=1}^{n_1}(1-Y_\ell)\ind\{H_\ell=i\}.
\]
Add $\Lap(2/\bar\alpha)$ noise to each of the $2d$ coordinates,
clip negative values to zero, and denote the results by
$\widetilde A_i,\widetilde B_i$. Define
\begin{equation}\label{learn:eq:pilot}
 \widetilde s_i=
 \frac{\widetilde A_i+1/2}{\widetilde A_i+\widetilde B_i+1},
 \qquad \widetilde s:[d]\to[0,1],\quad
 \widetilde s(i)=\widetilde s_i.
\end{equation}
Every representation value receives a score, including those
absent from the pilot block. Each record contributes a
nonnegative vector of $\ell_1$ norm one to
$(A_1,\ldots,A_d,B_1,\ldots,B_d)$. The replacement $\ell_1$
sensitivity of this vector is therefore at most two.
The Laplace mechanism gives pure $\bar\alpha$-central
differential privacy for the noisy vector. Clipping and
computing $\widetilde s$ through \eqref{learn:eq:pilot}
preserve this guarantee by postprocessing.

\emph{Private calibration moments.}
Let $\widehat P$ be the empirical distribution of the calibration
records. For each $i\in[d]$, define the fractional histogram entries
\[
 \widehat z_{i1}
 =\frac1N\sum_{\ell=n_1+1}^{n}Y_\ell\ind\{H_\ell=i\},
 \qquad
 \widehat z_{i0}
 =\frac1N\sum_{\ell=n_1+1}^{n}(1-Y_\ell)\ind\{H_\ell=i\}.
\]
The calibration sample mean is
\[
 \widehat\mu
 =\frac1N\sum_{\ell=n_1+1}^{n}Y_\ell
 =\sum_{i=1}^d\widehat z_{i1}.
\]
The law on $[d]\times\{0,1\}$ assigning probability
$\widehat z_{ib}$ to $(i,b)$ has the same input probabilities
$\widehat P(H=i)$ and target moments
$\E_{\widehat P}[Y\ind\{H=i\}]$ as $\widehat P$.
Expanding the square in \eqref{eq:risk} shows that replacing
$\widehat P$ by this law adds
$\widehat\mu-\E_{\widehat P}[Y^2]$ to the risk of every predictor.
This quantity is independent of the predictor, so the replacement
preserves the minimizers of empirical risk. For $i\in[d]$ and $b\in\{0,1\}$, form
\begin{align}
 \overline z_{ib}
 &=\widehat z_{ib}+\xi_{ib},&
 \xi_{ib}&\sim\Lap\!\left(\frac4{N\bar\alpha}\right),\notag\\
 \widetilde\mu
 &=\clip_{[0,1]}(\widehat\mu+\xi_\mu),&
 \xi_\mu&\sim\Lap\!\left(\frac2{N\bar\alpha}\right).
 \label{learn:eq:calibration-noise}
\end{align}
Each calibration record contributes a nonnegative vector of
$\ell_1$ norm $1/N$ to $\widehat z$ and a value in $[0,1/N]$
to $\widehat\mu$. Their replacement sensitivities are therefore
at most $2/N$ in $\ell_1$ and $1/N$ in absolute value, respectively.
The joint histogram mechanism and the mean mechanism each use
privacy budget $\bar\alpha/2$. By composition, the pair
$(\overline z,\widetilde\mu)$ satisfies pure
$\bar\alpha$-central differential privacy. Estimating the mean
separately keeps its noise scale independent of $d$. Replace each negative entry of $\overline z$ by zero. Rescale
column $1$ to have sum $\widetilde\mu$ and column $0$ to have
sum $1-\widetilde\mu$. If a clipped column has sum zero, place
its entire prescribed mass at the public representation value $1$.
Denote the resulting probability array by $\widetilde z$ and define
\[
 \widetilde p_i=\widetilde z_{i0}+\widetilde z_{i1},
 \qquad
 \widetilde q_i=\widetilde z_{i1}.
\]
Let $\widetilde P$ be the law on $[d]\times\{0,1\}$ defined by
$\widetilde P(H=i,Y=b)=\widetilde z_{ib}$.
Its target mean is $\widetilde\mu$.
The clipping and rescaling operations preserve the calibration
privacy guarantee by postprocessing.

\emph{Optimization over ordered intervals.}
For a fixed score map $s:[d]\to[0,1]$, define
$\mathcal C_\rho(s)$ to be the class of predictors based on
partitions of $[0,1]$ into $k\ge1$ successive intervals.
Each internal endpoint belongs to the interval on its right.
At input $h$, the channel applies randomized response as in
\eqref{rep:eq:rr} to the index of the interval containing $s(h)$.
The decoder values are real and satisfy
$g_1\le\cdots\le g_k$ and $g_k-g_1\le\rho$.
For this comparison class, extend \eqref{eq:risk} to real
decoder values. This permits the common shifts used in the
proof of Lemma~\ref{learn:lem:calibration}. The learner uses $s=\widetilde s$. If $\varepsilon=0$, it releases
a one-output channel with decoder value $\widetilde\mu$ and stops. For $\varepsilon>0$, let $x_1<\cdots<x_{d_s}$ be the distinct
values of $s(H)$ having positive probability under $\widetilde P$.
Define the corresponding groups of representation values by
\[
 C_\ell=\{h\in[d]:s(h)=x_\ell\},
 \qquad \ell=1,\ldots,d_s.
\]
For a nonempty interval $I\subseteq\{1,\ldots,d_s\}$ of
consecutive group indices, define
\[
 \widetilde p_I
 =\sum_{\ell\in I}\sum_{h\in C_\ell}\widetilde p_h,
 \qquad
 \widetilde q_I
 =\sum_{\ell\in I}\sum_{h\in C_\ell}\widetilde q_h.
\]
With $c=e^\varepsilon-1$, define
\begin{equation}\label{learn:eq:interval}
 G(I)=\frac{(\widetilde\mu+c\widetilde q_I)^2}
              {1+c\widetilde p_I},
 \qquad
 \eta(I)=\frac{\widetilde\mu+c\widetilde q_I}
              {1+c\widetilde p_I}.
\end{equation}
For a partition of the group indices into successive nonempty
intervals $I_1,\ldots,I_k$, extend the assignment to all scores
as specified below and let $Q$ apply randomized response to the
selected interval index. By \eqref{rep:eq:rr}, the conditional-mean
decoder under $\widetilde P$ satisfies
\[
 g_j=\E_{\widetilde P,Q}[Y\mid Z=j]=\eta(I_j)\in[0,1],
 \qquad j=1,\ldots,k.
\]
Substituting these values into \eqref{learn:eq:ordered-risk}
and using $\E_{\widetilde P}[Y^2]=\widetilde\mu$ gives
\[
 R_{\widetilde P}(Q,g)
 =\widetilde\mu-\frac1{k+c}\sum_{j=1}^k G(I_j).
\]
Lemma~\ref{learn:lem:ordered} in
Appendix~\ref{learn:app:ordered} shows that the minimum over
$\mathcal C_\rho(s)$ is attained by such a partition with
$k\le\min\{d_s,K_\varepsilon\}$ and
$\eta(I_1)\le\cdots\le\eta(I_k)$.
Every randomized-response output has positive probability under
$\widetilde P$, so Lemma~\ref{approx:lem:contraction} bounds the
span of each candidate's conditional-mean decoder by $\rho$.
Thus no additional span constraint is needed in the search. For fixed $k$, the dynamic program maximizes
$\sum_{j=1}^k G(I_j)$ over partitions with nondecreasing values
$\eta(I_j)$. For integers $0\le i<j\le d_s$, write
$(i,j]=\{i+1,\ldots,j\}$.
Let $E[k,i,j]$ be the maximum of this sum over partitions of
the first $j$ groups into $k$ nonempty intervals with
nondecreasing conditional-mean decoder values and final interval
$(i,j]$. For $k\ge2$, the preceding interval must end at $i$, so
\begin{equation}\label{learn:eq:dp}
 E[k,i,j]=G((i,j])+
 \max_{\substack{0\le v<i\\
                 \eta((v,i])\le\eta((i,j])}}
 E[k-1,v,i].
\end{equation}
Set $E[1,0,j]=G((0,j])$ for $j=1,\ldots,d_s$.
Infeasible states and maxima over empty sets have value $-\infty$. To minimize the risk across output counts, maximize
$E[k,i,d_s]/(k+c)$ over
$1\le k\le\min\{d_s,K_\varepsilon\}$ and $0\le i<d_s$.
Resolve ties by a fixed public rule.
Write $\widehat k$ for the selected output count and backtrack
to recover the intervals
$\widehat I_1,\ldots,\widehat I_{\widehat k}$. Place each internal boundary at the first score in the interval
on its right. The resulting interval-index map on $[0,1]$ is
\[
 \widehat b(x)
 =1+\sum_{j=2}^{\widehat k}
       \ind\{x\ge x_{\min\widehat I_j}\},
 \qquad x\in[0,1].
\]
When $\widehat k=1$, the sum is empty and $\widehat b(x)=1$.
This definition assigns each boundary to the interval on its
right and specifies an index even at scores having probability
zero under $\widetilde P$.
Release
\begin{equation}\label{learn:eq:fitted-channel}
 \widehat Q(z\mid h)=
 \frac{1+c\ind\{z=\widehat b(\widetilde s(h))\}}{\widehat k+c},
 \qquad
 \widehat g(z)=\widehat g_z=\eta(\widehat I_z),
\end{equation}
for $h\in[d]$ and $z=1,\ldots,\widehat k$.

\begin{proposition}[Exact optimization, privacy, and computation]
\label{learn:prop:algorithm}
Whenever the learner performs calibration, the fitted predictor
minimizes $R_{\widetilde P}(Q,g)$ over
$\mathcal C_\rho(\widetilde s)$.
The algorithm releasing $(\widehat Q,\widehat g)$ satisfies pure
$\alpha$-central differential privacy under replacement of one
complete training record $(H_i,Y_i)$.
Every realized channel $\widehat Q$ satisfies pure
$\varepsilon$-local differential privacy on $[d]$.
The construction uses
$O(n+K_\varepsilon d^2\log(d+1))$ arithmetic operations and
comparisons, and $O(K_\varepsilon d^2)$ working storage.
For $0\le\varepsilon\le\log4$, these bounds reduce to
$O(n+d^2\log(d+1))$ and $O(d^2)$, respectively.
\end{proposition}

\begin{proof}
\emph{Optimization.}
Suppose the learner performs calibration.
For $\varepsilon>0$, Lemma~\ref{learn:lem:ordered}, applied
with $s=\widetilde s$, shows that \eqref{learn:eq:dp} followed
by maximization of $E[k,i,d_s]/(k+c)$ attains the minimum over
$\mathcal C_\rho(\widetilde s)$.
At $\varepsilon=0$, the same lemma gives the optimal constant
decoder $\widetilde\mu$.

\emph{Training privacy.}
If $n=1$ or $t<1$, the learner returns the fixed prediction
$1/2$, independently of the training records.
On the remaining branch, replacing one pilot record affects
the fitted predictor only through the
$\bar\alpha$-private score map.
With the calibration records fixed, fitting the predictor is
postprocessing of this map. Replacing one calibration record leaves the distribution of
the score map unchanged. Conditional on that map, the histogram
and mean mechanisms in \eqref{learn:eq:calibration-noise}
use total privacy budget $\bar\alpha$ by composition.
Repairing the histogram and fitting the predictor preserve
this guarantee by postprocessing. Averaging over the unchanged
distribution of the score map preserves the same privacy bound.
The split is fixed independently of the data, so replacing one
record affects only one block. The fitted predictor therefore
satisfies pure $\bar\alpha$-central differential privacy, and
$\bar\alpha\le\alpha$.

\emph{Query privacy.}
Fix a realized predictor. For the channel in
\eqref{learn:eq:fitted-channel}, every $h,h'\in[d]$ and
$z\in\{1,\ldots,\widehat k\}$ satisfy
\[
 \widehat Q(z\mid h)
 \le\frac{e^\varepsilon}{\widehat k+c}
 \le e^\varepsilon\widehat Q(z\mid h').
\]
Summing over any output set gives \eqref{eq:query-privacy}.
A one-output channel satisfies this condition directly.

\emph{Computation.}
Computing the moments takes $O(n+d)$ operations and sorting
the scores takes $O(d\log(d+1))$ comparisons.
Prefix sums give $G(I)$ and $\eta(I)$ in constant time per
interval. For each pair $(k,i)$ with $k\ge2$, sort the predecessor states
by $\eta((v,i])$. Store the prefix maxima of $E[k-1,v,i]$
together with their maximizing predecessor indices.
For each $j>i$, binary search identifies the prefix satisfying
$\eta((v,i])\le\eta((i,j])$. Its stored maximum evaluates the
transition in \eqref{learn:eq:dp}. There are at most $d$ predecessors and $d$ successor states
for each pair $(k,i)$, so sorting and evaluating all these
transitions takes $O(d\log(d+1))$ operations and comparisons.
There are $O(K_\varepsilon d)$ such pairs, giving the stated
time bound. Storing the $O(K_\varepsilon d^2)$ state values and their
maximizing predecessor indices gives the stated working-storage
bound and permits backtracking.
For $0\le\varepsilon\le\log4$, the definition in
Section~\ref{sec:representation} gives $K_\varepsilon\le9$.
\end{proof}
The analysis assumes exact arithmetic and the stated noise
distributions. Privacy of an implementation using finite
precision requires separate verification. For a fixed realized predictor, prediction at input $h$ samples
$Z\sim\widehat Q(\cdot\mid h)$ and releases $Z$ or
$\widehat g(Z)$. Releasing $\widehat g(Z)$ preserves local
privacy by postprocessing.
The channel row $\widehat Q(\cdot\mid h)$ and the conditional
mean prediction
\[
 \sum_{z=1}^{\widehat k}
     \widehat Q(z\mid h)\widehat g(z)
\]
are deterministic functions of $h$.
If either function is nonconstant, releasing it violates
\eqref{eq:query-privacy} for finite $\varepsilon$, because
some output event then has probabilities one and zero at
two inputs.
\subsection{Proof Outline for the Minimax Bounds}
\label{learn:sec:proof-outline}

\emph{Upper bound.}
Fix $P\in\mathcal P_d$.
If $n=1$ or $t<1$, the learner predicts $1/2$.
Its excess risk is at most $1/4$, and
$S_{n,d}(\alpha,\varepsilon)\ge1$ because
$1/n=1$ or $B(t)=1$. Suppose $n\ge2$ and $t\ge1$.
To separate sampling error from the effect of privacy noise,
define the pilot scores before noise is added by
\[
 s(i)=s_i=\frac{A_i+1/2}{A_i+B_i+1},
 \qquad i\in[d].
\]
Lemma~\ref{learn:lem:routing} in Appendix~\ref{learn:app:pilot}
gives
\begin{equation}\label{learn:eq:pilot-moments}
 \begin{aligned}
 v&=\E[(M-s(H))^2]
 \le\min\left\{\frac14,\frac{d}{4(n_1+1)}\right\},\\
 u&=\E[|\widetilde s(H)-s(H)|]
 \le\min\left\{1,\frac{4d}{\bar\alpha(n_1+1)}\right\}.
 \end{aligned}
\end{equation}
The expectations average over the pilot records, the pilot
noise where applicable, and an independent $H\sim P_H$. For $\varepsilon>0$, choose a codebook $g^\star$ with distinct
prediction values satisfying $L_H(g^\star)=V_\varepsilon(P;H)$,
as in Lemma~\ref{rep:lem:finite}.
At $\varepsilon=0$, take $g^\star=(\mu)$.
The comparison predictor $(Q_{g^\star,\widetilde s},g^\star)$
in \eqref{approx:eq:score_channel} uses the private score to
select an index before randomized response and keeps the
decoder $g^\star$ fixed.
By bounding the expected increase in squared loss caused by
crossing codebook midpoints, Lemma~\ref{learn:lem:routing} gives
\begin{equation}\label{learn:eq:routing}
 \E[R_P(Q_{g^\star,\widetilde s},g^\star)]
 -V_\varepsilon(P;H)
 \le\min\{2a\sqrt v,16(av)^{2/3}\}+4au.
\end{equation}
The outer expectation averages over the pilot records and
their privacy noise.
At $\varepsilon=0$, the comparison predictor uses the true
mean $\mu$, so its excess risk is zero.
The learner estimates this mean by $\widetilde\mu$. The comparison predictor belongs to
$\mathcal C_\rho(\widetilde s)$.
For one output, use the single interval $[0,1]$.
Otherwise, Lemma~\ref{approx:lem:contraction} bounds the
decoder span by $\rho$.
To assign midpoint ties to the smaller index, place each
interval boundary to the right of the corresponding codebook
midpoint, with no attained score between them or at the new
boundary. Such boundaries exist because $\widetilde s([d])$
is finite and the codebook midpoints lie in $(0,1)$.
The upper-bound proof in Appendix~\ref{learn:app:calibration}
gives the precise construction. Conditional on $\widetilde s$, the calibration records remain
independent draws from $P$, independent of the calibration noise.
Write $\Lambda$ for the sum of the four terms following the
infimum in \eqref{learn:eq:calibration-bound}.
Applying Lemma~\ref{learn:lem:calibration} to the fixed
realization of $\widetilde s$ and using
$(Q_{g^\star,\widetilde s},g^\star)\in
\mathcal C_\rho(\widetilde s)$ gives
\[
 \E[R_P(\widehat Q,\widehat g)\mid\widetilde s]
 \le
 \inf_{(Q,g)\in\mathcal C_\rho(\widetilde s)}
 R_P(Q,g)+\Lambda
 \le R_P(Q_{g^\star,\widetilde s},g^\star)+\Lambda.
\]
In the proof of Lemma~\ref{learn:lem:calibration}, the variation bounds \eqref{learn:eq:variation} apply to decoders with
$\E_{\widetilde P,Q}[g(Z)]=\widetilde\mu$.
They control the predictor-dependent part of the loss in
\eqref{learn:eq:centered-loss}.
Conditional on $\widetilde s$, the empirical error bound
\eqref{learn:eq:empirical-process} depends only on errors
in estimating
\[
 \Pp(\widetilde s(H)\le x\mid\widetilde s),
 \qquad
 \E[Y\ind\{\widetilde s(H)\le x\}\mid\widetilde s],
\]
uniformly in $x$.
The expectation bounds in \eqref{learn:eq:cdf-mean}, derived
from the Dvoretzky--Kiefer--Wolfowitz inequality
\citep{massart1990}, give the term of order $a/\sqrt N$
in $\Lambda$. Averaging the conditional risk bound over the pilot and
subtracting $V_\varepsilon(P;H)$ bounds the learner's expected
excess risk by the right side of \eqref{learn:eq:routing}
plus $\Lambda$.
Substituting \eqref{learn:eq:pilot-moments} and using
$n_1+1,N\ge n/2$ and $n\bar\alpha\ge t\ge1$ gives
$512S_{n,d}(\alpha,\varepsilon)$.
The upper-bound proof in Appendix~\ref{learn:app:calibration}
verifies the coefficients. This bound holds uniformly over $\mathcal P_d$.
Choosing between the learner and the constant prediction $1/2$
using the public bounds $512S_{n,d}(\alpha,\varepsilon)$ and
$1/4$ uses no training data and gives the upper bound in
\eqref{learn:eq:minimax}.

\emph{Lower bound.}
Each construction uses Bernoulli targets and a common input
marginal within the family of distributions being compared.
Part~(i) of Lemma~\ref{learn:lem:ordinary} gives the lower bound
$1/(128n)$ by taking $H$ independent of $Y$ and varying the
target mean. Part~(ii) uses three equally probable representation values
with conditional means $(1/4,1/2,3/4)$.
For $0<\varepsilon\le\log4$, randomized response on either
consecutive binary partition, followed by its conditional-mean
decoder, gives an optimal predictor under this law, by the
calculation leading to \eqref{learn:eq:selection-oracle}.
Keeping both channels and decoders fixed while perturbing the
middle mean by $\pm1/(4\sqrt n)$ changes their risks in opposite
directions.
By \eqref{learn:eq:selection-risk}, the risks of any fixed
admissible predictor under the two perturbations average to its
risk at the unperturbed law. This average is at least the minimum
private prediction error under that law. At each perturbation,
the smaller of the two binary predictors' risks bounds the
corresponding minimum private prediction error from above.
These comparisons give a lower bound on the sum of the fixed
predictor's two excess risks.
The sample-overlap inequality \eqref{learn:eq:sample-overlap}
then gives the lower bound $a/(108\sqrt n)$ for any learner. For the two terms involving $d$, use the family defined after
\eqref{learn:eq:paired-conditions}, with $w,h$ satisfying those
conditions. It contains $d_0=\lfloor(d-2)/2\rfloor$ pairs of
representation values, each with probability $w/d_0$.
Within pair $i$, a sign $\Omega_i$ determines which member has
conditional mean $1/2+h$ and which has mean $1/2-h$.
Give $\Omega=(\Omega_1,\ldots,\Omega_{d_0})$ the uniform prior
on $\{-1,1\}^{d_0}$. Let $W$ be a statistic of the training sample and the learner's
independent randomness. If
$\E[|\E[\Omega_i\mid W]|]\le1/16$ for every $i=1,\ldots,d_0$,
Lemma~\ref{learn:lem:paired} gives expected excess risk at least
$awh/6$, averaged over the sign prior, for any learner that
chooses an admissible predictor using only $W$ and additional
independent randomness.
The worst-case expected excess risk is at least this prior
average. In that lemma's proof, the minimum private prediction error
under the conditional law of a test pair given $W$ bounds
the learner's conditional expected prediction error from below.
For each sign vector, the risk of a feasible binary predictor
bounds the corresponding minimum private prediction error from
above. Subtracting these upper bounds from the lower bound
on the learner's error, then averaging over $W$, gives the
claimed excess-risk bound. By \eqref{learn:eq:posterior-tv}, each expected absolute
posterior sign mean equals the total variation distance between
the laws of $W$ given $\Omega_i=1$ and $\Omega_i=-1$.
With $W=D$, the parameter choices in the proof of
Lemma~\ref{learn:lem:public-complexity} make these distances
at most $1/16$ and yield the lower bound involving
$\Gamma_a(d/n)$.
With $W=\mathcal A(D)$, the parameter choices in part~(ii) of
Lemma~\ref{learn:lem:private-costs}, together with
\eqref{learn:eq:private-coupling}, establish the same posterior
condition and yield the bound involving $L_d(t,a)$.
Part~(i) applies the coupling bound to mean estimation to obtain
the bound involving $B(t)$.
These training-privacy comparisons use testing and coupling
methods studied by \citet{acharya2021,lalanne2023}. Combining \eqref{learn:eq:ordinary-lower} with the two bounds
in Lemma~\ref{learn:lem:private-costs} gives the lower bound
in \eqref{learn:eq:minimax}, as shown in the lower-bound proof
in Appendix~\ref{learn:app:lower}.

\subsection{Privacy Endpoints, Consistency, and Fixed Summaries}
\label{learn:sec:consequences}

\begin{proposition}[Zero privacy budgets and a constant representation]
\label{learn:prop:endpoints}
Fix integers $n,d\ge1$ and finite $\alpha,\varepsilon\ge0$.
Then $\mathfrak R_{n,d}(0,\varepsilon)=1/4$.
If $\varepsilon=0$ or $d=1$, then
\[
 \mathfrak R_{n,d}(\alpha,\varepsilon)\asymp n^{-1}+B(t),
 \qquad t=n\tanh(\alpha/2),
\]
with universal comparison constants.
\end{proposition}
\emph{Proof outline.}
The complete proof of Proposition~\ref{learn:prop:endpoints}
is given in Appendix~\ref{learn:app:endpoints}. At $\alpha=0$, \eqref{learn:eq:private-coupling} implies that
the released predictor has the same distribution under the
constant-target laws $Y=0$ and $Y=1$ with a common input marginal.
The test representation is independent of the released predictor
and has the same marginal under both laws.
Hence the randomized prediction $U=g_\Theta(Z)$ also has
the same distribution under both laws.
Under each law, the minimum private prediction error is zero.
The average of the learner's two expected squared errors is
\[
 \frac12\E[U^2+(1-U)^2]
 =\frac14+\E[(U-1/2)^2]\ge\frac14.
\]
The constant prediction $1/2$ has squared loss at most $1/4$
for every $Y\in[0,1]$, so it attains this minimax bound. If $\varepsilon=0$ or $d=1$, the output of any fixed admissible
channel is independent of $Y$. The squared-loss decomposition
then gives $V_\varepsilon(P;H)=\Var(Y)$.
A learner that releases a one-output predictor with decoder
value $\widehat g(1)$ therefore has expected excess risk
\[
 \E[(\widehat g(1)-\mu)^2],
 \qquad \mu=\E[Y],
\]
where the expectation averages over the training sample and
the learner's randomness.
The mean-estimation lower bounds and a private estimate of
$\mu$ give the stated order $n^{-1}+B(t)$, as detailed in
Appendix~\ref{learn:app:endpoints}.
\begin{corollary}[Uniform consistency]
\label{learn:cor:consistency}
For each integer $n\ge1$, let $d_n\ge4$ be an integer,
$0\le\varepsilon_n\le\log4$, and $0\le\alpha_n<\infty$.
Define
\[
 a_n=\tanh^2(\varepsilon_n/2),
 \qquad
 t_n=n\tanh(\alpha_n/2).
\]
As $n\to\infty$,
$\mathfrak R_{n,d_n}(\alpha_n,\varepsilon_n)\to0$
if and only if
\begin{equation}\label{learn:eq:consistency}
 t_n\longrightarrow\infty,
 \qquad
 L_{d_n}(t_n,a_n)\longrightarrow0.
\end{equation}
If $\varepsilon_n=\varepsilon$ for a fixed
$0<\varepsilon\le\log4$, these conditions are equivalent to
$t_n/d_n\to\infty$.
If $\varepsilon_n\to0$, they are equivalent to
$t_n\to\infty$, regardless of the growth of $d_n$.
\end{corollary}

\begin{proof}
Write $L_n=L_{d_n}(t_n,a_n)$.
If the minimax expected excess risk tends to zero, the lower
bound in Theorem~\ref{learn:thm:minimax} and the nonnegativity
of the terms in \eqref{learn:eq:rate} give
$B(t_n)\to0$ and $L_n\to0$.
By \eqref{learn:eq:scales}, $B(t_n)\to0$ is equivalent to
$t_n\to\infty$. Conversely, suppose \eqref{learn:eq:consistency} holds.
Then $B(t_n)\to0$.
For all sufficiently large $n$, we have $0<t_n\le n$.
Equations~\eqref{approx:eq:gamma} and \eqref{learn:eq:scales}
therefore give
\[
 \begin{aligned}
 \Gamma_{a_n}(d_n/n)
 &\le a_n\min\{1,\sqrt{d_n/n}\}\\
 &\le a_n\min\{1,\sqrt{d_n/t_n}\}
 =\sqrt{a_nL_n}
 \le\sqrt{L_n}\longrightarrow0.
 \end{aligned}
\]
Also $n^{-1}+a_n n^{-1/2}\to0$ since $0\le a_n\le1$.
Thus all five terms in \eqref{learn:eq:rate} tend to zero,
and the upper bound in Theorem~\ref{learn:thm:minimax} gives
$\mathfrak R_{n,d_n}(\alpha_n,\varepsilon_n)\to0$. For fixed positive $\varepsilon$, $a_n$ is a positive constant.
When $t_n>0$,
\[
 L_n=a_n\min\{1,d_n/t_n\}.
\]
Consequently, \eqref{learn:eq:consistency} implies
$t_n/d_n\to\infty$.
Conversely, $t_n/d_n\to\infty$ implies $t_n\to\infty$
because $d_n\ge4$, and the displayed formula then gives
$L_n\to0$. If $\varepsilon_n\to0$, then $a_n\to0$ and
$L_n\le a_n\to0$ for every sequence $(d_n)$.
Hence \eqref{learn:eq:consistency} reduces to $t_n\to\infty$.
\end{proof}
For a fixed integer $d\ge4$ and fixed privacy budgets
$0<\alpha<\infty$ and $0<\varepsilon\le\log4$,
Theorem~\ref{learn:thm:minimax} gives minimax expected excess
risk of order $n^{-1/2}$ as $n\to\infty$.
Indeed, $B(t)=O(n^{-2})$, $L_d(t,a)=O(n^{-1})$, and
$\Gamma_a(d/n)\le(ad/n)^{2/3}=o(n^{-1/2})$.
Together with $n^{-1}=o(n^{-1/2})$ and $a>0$, these bounds
show that the partition-selection term $a/\sqrt n$
determines the rate. When the query privacy budget varies with $n$, consistency
is measured relative to $V_{\varepsilon_n}(P;H)$.
For a fixed $P$, decreasing the query privacy budget restricts
the admissible channels. This minimum prediction error can
therefore increase while the learner's expected excess risk
tends to zero.

\begin{corollary}[Learning from a fixed summary]
\label{learn:cor:fixed-statistic}
The representation space $\mathcal H$ is standard Borel,
and $P$ is a joint distribution of $(H,Y)$ on
$\mathcal H\times[0,1]$.
The summary map $T:\mathcal H\to[d_T]$ is public, deterministic,
measurable, and fixed independently of the training data,
where $d_T\ge1$ is a public integer. For an integer $n\ge1$, finite $\alpha\ge0$, and
$0\le\varepsilon\le\log4$, the predictor
$(\widehat Q_T,\widehat g_T)$ is returned by the algorithm in
Section~\ref{learn:sec:algorithm} with representation space
$[d_T]$, training records $(T(H_i),Y_i)_{i=1}^n$,
training privacy budget $\alpha$, and query privacy budget
$\varepsilon$. When $n=1$ or $n\tanh(\alpha/2)<1$, the learner returns a
predictor with one output and decoder value $1/2$ and stops.
Otherwise, private estimates of the conditional target means
from the first $\lfloor n/2\rfloor$ transformed records determine
an ordering of the summary values.
The remaining records provide a sanitized calibration law
with target mean $\widetilde\mu$.
If $\varepsilon=0$, the learner returns a one-output channel
with decoder value $\widetilde\mu$ and stops.
For $\varepsilon>0$, the number of outputs, consecutive groups
in this order, and decoder values are selected by the ordered
optimization that minimizes squared prediction error under
this law.
The fitted channel applies randomized response to the selected
group index. The corresponding predictor on $\mathcal H$ is
\[
 \widehat Q(B\mid h)=\widehat Q_T(B\mid T(h)),
 \qquad \widehat g=\widehat g_T,
\]
for every $h\in\mathcal H$ and measurable output set $B$.
Its expected excess risk satisfies
\begin{equation}\label{learn:eq:fixed-statistic}
 \E[R_P(\widehat Q,\widehat g)]-V_\varepsilon(P;H)
 \le\Delta_\varepsilon(T;P)
       +512S_{n,d_T}(\alpha,\varepsilon),
\end{equation}
where the outer expectation averages over the training sample
$D\sim P^n$ and the learner's randomness.
The algorithm releasing $(\widehat Q,\widehat g)$ satisfies pure
$\alpha$-central differential privacy under replacement of one
complete record $(H_i,Y_i)$.
Every realized channel $\widehat Q$ satisfies pure
$\varepsilon$-local differential privacy on $\mathcal H$.
\end{corollary}

\begin{proof}
The transformed training records are independent with common
law $P_T$, the joint distribution of $(T(H),Y)$.
For every realized predictor, the definition of risk in
\eqref{eq:risk} gives
\[
 R_P(\widehat Q,\widehat g)
 =R_{P_T}(\widehat Q_T,\widehat g_T).
\]
By \eqref{eq:summary-oracle}, $V_\varepsilon(P;T)$ is the
minimum private prediction error under $P_T$.
Consequently, the definition of deficiency in
\eqref{eq:deficiency} gives
\[
 \E[R_P(\widehat Q,\widehat g)]-V_\varepsilon(P;H)
 =\Delta_\varepsilon(T;P)
   +\bigl\{\E[R_{P_T}(\widehat Q_T,\widehat g_T)]
                   -V_\varepsilon(P;T)\bigr\}.
\]
The expression in braces is the learner's expected excess risk
under $P_T\in\mathcal P_{d_T}$.
The upper-bound proof of Theorem~\ref{learn:thm:minimax} in
Appendix~\ref{learn:app:calibration} bounds it by
$512S_{n,d_T}(\alpha,\varepsilon)$ for every $d_T\ge1$,
proving \eqref{learn:eq:fixed-statistic}. Replacing one original record changes at most one transformed
record. Proposition~\ref{learn:prop:algorithm} therefore gives
pure $\alpha$-central differential privacy for the release of
$(\widehat Q_T,\widehat g_T)$ as a function of the original
training records.
Constructing $(\widehat Q,\widehat g)$ from this predictor and
the fixed public map $T$ is postprocessing, so the same training
privacy guarantee holds for its release. For every realized predictor,
Proposition~\ref{learn:prop:algorithm} also gives pure
$\varepsilon$-local differential privacy for $\widehat Q_T$
on $[d_T]$.
Hence, for every $h,h'\in\mathcal H$ and measurable output set $B$,
\[
 \widehat Q(B\mid h)
 =\widehat Q_T(B\mid T(h))
 \le e^\varepsilon\widehat Q_T(B\mid T(h'))
 =e^\varepsilon\widehat Q(B\mid h').
\]
This proves query privacy on all of $\mathcal H$.
\end{proof}

In \eqref{learn:eq:fixed-statistic},
$\Delta_\varepsilon(T;P)$ measures the increase in minimum
private prediction error caused by replacing $H$ with $T(H)$
under the same query privacy budget $\varepsilon$.
The term $512S_{n,d_T}(\alpha,\varepsilon)$ bounds the learner's
expected excess risk relative to $V_\varepsilon(P;T)$.
At $\varepsilon=0$,
$V_0(P;H)=V_0(P;T)=\Var(Y)$, so $\Delta_0(T;P)=0$.
For $\varepsilon>0$, \eqref{approx:eq:intrinsic_upper} bounds
the deficiency in terms of the reconstruction errors
$u_T$, $v_T$, and $\delta_T$ between $M$ and
$M_T=\E[M\mid T(H)]$.
\section{Experiments}
\label{sec:experiments}

Exact calculations on finite distributions illustrate the increase
in minimum private prediction error caused by replacing $H$ with
a deterministic summary $T(H)$.
Simulations compare an implementation of the pilot and calibration
method in Section~\ref{learn:sec:algorithm} with alternative
learning methods. These include variants that change representation
ordering or target-mean estimation and a method fitted without
training privacy.
The results concern the tested distributions and privacy budgets.
Appendix~\ref{app:empirical} gives the configuration grid, method
definitions, privacy accounting, additional diagnostics, and
measurements of fitting time and memory allocation.
The code and recorded numerical results are available in the
software repository~\citep{opr2026}.

\subsection{Design and Evaluation}

The learning simulations comprise 50 configurations, with 256
independently drawn training data sets per configuration and six
methods fitted to each data set. This gives 12,800 training data
sets and 76,800 fitted predictors.
Of the 50 configurations, 26 concern the balanced family described
below, four concern the uneven family, and 20 concern the local
alternatives in Appendix~\ref{exp:app:local_alternatives}.

For each simulation law $P$, $p_i=\Pp_P(H=i)$ and
$Y\mid H=i\sim\operatorname{Ber}(m_i)$ for $i\in[d]$.
For a realized fitted predictor $(\widehat Q,\widehat g)$ with
outputs $z=1,\ldots,k$, \eqref{eq:risk} and the conditional
variance of the Bernoulli target give
\begin{equation}\label{exp:eq:risk}
 R_P(\widehat Q,\widehat g)
 =\sum_{i=1}^d p_i\left[m_i(1-m_i)
   +\sum_{z=1}^k\widehat Q(z\mid i)
      \bigl(m_i-\widehat g(z)\bigr)^2\right].
\end{equation}
This calculation averages over a fresh test pair and the randomized
query output under the known simulation law.
For each method and fixed configuration, the reported mean risk
averages \eqref{exp:eq:risk} over the 256 fits.
The reported mean excess risk subtracts $V_\varepsilon(P;H)$.
Within each replicate, the methods share the training sample and
use random-number generators initialized from the same noise seed.
Different configurations use independent training samples, including
when the same parameter values occur in more than one sweep.

For each method and fixed configuration, approximate pointwise
95\% Monte Carlo confidence intervals use empirical standard errors
and Student-$t$ critical values.
Paired intervals use the within-replicate differences computed as
comparator risk minus the risk of pilot and calibration.
Positive differences therefore favor pilot and calibration.
The local-alternative plots give equal weight to the estimates for
positive and negative perturbations, using 256 fits per sign.
Their intervals use the two sample variances and
Welch--Satterthwaite degrees of freedom.
These intervals quantify uncertainty in expected risks or expected
risk differences over training samples and fitting randomness.
No correction for multiple comparisons is applied.
Appendix~\ref{app:empirical} gives the interval formulas.

\emph{Distribution families.}
The balanced family has $p_i=1/d$ and conditional target means
evenly spaced from $0.05$ to $0.95$.
All tested values of $d$ are powers of two.
The increasing list of means is indexed from $0$ to $d-1$.
Representation value $i$ receives the mean whose index is obtained
by reversing the $\log_2d$ binary digits of $i-1$, including
leading zeros.
Separate sweeps vary $n$, $d$, $\alpha$, and $\varepsilon$, with
the other parameters fixed at their defaults
$(n,d,\alpha,\varepsilon)=(2048,16,1,\log4)$.
The uneven family has $d=32$, probabilities proportional to
$i^{-1.3}$, and conditional means evenly spaced from $0.02$ to
$0.38$, assigned by the same permutation of the input indices.
Its sample-size sweep uses $\alpha=0.25$ and
$\varepsilon=\log2$.

\emph{Compared methods.}
A candidate in each partition search applies randomized response
to the selected group index and uses the conditional-mean decoder
under the estimated or empirical distribution.
The searches use the ordered dynamic program
\eqref{learn:eq:dp}, with nondecreasing decoder values and without
the additional output-count cap $K_\varepsilon$. The method labelled \emph{Pilot and calibration} in the figures
uses the sample split, noise distributions, and histogram repair
in Section~\ref{learn:sec:algorithm}.
When calibration is performed with $\varepsilon>0$, the recorded
implementation searches all output counts $1\le k\le d_s$,
where $d_s$ is the number of distinct private pilot scores with
positive probability under the sanitized calibration law.
Lemma~\ref{learn:lem:ordered} shows that restricting this search
to $k\le\min\{d_s,K_\varepsilon\}$ preserves the minimum of
$R_{\widetilde P}(Q,g)$ over $\mathcal C_\rho(\widetilde s)$
in exact arithmetic. The five comparators are as follows.
\begin{itemize}
\item \emph{Private histogram} uses all training records to
estimate the joint distribution of $(H,Y)$ privately.
It orders representation values by their conditional target
means under the estimated law and fits the channel and decoder
over consecutive groups in that order.
\item \emph{Private constant mean} privately estimates the
overall target mean from all records and uses a one-output
channel whose decoder predicts this value.
\item \emph{Without separate mean} retains the pilot and sample
split but allocates the entire calibration privacy budget to
the histogram, which is clipped and normalized without a
separate estimate of the target mean.
\item \emph{Fixed index order} restricts the groups to consecutive
intervals in the numerical input order.
It uses the original calibration block and separate-mean
estimation procedure and discards the pilot block.
\item \emph{Fit without training privacy} applies the
conditional-mean ordering and fitting procedure of the private
histogram method to the empirical distribution of all records,
without training noise.
Its fitted channel still satisfies the query privacy constraint.
\end{itemize}
The five methods subject to training privacy use the same budget
$\alpha$, and all six methods use the same query privacy budget
$\varepsilon$.
Appendix~\ref{app:empirical} specifies their noise scales and
privacy accounting.

\subsection{Exact Deficiency for Finite Distributions}

Enumeration with exact rational arithmetic reproduces the minimum
private prediction errors in Example~\ref{rep:ex:three_point}.
For both $H$ and $T(H)$, every partition of the possible values
into nonempty groups defines randomized response on the group
index, followed by its population conditional-mean decoder.
Lemma~\ref{rep:lem:finite} ensures that minimizing over these
candidates gives the minimum over all admissible private channels
and decoders.
The same example distinguishes the deficiency
$\Delta_\varepsilon(T;P)$ from the fixed-codebook increase
$J_{g^\star}(T)=L_T(g^\star)-L_H(g^\star)$ in
\eqref{rep:eq:fixed_codebook_bound}.
The latter retains a codebook optimal for $H$ and selects
$B_{g^\star}(M_T)$ before randomized response.

\begin{figure}[t]
\centering
\includegraphics[width=\linewidth]{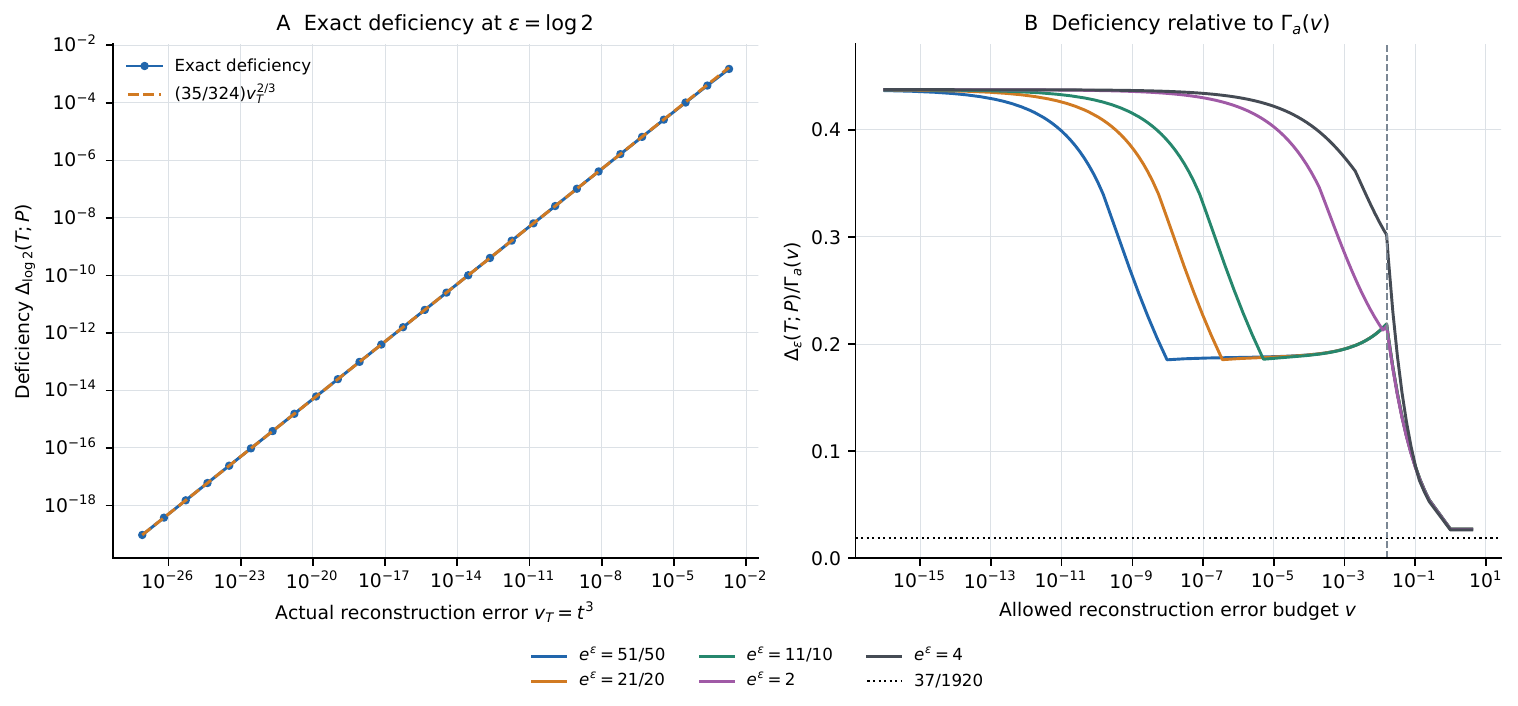}
\caption{Exact deficiency for two families with four representation
values.
Left: the deficiency in Example~\ref{approx:ex:four_point} and
its asymptotic expression $(35/324)v_T^{2/3}$ at
$\varepsilon=\log2$, plotted against the actual reconstruction
error $v_T=t^3$.
Right: $\Delta_\varepsilon(T;P)/\Gamma_a(v)$ for the family in
\eqref{approx:eq:lower_family}, using the rational approximations
to \eqref{approx:eq:lower_parameters} described in the text.
The horizontal variable is the allowed budget $v$.
The horizontal dotted line is $37/1920$.
The vertical dashed line marks $v=1/64$, above which this
family's actual reconstruction error remains $1/64$.}
\label{exp:fig:geometry}
\end{figure}

The left panel of Figure~\ref{exp:fig:geometry} uses the family
in Example~\ref{approx:ex:four_point}, with
$\varepsilon=\log2$ and reconstruction error $v_T=t^3$.
It compares the exact deficiency in
\eqref{approx:eq:four_point_gap} with $(35/324)v_T^{2/3}$.
At $t=2^{-30}$, the relative error satisfies
\[
 \left|
 \frac{\Delta_{\log2}(T;P)}{(35/324)t^2}-1
 \right|<10^{-9}.
\]

The right panel uses the family in
\eqref{approx:eq:lower_family}, with rational approximations
to the parameter choices in \eqref{approx:eq:lower_parameters}.
Here $v$ is the allowed reconstruction-error budget, and the
constructed summary satisfies $v_T=wh^2\le v$.
For $v>0$, the required root approximations are rounded downward
until $wh^2\le v$ holds in rational arithmetic; the implementation
also checks $h\ge aw$.
The rounding procedure is specified in the
\emph{Exact population representation studies} section of
\path{docs/experiments.md} in the software
repository~\citep{opr2026}. The complete grid and exact rational
parameters are recorded in
\path{data/reference/geometry_modulus_grid.csv}.
For each recorded distribution and summary, enumeration computes
$V_\varepsilon(P;H)$ and $V_\varepsilon(P;T)$ separately.
The panel plots their difference divided by $\Gamma_a(v)$.
Across the recorded cases with $0<\varepsilon\le\log4$ and
$v>0$, these ratios range approximately from $0.02653$ to
$0.43750$, above the lower constant $37/1920$ in
Theorem~\ref{approx:thm:modulus}.
Since $v_T\le v$, each plotted deficiency is a lower bound on
$\Omega_\varepsilon(v)$ by \eqref{approx:eq:modulus_definition}.
For this family, the recorded construction uses $w=h=1/4$
when $v\ge1/64$, so its actual reconstruction error remains
$v_T=1/64$ for larger budgets.
The parameter formulas in \eqref{approx:eq:lower_parameters}
change at $a^2/64$ and $1/64$.
The active term in $\Gamma_a(v)$ changes at $a^2$ and $1$.

\subsection{Learning Performance and Ablations}

\begin{figure}[t]
\centering
\includegraphics[width=\linewidth]{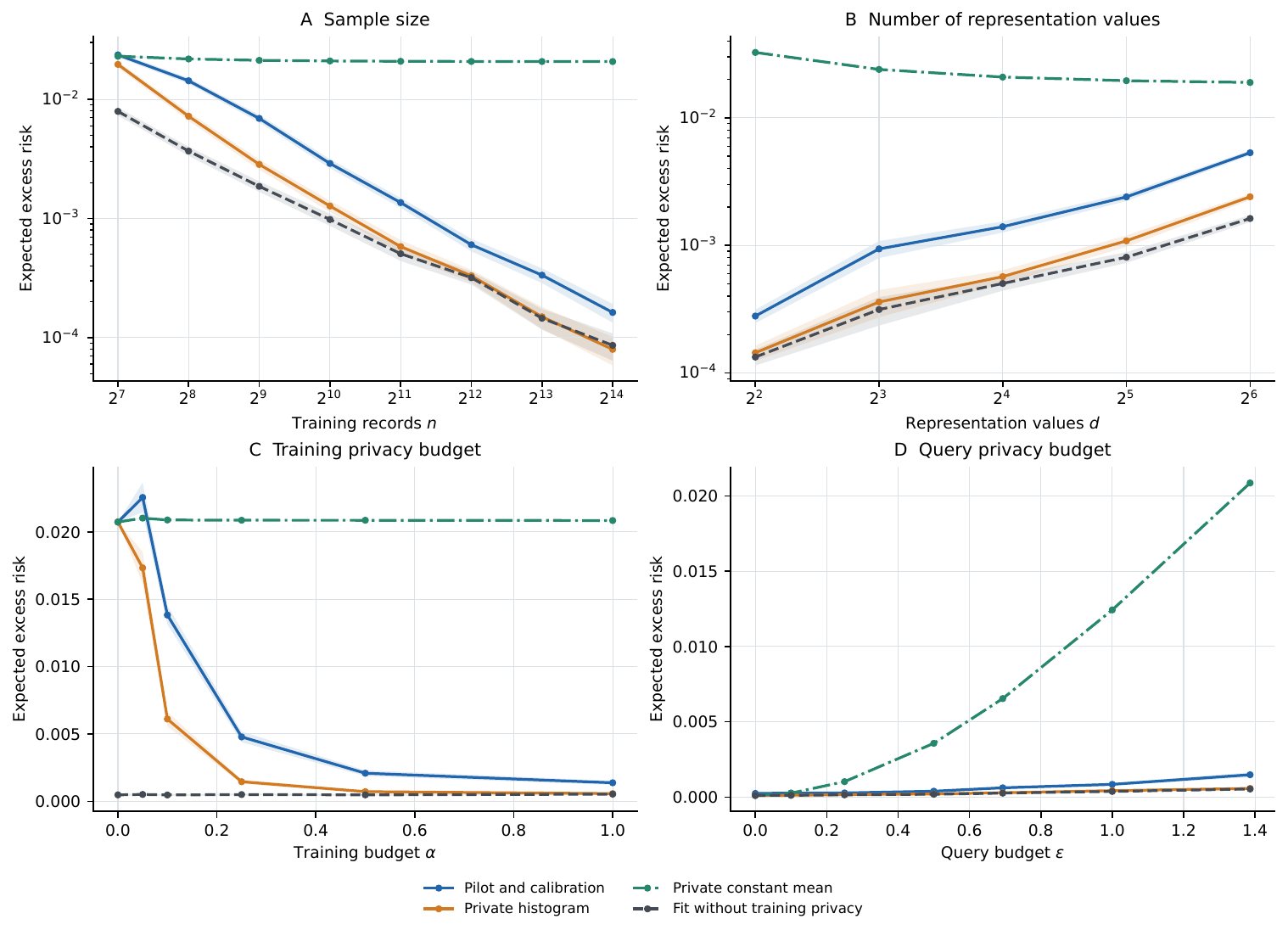}
\caption{Estimated expected excess risk relative to
$V_\varepsilon(P;H)$ on the balanced family.
Each panel varies the indicated parameter while holding the
others at $(n,d,\alpha,\varepsilon)=(2048,16,1,\log4)$.
Each point averages 256 fits; bands are approximate pointwise
95\% Monte Carlo confidence intervals.
Configurations use independent training samples, and changing
$d$ changes the distribution as well as the number of
representation values.
At $\alpha=0$, the displayed methods with training privacy
predict $1/2$, which equals the target mean for this family.
Fitting without training privacy retains query privacy.}
\label{exp:fig:learning}
\end{figure}

Figure~\ref{exp:fig:learning} reports the four parameter sweeps
on the balanced family.
In the sample-size sweep, the estimated expected excess risk of
pilot and calibration decreases from approximately $0.02362$
at $n=128$ to $0.000163$ at $n=16384$.
The private histogram has lower estimated expected excess risk
than pilot and calibration at every tested sample size in this
sweep.
At $n=2048$, the mean paired risk difference, private histogram
minus pilot and calibration, is $-0.000779$, with approximate
pointwise 95\% Monte Carlo interval $[-0.000908,-0.000650]$.

\begin{figure}[t]
\centering
\includegraphics[width=\linewidth]{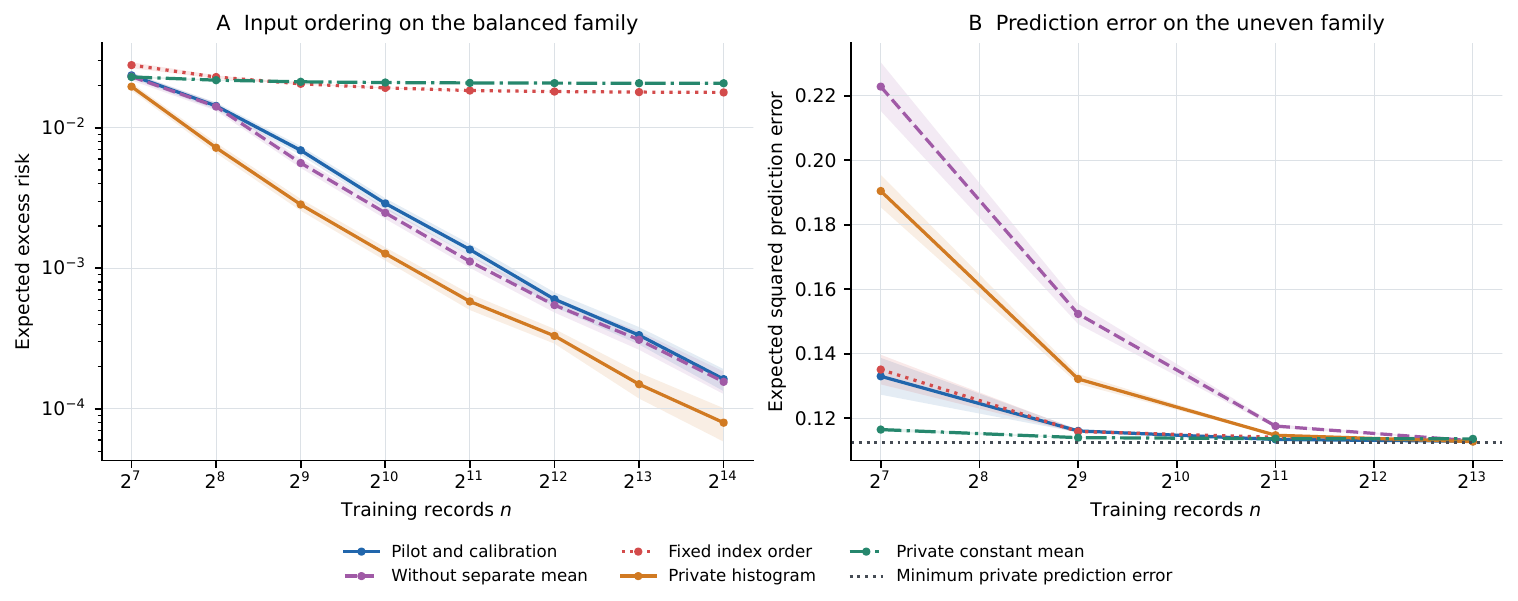}
\caption{Comparisons of input ordering and target-mean estimation.
Left: estimated expected excess risk on the balanced family,
including the method restricted to numerical input order.
Right: estimated expected squared prediction error on the
uneven family. The dotted horizontal line is
$V_\varepsilon(P;H)$.
The distribution and privacy settings are those of the
corresponding columns in Table~\ref{exp:tab:main}, with $n$
varying along the horizontal axes.
Each point averages 256 fits; bands are approximate pointwise
95\% Monte Carlo confidence intervals.}
\label{exp:fig:ablation}
\end{figure}

Table~\ref{exp:tab:main} compares all six methods at $n=2048$
under the respective distributions and privacy budgets of the
balanced and uneven families.
The balanced column uses the $n=2048$ configuration from the
sample-size sweep.
For the uneven family, the estimated expected excess risk is
$0.000889$ for pilot and calibration and $0.005039$ for the
version without a separate mean estimate.
The mean paired difference, without separate mean minus pilot
and calibration, is $0.004151$, with approximate pointwise
95\% Monte Carlo interval $[0.003598,0.004703]$.
This comparison changes both target-mean estimation and the
allocation of the calibration privacy budget, because the
version without a separate mean estimate gives the full budget
to the histogram. At $n=128$ on the uneven family, the private constant mean
method has estimated expected squared prediction error
$0.116465$, compared with $0.132997$ for pilot and calibration.
At $n=8192$, the private histogram has lower estimated expected
risk than pilot and calibration.
These comparisons concern the specified distribution and privacy
budgets; the balanced and uneven settings also differ in
$d$, $\alpha$, and $\varepsilon$.
\begin{table}[t]
\centering
\begin{tabular}{@{}lrr@{}}
\toprule
Method & Balanced family & Uneven family\\
\midrule
Pilot and calibration & $1.360\pm 0.130$ & $0.889\pm 0.065$\\
Private histogram & $0.581\pm 0.076$ & $2.195\pm 0.187$\\
Private constant mean & $20.862\pm 0.019$ & $1.127\pm 0.011$\\
Without separate mean & $1.119\pm 0.110$ & $5.039\pm 0.553$\\
Fixed index order & $18.418\pm 0.059$ & $1.571\pm 0.082$\\
Fit without training privacy & $0.506\pm 0.066$ & $0.183\pm 0.013$\\
\bottomrule
\end{tabular}

\caption{Estimated expected excess risk at $n=2048$.
Entries are means $\pm$ approximate pointwise 95\% Monte Carlo
confidence-interval half-widths; both quantities are multiplied
by $10^3$.
Balanced family: $d=16$, $\alpha=1$, $\varepsilon=\log4$, and
minimum private prediction error
$V_{\log4}(P;H)\approx0.229264$.
Uneven family: $d=32$, $\alpha=0.25$, $\varepsilon=\log2$, and
$V_{\log2}(P;H)\approx0.1125124$.
Each entry averages 256 fits.
Methods share training samples within each column; paired
comparisons use the corresponding within-replicate risk
differences.
The final row omits training privacy but retains query privacy.}
\label{exp:tab:main}
\end{table}
The left panel of Figure~\ref{exp:fig:ablation} compares the
learned order with the fixed numerical input order on the
balanced family.
The fixed-order method searches a restricted class of predictors.
Its excess relative to $V_\varepsilon(P;H)$ includes the gap
between the minimum risk in that class and the unrestricted
minimum, together with error from fitting within the class.
This comparison therefore does not isolate the cost of estimating
the conditional-mean order.
The right panel reports estimated expected squared prediction
errors on the uneven family.
Expected excess risk is measured relative to
$V_\varepsilon(P;H)$, whose value can change with the query
privacy budget.
In the balanced-family query-budget sweep at $n=2048$,
the estimated expected squared prediction error of pilot and
calibration is $0.250245$ at $\varepsilon=0$ and $0.230747$
at $\varepsilon=\log4$.
The corresponding estimated expected excess risks are
$0.000245$ and $0.001483$, respectively.
Thus the smaller excess at $\varepsilon=0$ accompanies a higher
expected squared prediction error in this sweep.
The query-budget sweep uses training samples generated independently
of those in the sample-size sweep.
The left panel of Figure~\ref{exp:fig:absolute} in
Appendix~\ref{exp:app:local_alternatives} plots the estimated expected
risks and the corresponding minimum private prediction errors. The same appendix evaluates \eqref{exp:eq:decomposition} for
local-alternative distributions approaching a tie between two
optimal partitions.
The two components are the excess remaining after optimizing the
decoder for the fitted channel and the additional error from the
fitted decoder.
These finite simulation results do not determine an asymptotic
learning exponent or the supremum over distributions in
\eqref{eq:minimax}.

\FloatBarrier
\section{Discussion}
\label{sec:discussion}

A deterministic summary can preserve the minimum private prediction
error even when its reconstruction error $v_T$ is positive, as
Example~\ref{rep:ex:three_point} shows.
For every finite $\varepsilon>0$, part~(iii) of
Theorem~\ref{rep:thm:exact} shows that zero deficiency holds
if and only if there exists a codebook $g^\star$ with distinct
prediction values, optimal for $H$, such that
$B_{g^\star}(M)=B_{g^\star}(M_T)$ with probability one.
Equation~\eqref{rep:eq:deficiency_identity} expresses the
deficiency as the minimum of
$[L_H(g)-V_\varepsilon(P;H)]+J_g(T)$ over
$g\in\mathcal G_\varepsilon$.
The bracketed difference is the codebook's excess prediction
error using $H$. The term $J_g(T)$ is the increase caused by
using $M_T$ in place of $M$ for index selection while keeping
decoder $g$ fixed.

For $0<\varepsilon\le\log4$,
Theorem~\ref{approx:thm:modulus} characterizes the largest
deficiency subject to $v_T\le v$ up to universal constant factors.
For $d\ge4$ and $0\le\varepsilon\le\log4$,
Theorem~\ref{learn:thm:minimax} gives bounds at the same level
of precision for the minimax expected excess risk of learning
the channel and decoder from protected training records.
For a public deterministic measurable map $T:\mathcal H\to[d_T]$
fixed independently of the training data,
Corollary~\ref{learn:cor:fixed-statistic} bounds the expected excess
risk of the pilot and calibration method trained on the summarized
records, relative to $V_\varepsilon(P;H)$, by
$\Delta_\varepsilon(T;P)+512S_{n,d_T}(\alpha,\varepsilon)$.
This bound separates the increase in minimum prediction error
caused by summarization from an upper bound on the error of
learning on the public set $[d_T]$.

The experiments compare fitting methods under specified
distributions and privacy budgets.
In the balanced sample-size sweep, the private histogram has
lower estimated expected excess risk than pilot and calibration
at every tested sample size
(Figure~\ref{exp:fig:learning}).
On the uneven family at $n=2048$, pilot and calibration has
lower estimated expected excess risk than the variant that omits
the separate mean release and allocates the full calibration
budget to the histogram (Table~\ref{exp:tab:main}).
At $n=128$ on that family, the private constant mean method has
lower estimated expected prediction error than pilot and calibration
(Figure~\ref{exp:fig:ablation}).
These comparisons describe performance under the tested
distributions; the guarantee in
Theorem~\ref{learn:thm:minimax} concerns worst-case expected
excess risk.

The analysis assumes a public encoder fixed independently of the
training data, a bounded scalar target, and squared loss.
The exact characterization applies to every positive finite
query privacy budget, and the approximation and learning upper
bounds apply to every finite query privacy budget.
The restriction $\varepsilon\le\log4$ is used for the
corresponding constant-factor lower bounds.
Learning the encoder from protected records, selecting a summary
from those same records, and obtaining guarantees for several
prediction tasks require additional analyses.

Proposition~\ref{learn:prop:algorithm} gives a cost of
$O(n+K_\varepsilon d^2\log(d+1))$ arithmetic operations and
comparisons, which reduces to $O(n+d^2\log(d+1))$ for
$0\le\varepsilon\le\log4$.
The recorded timings concern the implementation without the
output-count cap (Figure~\ref{exp:fig:runtime}).
Whether the constants in the learning bounds and the cost of
the ordered optimization can be reduced is left open by this
analysis.
The experiments use specified finite distributions.
Predictive performance on data from applications and formal
privacy guarantees for implementations using finite precision
require separate evaluation and verification.
\clearpage
\acks{The research reported in this paper has been supported by the GenAISpace project, co-funded by the European Union and Austrian Research Promotion Agency (FFG) under the Digital Europe Programme (Grant Agreement No. 101330264); the State of Upper Austria (Land Oberösterreich) within the project Auto Prescriptive Analytics (APA) as part of the \#upperVISION2030 program; and the Austrian Ministry for Transport, Innovation and Technology, the Federal Ministry for Digital and Economic Affairs, and the State of Upper Austria through the SCCH competence center INTEGRATE (FFG grant no. 892418), part of the FFG COMET Competence Centers for Excellent Technologies Programme.}
\appendix
\section{Proofs for Representation Information}
\label{rep:app:proofs}

We first record two elementary risk identities used throughout the
proofs. For $g\in\mathcal G_k$, put
$\psi_g(x)=\min_j(g_j^2-2xg_j)$. Expanding the squared prediction error of $(Q_{A,g},g)$
using the randomized-response probabilities in
\eqref{rep:eq:rr} gives
\begin{equation}\label{rep:eq:risk_expansion}
L_A(g)
=
\E[Y^2]
+
\frac{
\sum_{j=1}^k(g_j^2-2\mu g_j)
+c\,\E[\psi_g(M_A)]
}{k+c},
\qquad A=H\ \text{or}\ A=T(H).
\end{equation}
The function $\psi_g$ is piecewise linear. At each midpoint
$b_j$ with $g_j<g_{j+1}$, its slope changes from $-2g_j$
to $-2g_{j+1}$, a decrease of $2d_j$. Therefore,
\begin{equation}\label{rep:eq:envelope}
\psi_g(x)
=
g_1^2-2g_1x
-2\sum_{j=1}^{k-1}d_j(x-b_j)_+.
\end{equation}
Both \eqref{rep:eq:risk_expansion} and
\eqref{rep:eq:envelope} hold for
$g_1\le\cdots\le g_k$.
If $g_j=g_{j+1}$, then $d_j=0$ and the corresponding
summand in \eqref{rep:eq:envelope} is zero.

\subsection{Conditional-Mean Reduction and Finite Codebooks}
\label{rep:app:reduction}
\begin{proof}[Proof of Lemma~\ref{rep:lem:finite}]
Fix $0<\varepsilon<\infty$. Let $A$ denote either the
representation $H$ or its summary $T(H)$. Let $\mathcal S$
be the space in which $A$ takes values: $\mathcal S=\mathcal H$
when $A=H$, and $\mathcal S=\mathcal T$ when $A=T(H)$.
Write $r=e^\varepsilon$ and $c=r-1$.

\emph{(i) Optimality of a finite codebook.}
We first reduce prediction from $A$ to private randomization
of $M_A$.
Consider any predictor $(\widetilde Q,\widetilde g)$ satisfying
the constraints in the definition of $V_\varepsilon(P;A)$,
given by \eqref{eq:oracle} for $A=H$ and
\eqref{eq:summary-oracle} for $A=T(H)$.
Its channel $\widetilde Q$ satisfies pure $\varepsilon$-local
differential privacy on $\mathcal S$ and has a standard Borel output
space $\widetilde{\mathcal Z}$. Its measurable decoder is
$\widetilde g:\widetilde{\mathcal Z}\to[0,1]$. The channel output
$\widetilde Z$ and prediction $U$ satisfy
\[
\widetilde Z\mid(A,Y)\sim\widetilde Q(\cdot\mid A),
\qquad U=\widetilde g(\widetilde Z).
\]
Since $Y$ is conditionally independent of $U$ given $A$,
we have
\[
\E[Y\mid A,U]=\E[Y\mid A]=M_A.
\]
Consequently, $\E[Y-M_A\mid A,U]=0$. Expanding the squared
error using $Y-U=(Y-M_A)+(M_A-U)$ gives
\begin{equation}\label{rep:eq:mean_reduction}
\E[(Y-U)^2]
=
\E[\Var(Y\mid A)]+\E[(M_A-U)^2].
\end{equation}
Let $K(\cdot\mid M_A=s)$ be a regular conditional distribution
of $A$ on $\mathcal S$, chosen as a measurable probability
kernel defined for every $s\in[0,1]$.
Choose the following version of the conditional distribution
of $U$ given $M_A=s$. For every $s\in[0,1]$ and measurable
$C\subseteq[0,1]$, set
\[
\overline Q(C\mid s)
:=\Pp(U\in C\mid M_A=s)
=\int_{\mathcal S}
\widetilde Q(\widetilde g^{-1}(C)\mid a)\,K(da\mid M_A=s).
\]
Here $\widetilde g^{-1}(C)
=\{\widetilde z\in\widetilde{\mathcal Z}:
\widetilde g(\widetilde z)\in C\}$. Fix $s,s'\in[0,1]$ and a measurable set $C\subseteq[0,1]$.
Since $\widetilde Q$ satisfies pure $\varepsilon$-local
differential privacy, for every $a,a'\in\mathcal S$,
\[
\widetilde Q(\widetilde g^{-1}(C)\mid a)
\le r\,\widetilde Q(\widetilde g^{-1}(C)\mid a').
\]
Integrating the privacy inequality for $\widetilde Q$
with respect to the product probability measure
$K(da\mid M_A=s)K(da'\mid M_A=s')$ gives
\[
\begin{aligned}
\overline Q(C\mid s)
&=\int_{\mathcal S\times\mathcal S}
\widetilde Q(\widetilde g^{-1}(C)\mid a)
\,K(da\mid M_A=s)K(da'\mid M_A=s')\\
&\le r\int_{\mathcal S\times\mathcal S}
\widetilde Q(\widetilde g^{-1}(C)\mid a')
\,K(da\mid M_A=s)K(da'\mid M_A=s')\\
&=r\overline Q(C\mid s').
\end{aligned}
\]
Since $r=e^\varepsilon$ and $s,s',C$ were arbitrary,
$\overline Q$ satisfies pure $\varepsilon$-local differential
privacy on $[0,1]$. Let $\overline U$ be the prediction generated by $\overline Q$, with
\[
\overline U\mid(A,Y)\sim\overline Q(\cdot\mid M_A).
\]
For every measurable $C\subseteq[0,1]$, the definition of
$\overline Q$ and the sampling rule for $\overline U$ give
\[
\Pp(\overline U\in C\mid M_A)
=
\overline Q(C\mid M_A)
=
\Pp(U\in C\mid M_A)
\quad\text{almost surely}.
\]
The pairs $(M_A,\overline U)$ and $(M_A,U)$ therefore have
the same joint distribution: they have the same marginal
distribution of $M_A$ and the same conditional distribution
of the prediction given $M_A$. The conditional sampling law
$\overline Q(\cdot\mid m_A(A))$ depends only on $A$, so $Y$
is conditionally independent of $\overline U$ given $A$.
Applying \eqref{rep:eq:mean_reduction} separately to
the predictions $U$ and $\overline U$ gives
\[
\begin{aligned}
\E[(Y-\overline U)^2]
&=\E[\Var(Y\mid A)]+\E[(M_A-\overline U)^2]\\
&=\E[\Var(Y\mid A)]+\E[(M_A-U)^2]\\
&=\E[(Y-U)^2].
\end{aligned}
\]
Conversely, any pure $\varepsilon$-locally private channel
$\overline Q$ with input and output in $[0,1]$ defines a predictor
using $A$ by generating its prediction from
$\overline Q(\cdot\mid m_A(A))$. For all $a,a'\in\mathcal S$
and measurable $C\subseteq[0,1]$,
\[
\overline Q(C\mid m_A(a))
\le r\,\overline Q(C\mid m_A(a')).
\]
Thus the composed channel is private on all of $\mathcal S$.
Using \eqref{rep:eq:mean_reduction}, the optimal private
prediction error using $A$ therefore satisfies
\[
V_\varepsilon(P;A)
=
\E[\Var(Y\mid A)]
+
\inf_{\overline Q}\E[(M_A-\overline U)^2],
\]
where the infimum is over all measurable channels
$\overline Q$ with input and output in $[0,1]$ satisfying
pure $\varepsilon$-local differential privacy, and
$\overline U\mid M_A\sim\overline Q(\cdot\mid M_A)$.
The term $\E[\Var(Y\mid A)]$ does not depend on the channel. Squared loss on $[0,1]^2$ satisfies Assumptions~4 and~14 of
\citet{ghazi2023}. Their Theorem~15 gives a mechanism that
minimizes $\E[(M_A-\overline U)^2]$ under pure
$\varepsilon$-local differential privacy, where $\overline U$
is its output. This mechanism partitions $[0,1]$ into finitely
many consecutive bins and applies randomized response to
their representatives. The representatives can be taken in
$[0,1]$, since clipping to this interval cannot increase
squared error. By the conditional-mean reduction, applying
this mechanism to $M_A=m_A(A)$ gives a predictor with
expected squared error $V_\varepsilon(P;A)$. Index the bins by $1,\ldots,k$ so that their representatives
satisfy $g_1\le\cdots\le g_k$. Let
$Z\in\{1,\ldots,k\}$ be the randomized output index, and
define the decoder $g:\{1,\ldots,k\}\to[0,1]$ by
$g(j)=g_j$.
For this fixed codebook, randomized response
to the selected bin index $j$ releases output index $\ell$
with probability
\[
\frac{1+c\ind\{\ell=j\}}{k+c},
\qquad \ell=1,\ldots,k.
\]
Conditional on $A$, this randomization is independent of $Y$.
The conditional expected squared prediction error is therefore
\[
\begin{aligned}
\sum_{\ell=1}^k
\frac{1+c\ind\{\ell=j\}}{k+c}
\E[(Y-g(\ell))^2\mid A]
&=
\sum_{\ell=1}^k
\frac{1+c\ind\{\ell=j\}}{k+c}
\left[\Var(Y\mid A)+(M_A-g(\ell))^2\right]\\
&=
\Var(Y\mid A)
+\frac{
\sum_{\ell=1}^k(M_A-g(\ell))^2+c(M_A-g(j))^2
}{k+c}.
\end{aligned}
\]
Only $c(M_A-g(j))^2$ depends on the selected index $j$.
Since $c>0$, choosing $j=B_g(M_A)$ minimizes this
conditional expected squared error; see also
\citet[proof of Lemma~19]{ghazi2023}.
Let $J_0$ denote the index of the bin containing $M_A$
in the optimal finite mechanism. With decoder $g$, this
mechanism has expected squared prediction error
$V_\varepsilon(P;A)$.
Keeping the decoder $g$ and selecting $B_g(M_A)$ instead of
$J_0$ before applying randomized response defines
the predictor $(Q_{A,g},g)$ in \eqref{rep:eq:rr}.
By the definition of $B_g$,
\[
(M_A-g(B_g(M_A)))^2
\le (M_A-g(J_0))^2.
\]
All other terms in the conditional-error formula remain
unchanged. Hence
\[
L_A(g)-V_\varepsilon(P;A)
=\frac{c}{k+c}
\E\!\left[
(M_A-g(B_g(M_A)))^2
-(M_A-g(J_0))^2
\right]
\le0.
\]
The predictor $(Q_{A,g},g)$ satisfies the local privacy
constraint, so its error is at least the minimum over
all predictors satisfying that constraint:
\[
V_\varepsilon(P;A)\le L_A(g).
\]
Therefore, $L_A(g)=V_\varepsilon(P;A)$.

\emph{(ii) Conditional-mean decoder.}
For any optimal predictor $(Q_{A,g},g)$ of the form
\eqref{rep:eq:rr}, let $Z$ denote the output of $Q_{A,g}$.
The expected squared prediction error satisfies
\[
\E[(Y-g(Z))^2]
=
\E[\Var(Y\mid Z)]
+
\sum_{j=1}^k\Pp(Z=j)
\bigl(g(j)-\E[Y\mid Z=j]\bigr)^2.
\]
Every output index has positive probability:
$\Pp(Z=j)\ge 1/(k+c)>0$ for $j=1,\ldots,k$.
For the fixed channel $Q_{A,g}$, the displayed error is
minimized over decoders exactly when every squared term
in the sum is zero. Therefore, every optimal predictor
$(Q_{A,g},g)$ satisfies
\[
g(j)=g_j=\E[Y\mid Z=j],
\qquad j=1,\ldots,k.
\]

\emph{(iii) Positive selection probabilities and distinct prediction values.}
Part~(i) establishes that an optimal predictor of the
form \eqref{rep:eq:rr} exists. Among these predictors,
choose one with the fewest channel outputs. Let $k$ be
its number of outputs and
$g^\star=(g_1^\star,\ldots,g_k^\star)\in\mathcal G_k$
its decoder codebook. Let $Z$ denote the output of
$Q_{A,g^\star}$, and write
\[
R=L_A(g^\star)=V_\varepsilon(P;A).
\]
By part~(ii), this decoder satisfies
$g^\star(j)=\E[Y\mid Z=j]$ for every $j=1,\ldots,k$. The channel that always outputs the index $1$ satisfies pure
$\varepsilon$-local differential privacy because its output
does not depend on $A$. Decoding this output as
$\mu=\E[Y]$ gives expected squared prediction error
\[
\E[(Y-\mu)^2]=\Var(Y).
\]
Since $R=V_\varepsilon(P;A)$ is the minimum error over all
predictors satisfying the local privacy constraint,
$R\le\Var(Y)$. Suppose $\Pp\{B_{g^\star}(M_A)=j\}=0$ for some
$j\in\{1,\ldots,k\}$. If $k=1$, the sole index would
always be selected, so $\Pp\{B_{g^\star}(M_A)=1\}=1$.
Hence $k\ge2$.
We compare $R$ with the error of a predictor having $k-1$
channel outputs. Its decoder
$g':\{1,\ldots,k-1\}\to[0,1]$ omits the $j$th codebook
entry:
\[
g'(\ell)=
\begin{cases}
g^\star(\ell), & 1\le\ell<j,\\
g^\star(\ell+1), & j\le\ell\le k-1.
\end{cases}
\]
Its channel $Q_{A,g'}$ selects $B_{g'}(M_A)$ and applies
randomized response according to \eqref{rep:eq:rr} over
the $k-1$ output indices.
Whenever $B_{g^\star}(M_A)\ne j$, the selected codebook entry
remains a closest value and is still chosen under the
smallest-index tie rule. Since $\Pp\{B_{g^\star}(M_A)=j\}=0$,
\[
g'(B_{g'}(M_A))=g^\star(B_{g^\star}(M_A))
\quad\text{almost surely}.
\] 
Substituting the channel probabilities from
\eqref{rep:eq:rr} into
$R=\E[(Y-g^\star(Z))^2]$ and multiplying by $k+c$ gives
\[
(k+c)R
=
\sum_{\ell=1}^k\E[(Y-g^\star(\ell))^2]
+c\E[(Y-g^\star(B_{g^\star}(M_A)))^2].
\]
Deleting $g_j^\star$ removes $\E[(Y-g^\star(j))^2]$ from the sum
and leaves the last expectation unchanged. The expected
squared error $R'=L_A(g')$ of the new predictor therefore
satisfies
\begin{equation}\label{rep:eq:remove_output}
R'
=\frac{(k+c)R-\E[(Y-g^\star(j))^2]}{k+c-1}
=R+\frac{R-\Var(Y)-(g^\star(j)-\mu)^2}{k+c-1}
\le R.
\end{equation}
Since $Q_{A,g'}$ satisfies pure $\varepsilon$-local
differential privacy on all of $\mathcal S$, the definition
of $V_\varepsilon(P;A)$ gives
$R'\ge V_\varepsilon(P;A)=R$.
Thus $R'=R$, so $(Q_{A,g'},g')$ is an optimal predictor
of the form \eqref{rep:eq:rr} with $k-1$ channel outputs.
Such a predictor cannot exist because $k$ was chosen as
the smallest number of channel outputs among all optimal
predictors of this form. The preceding contradiction shows that every codebook
index of the chosen predictor has positive selection probability:
\[
\Pp\{B_{g^\star}(M_A)=j\}>0,
\qquad j=1,\ldots,k.
\]
If $g_i^\star=g_j^\star$ for some $i<j$, these prediction
values have the same squared distance from every value of $M_A$.
Whenever $j$ is a minimizing index, $i$ is also a minimizing
index. The smallest-index tie rule therefore prevents $j$
from being selected, giving
$\Pp\{B_{g^\star}(M_A)=j\}=0$.
This contradicts the positive selection probabilities
established above. The prediction values are therefore
distinct and, since the codebook is ordered,
\[
g_1^\star<\cdots<g_k^\star.
\]

\emph{(iv) Bound on the number of outputs.}
For an integer $k_0\ge1$, let
$b:\mathcal S\to\{1,\ldots,k_0\}$ be a measurable map
specifying the index selected before randomization, and
write $B=b(A)$. The randomized-response output $Z$ satisfies
\[
\Pp(Z=j\mid A,Y)
=
\frac{1+c\ind\{B=j\}}{k_0+c},
\qquad j=1,\ldots,k_0.
\]
The decoder $g_b:\{1,\ldots,k_0\}\to[0,1]$ is defined by
$g_b(j)=\E[Y\mid Z=j]$. Define
\[
p_j=\Pp(B=j),
\qquad
u_j=\E[(Y-\mu)\ind\{B=j\}].
\]
Using $\E[Y-\mu]=0$, the channel probabilities give
\[
\Pp(Z=j)=\frac{1+cp_j}{k_0+c},
\qquad
\E[(Y-\mu)\ind\{Z=j\}]=\frac{cu_j}{k_0+c}.
\]
Consequently,
\[
g_b(j)
=
\mu+\frac{\E[(Y-\mu)\ind\{Z=j\}]}{\Pp(Z=j)}
=
\mu+\frac{cu_j}{1+cp_j}.
\]
Since $g_b(Z)=\E[Y\mid Z]$, the law of total variance
gives the reduction in expected squared prediction error
relative to the constant prediction $\mu$:
\begin{equation}\label{rep:eq:explained_variance}
\begin{aligned}
\Phi(b)
&:=\Var(Y)-\E[(Y-g_b(Z))^2] \\
&=\Var(g_b(Z))
=\sum_{j=1}^{k_0}\Pp(Z=j)(g_b(j)-\mu)^2
=\frac{c^2}{k_0+c}\sum_{j=1}^{k_0}\frac{u_j^2}{1+cp_j}.
\end{aligned}
\end{equation}
For the chosen optimal predictor,
apply \eqref{rep:eq:explained_variance} with $k_0=k$
and $b(a)=B_{g^\star}(m_A(a))$. By part~(ii),
$g_b(j)=\E[Y\mid Z=j]=g^\star(j)$. Hence
\[
\Phi(b)=\Var(Y)-R.
\]
Since $\sum_{j=1}^k u_j=\E[Y-\mu]=0$, we have
\[
u_+:=\sum_{j:u_j>0}u_j
=-\sum_{j:u_j<0}u_j.
\]
If $u_+=0$, then $u_j=0$ for every $j$, so
$g^\star(j)=g_b(j)=\mu$. The chosen codebook has distinct
prediction values, so $k=1$. Suppose $u_+>0$. Since $1+cp_j\ge1$,
\[
\Phi(b)
\le\frac{c^2}{k+c}\sum_{j=1}^k u_j^2
\le\frac{c^2}{k+c}
\left[
\left(\sum_{j:u_j>0}u_j\right)^2
+
\left(\sum_{j:u_j<0}u_j\right)^2
\right]
=\frac{2c^2u_+^2}{k+c}.
\]
The binary selection map
\[
b_2(a)=
\begin{cases}
1, & u_{b(a)}\le0,\\
2, & u_{b(a)}>0
\end{cases}
\]
assigns every input to one of two groups. The binary
predictor uses randomized response on $b_2(A)$ and the
conditional-mean decoder $g_{b_2}$. Its group probabilities
are
\[
p_-=\sum_{j:u_j\le0}p_j,
\qquad
p_+=\sum_{j:u_j>0}p_j=1-p_-.
\]
The sums of $u_j$ within these groups are $-u_+$ and
$u_+$, respectively. The decoder formula therefore gives
\[
g_{b_2}(1)
=
\mu-\frac{cu_+}{1+cp_-}
<
\mu
<
\mu+\frac{cu_+}{1+cp_+}
=
g_{b_2}(2).
\]
Thus $g_{b_2}$ is an ordered codebook with two prediction
values. Since $p_-+p_+=1$,
\[
(1+cp_-)(1+cp_+)
=
1+c+c^2p_-p_+
\le
1+c+\frac{c^2}{4}
=
\frac{(c+2)^2}{4}.
\]
By \eqref{rep:eq:explained_variance} with $k_0=2$, the
binary predictor reduces expected squared prediction error relative to
the constant prediction $\mu$ by
\[
\Phi_2:=\Phi(b_2)
=\frac{c^2u_+^2}{c+2}
\left(
\frac{1}{1+cp_-}+\frac{1}{1+cp_+}
\right)
=\frac{c^2u_+^2}{(1+cp_-)(1+cp_+)}
\ge\frac{4c^2u_+^2}{(c+2)^2}.
\]
The upper bound on $\Phi(b)$ and the lower bound on
$\Phi_2$ imply $\Phi_2\ge\Phi(b)$ whenever
\[
\frac{4}{(c+2)^2}\ge\frac{2}{k+c}
\quad\Longleftrightarrow\quad
k\ge\frac{r^2+3}{2}.
\]
Under this condition, the expected squared prediction
error $R_2$ of the binary predictor satisfies
\[
R_2=\Var(Y)-\Phi_2
\le\Var(Y)-\Phi(b)=R.
\]
For the fixed decoder $g_{b_2}$, replacing $b_2(A)$
by the nearest index $B_{g_{b_2}}(M_A)$ before
randomization cannot increase the error. This gives
the predictor $(Q_{A,g_{b_2}},g_{b_2})$, whose error is
$L_A(g_{b_2})\le R_2$. Its channel satisfies the local
privacy constraint, so
\[
R=V_\varepsilon(P;A)
\le L_A(g_{b_2})
\le R_2
\le R.
\]
Thus $(Q_{A,g_{b_2}},g_{b_2})$ is an optimal predictor
of the form \eqref{rep:eq:rr} with two channel outputs.
Consequently, $k\ge(r^2+3)/2$ implies $k\le2$, because
$k$ is the smallest number of channel outputs among
optimal predictors of the form \eqref{rep:eq:rr}.
Equivalently,
\[
k\le2
\quad\text{or}\quad
k<\frac{r^2+3}{2}.
\]
Because $k$ is an integer,
\[
k\le
\max\left\{
2,\left\lceil\frac{r^2+3}{2}\right\rceil-1
\right\}
=K_\varepsilon.
\]
The chosen codebook $g^\star$ has $k\le K_\varepsilon$
entries, so $g^\star\in\mathcal G_\varepsilon$.
Every codebook $g\in\mathcal G_\varepsilon$ defines a
private predictor and therefore satisfies
\[
L_A(g)\ge V_\varepsilon(P;A)=L_A(g^\star).
\]
Consequently,
\[
V_\varepsilon(P;A)
=
L_A(g^\star)
=
\min_{g\in\mathcal G_\varepsilon}L_A(g).
\]
This proves \eqref{rep:eq:finite_oracle}.
If $0<\varepsilon\le\log4$, then $r\le4$, so
\[
k\le K_\varepsilon
\le\max\{2,\lceil19/2\rceil-1\}=9.
\]
Thus the channel $Q_{A,g^\star}$ has at most nine
possible outputs.
\end{proof}
\subsection{Probability Near Midpoints of an Optimal Codebook}
\label{rep:app:boundary}

\begin{proof}[Proof of Lemma~\ref{approx:lem:boundary}]
Fix $0<\varepsilon<\infty$. Let $k\ge1$ and let
$g^\star\in\mathcal G_k$ be any codebook with distinct
prediction values whose channel $Q_{H,g^\star}$ and decoder
$g^\star$ attain the minimum private prediction error using $H$:
\[
g_1^\star<\cdots<g_k^\star,
\qquad
L_H(g^\star)=V_\varepsilon(P;H).
\]
Write $\gamma_k=c/(k+c)$, and define
\[
b_j=\frac{g_j^\star+g_{j+1}^\star}{2},
\qquad
d_j=g_{j+1}^\star-g_j^\star,
\qquad j=1,\ldots,k-1.
\]
For any ordered codebook
$q=(q_1,\ldots,q_k)\in\mathbb R^k$,
define $B_q$, $Q_{H,q}$, $L_H(q)$, and $\psi_q$
by the same formulas as for codebooks in $\mathcal G_k$.
The identities \eqref{rep:eq:risk_expansion} and
\eqref{rep:eq:envelope} also hold for $q$, with $b_j,d_j$
replaced by $(q_j+q_{j+1})/2,q_{j+1}-q_j$, respectively. For $h>0$, define
\[
g^\star\pm h\mathbf 1
=
(g_1^\star\pm h,\ldots,g_k^\star\pm h).
\]
For each translated codebook, the channel selects
$B_{g^\star\pm h\mathbf 1}(M)$ before randomized response.
By the definition of $\psi_{g^\star}$,
\[
\begin{aligned}
\psi_{g^\star\pm h\mathbf 1}(x)
&=
\min_{1\le j\le k}
\left\{(g_j^\star\pm h)^2-2x(g_j^\star\pm h)\right\}\\
&=
\min_{1\le j\le k}
\left\{(g_j^\star)^2-2(x\mp h)g_j^\star\right\}
+h^2\mp2hx\\
&=
\psi_{g^\star}(x\mp h)+h^2\mp2hx.
\end{aligned}
\]
Using this equality and
\[
(x+h)_++(x-h)_+-2(x)_+=(h-|x|)_+
\]
in \eqref{rep:eq:risk_expansion} and
\eqref{rep:eq:envelope} gives
\begin{equation}\label{rep:eq:translation}
L_H(g^\star+h\mathbf 1)
+L_H(g^\star-h\mathbf 1)-2L_H(g^\star)
=2h^2-2\gamma_k\sum_{j=1}^{k-1}
d_j\,\E[(h-|M-b_j|)_+].
\end{equation}
Each translated channel satisfies pure
$\varepsilon$-local differential privacy.
Clipping its decoder values to $[0,1]$ while keeping
the channel fixed preserves privacy and cannot
increase squared error. The clipped predictor is
admissible in the definition of $V_\varepsilon(P;H)$,
so
\[
L_H(g^\star\pm h\mathbf 1)
\ge V_\varepsilon(P;H)=L_H(g^\star).
\]
The left side of \eqref{rep:eq:translation} is the sum of
$L_H(g^\star+h\mathbf 1)-L_H(g^\star)$ and
$L_H(g^\star-h\mathbf 1)-L_H(g^\star)$, both of which are
nonnegative. Rearranging \eqref{rep:eq:translation} gives
\[
\gamma_k\sum_{j=1}^{k-1}
d_j\,\E[(h-|M-b_j|)_+]\le h^2,
\]
which proves \eqref{approx:eq:integral_boundary}. For $t>0$, on the event $\{|M-b_j|\le t\}$ we have
$2t-|M-b_j|\ge t$. Therefore,
\[
(2t-|M-b_j|)_+
\ge t\,\ind\{|M-b_j|\le t\}.
\]
Taking expectations and summing with weights
$\gamma_k d_j$ gives
\[
t\gamma_k\sum_{j=1}^{k-1}
d_j\,\Pp(|M-b_j|\le t)
\le
\gamma_k\sum_{j=1}^{k-1}
d_j\,\E[(2t-|M-b_j|)_+]
\le4t^2,
\]
where the last inequality follows from
\eqref{approx:eq:integral_boundary} with $h=2t$.
Dividing by $t$ proves \eqref{approx:eq:boundary}. Finally, for each $j<k$, nonnegativity of the summands
in \eqref{approx:eq:integral_boundary} gives
\[
\gamma_k d_j h\,\Pp(M=b_j)\le h^2.
\]
Dividing by $h$ and letting $h\downarrow0$ shows that
$\Pp(M=b_j)=0$, since $\gamma_k d_j>0$.
When $k=1$, the sums and midpoint conditions are empty.
\end{proof}
\subsection{Proof of the Exact Deficiency Characterization}
\label{rep:app:identity}

\begin{proof}[Proof of Theorem~\ref{rep:thm:exact}]
\emph{(i) Prediction error and private-task deficiency.}
For a fixed codebook $g\in\mathcal G_k$, let $b_j,d_j$ be
as in \eqref{rep:eq:boundary_notation}.
The identities \eqref{rep:eq:risk_expansion} and
\eqref{rep:eq:envelope}, together with
$\E[M_T]=\E[M]=\mu$, give
\[
\begin{aligned}
L_T(g)-L_H(g)
&=\gamma_k\left\{
\E[\psi_g(M_T)]-\E[\psi_g(M)]
\right\}\\
&=2\gamma_k\sum_{j=1}^{k-1}d_j
\left\{
\E[(M-b_j)_+]-\E[(M_T-b_j)_+]
\right\}\\
&=J_g(T).
\end{aligned}
\]
Since $x\mapsto(x-b_j)_+$ is convex and
$M_T=\E[M\mid T]$, conditional Jensen's inequality,
followed by taking expectations, gives
\[
\E[(M_T-b_j)_+]\le\E[(M-b_j)_+].
\]
Thus $J_g(T)\ge0$. Lemma~\ref{rep:lem:finite} now gives
\[
\Delta_\varepsilon(T;P)
=\min_{g\in\mathcal G_\varepsilon}L_T(g)
  -V_\varepsilon(P;H)
=\min_{g\in\mathcal G_\varepsilon}
\left\{
\bigl[L_H(g)-V_\varepsilon(P;H)\bigr]+J_g(T)
\right\}.
\]
The channel $Q_{H,g}$ satisfies the local privacy
constraint, so
$L_H(g)-V_\varepsilon(P;H)\ge0$.
The difference $L_H(g)-V_\varepsilon(P;H)$ and the
quantity $J_g(T)$ are therefore nonnegative.
This proves \eqref{rep:eq:deficiency_identity} and
the nonnegativity assertion in part~(i).

\emph{(ii) Conditional identity.}
Fix $b\in\mathbb R$ and define
\[
A_b=\E[(M-b)_+\mid T],
\qquad
C_b=\E[(b-M)_+\mid T].
\]
Since $M-b=(M-b)_+-(b-M)_+$,
\[
M_T-b=A_b-C_b.
\]
The quantities $A_b$ and $C_b$ are nonnegative, so
\[
A_b-(M_T-b)_+
=A_b-(A_b-C_b)_+
=\min\{A_b,C_b\}.
\]
By the definition of $A_b$ and the law of total expectation,
\[
\E[A_b]
=
\E\!\left[\E[(M-b)_+\mid T]\right]
=
\E[(M-b)_+].
\]
Taking expectations under $P$ of both sides of
$A_b-(M_T-b)_+=\min\{A_b,C_b\}$ therefore gives
\[
\E[(M-b)_+]-\E[(M_T-b)_+]
=
\E[\min\{A_b,C_b\}],
\]
which proves \eqref{rep:eq:conditional_gap}.

\emph{(iii) Summaries that preserve the minimum prediction error.}
We first prove that, for a fixed optimal codebook with
distinct prediction values, \eqref{rep:eq:sufficiency}
and \eqref{rep:eq:no_crossing} are equivalent. Let $g\in\mathcal G_k$ have distinct prediction values.
For each $j<k$,
\[
\begin{aligned}
A_{b_j}=0
&\quad\Longleftrightarrow\quad
\Pp(M>b_j\mid T)=0,\\
C_{b_j}=0
&\quad\Longleftrightarrow\quad
\Pp(M<b_j\mid T)=0,
\end{aligned}
\]
with probability one.
Using \eqref{rep:eq:conditional_gap} in the definition
of $J_g(T)$ in \eqref{rep:eq:jensen_gap} gives
\[
J_g(T)
=
2\gamma_k\sum_{j=1}^{k-1}d_j
\E[\min\{A_{b_j},C_{b_j}\}].
\]
Each summand is nonnegative, and $\gamma_k>0$ and
$d_j>0$. Thus $J_g(T)=0$ if and only if
$\min\{A_{b_j},C_{b_j}\}=0$ with probability one
for every $j=1,\ldots,k-1$. Equivalently,
\[
\Pp(M<b_j\mid T)\,\Pp(M>b_j\mid T)=0,
\qquad j=1,\ldots,k-1,
\quad\text{with probability one}.
\]
Fix any codebook $g^\star\in\mathcal G_k$ with distinct
prediction values satisfying
$L_H(g^\star)=V_\varepsilon(P;H)$, and define
\[
b_j^\star=\frac{g_j^\star+g_{j+1}^\star}{2},
\qquad j=1,\ldots,k-1.
\]
Suppose that $J_{g^\star}(T)=0$. Lemma~\ref{approx:lem:boundary} gives $\Pp(M=b_j^\star)=0$ for every $j<k$. By the law of total expectation,
\[
\E[\Pp(M=b_j^\star\mid T)]
=
\Pp(M=b_j^\star)
=
0.
\]
The conditional probability $\Pp(M=b_j^\star\mid T)$
is nonnegative and has expectation zero, so
$\Pp(M=b_j^\star\mid T)=0$ with probability one.
The condition $J_{g^\star}(T)=0$ also gives
\[
\Pp(M<b_j^\star\mid T)\,
\Pp(M>b_j^\star\mid T)=0
\quad\text{with probability one}.
\]
The conditional probabilities below and above
$b_j^\star$ sum to one and have product zero.
Thus, for almost every summary value, one equals one
and the other equals zero. Since $M_T=\E[M\mid T]$,
\[
\begin{aligned}
\Pp(M<b_j^\star\mid T)=1
&\ \Longrightarrow\
b_j^\star-M_T
=\E[b_j^\star-M\mid T]>0,\\
\Pp(M>b_j^\star\mid T)=1
&\ \Longrightarrow\
M_T-b_j^\star
=\E[M-b_j^\star\mid T]>0.
\end{aligned}
\]
Each conditional expectation is strictly positive
because the quantity being averaged is strictly positive
with conditional probability one. Consequently, for
every $j<k$,
\[
\ind\{M>b_j^\star\}
=
\ind\{M_T>b_j^\star\}
\quad\text{with probability one}.
\]
For $g_1^\star<\cdots<g_k^\star$, the selected index
satisfies $B_{g^\star}(x)>j$ if and only if
$x>b_j^\star$; at $x=b_j^\star$, the smallest-index
tie rule selects $j$. Therefore,
\[
B_{g^\star}(x)
=
1+\sum_{j=1}^{k-1}\ind\{x>b_j^\star\},
\qquad x\in\mathbb R.
\]
Applying this identity to $M$ and $M_T$ gives
\[
B_{g^\star}(M)=B_{g^\star}(M_T)
\quad\text{with probability one}.
\]
The displayed formula for $B_{g^\star}$ also shows
that it is measurable. Since $m_T$ is measurable,
the map
\[
\beta(t)=B_{g^\star}(m_T(t)),
\qquad t\in\mathcal T,
\]
is measurable. Using $M_T=m_T(T(H))$ gives
\[
B_{g^\star}(M)
=
\beta(T(H))
=
B_{g^\star}(M_T)
\quad\text{with probability one}.
\]
Conversely, suppose that
$B_{g^\star}(M)=\beta(T(H))$ with probability one
for a measurable map
$\beta:\mathcal T\to\{1,\ldots,k\}$.
For each $j<k$, the relation
$B_{g^\star}(M)>j$ if and only if $M>b_j^\star$ gives
\[
\begin{aligned}
\Pp(M>b_j^\star\mid T)
&=\E[\ind\{B_{g^\star}(M)>j\}\mid T]\\
&=\E[\ind\{\beta(T(H))>j\}\mid T]\\
&=\ind\{\beta(T(H))>j\}
\in\{0,1\}
\quad\text{with probability one}.
\end{aligned}
\]
The last equality holds because $\beta(T(H))$ is
determined by $T(H)$. Thus the conditional probabilities
of $M<b_j^\star$ and $M>b_j^\star$ cannot both be positive:
\[
\Pp(M<b_j^\star\mid T)\,
\Pp(M>b_j^\star\mid T)=0
\quad\text{with probability one}.
\]
For any optimal codebook $g^\star$ with distinct
prediction values, \eqref{rep:eq:sufficiency} and
\eqref{rep:eq:no_crossing} are therefore equivalent.
They are also equivalent to $J_{g^\star}(T)=0$. We now prove that $\Delta_\varepsilon(T;P)=0$ if and
only if there exists an optimal codebook with distinct
prediction values satisfying \eqref{rep:eq:sufficiency}. Suppose first that $\Delta_\varepsilon(T;P)=0$. Choose a codebook
$g^\star=(g_1^\star,\ldots,g_k^\star)
\in\mathcal G_\varepsilon$
with distinct prediction values that is optimal for
$T(H)$, as provided by Lemma~\ref{rep:lem:finite}.
Thus
\[
L_T(g^\star)=V_\varepsilon(P;T).
\]
Using the identity
$L_T(g^\star)=L_H(g^\star)+J_{g^\star}(T)$ from
part~(i) gives
\[
0
=\Delta_\varepsilon(T;P)
=L_T(g^\star)-V_\varepsilon(P;H)
=\bigl[L_H(g^\star)-V_\varepsilon(P;H)\bigr]
  +J_{g^\star}(T).
\]
The difference $L_H(g^\star)-V_\varepsilon(P;H)$ and
the quantity $J_{g^\star}(T)$ are nonnegative.
Since their sum is zero,
\[
L_H(g^\star)=V_\varepsilon(P;H),
\qquad
J_{g^\star}(T)=0.
\]
Thus the chosen codebook $g^\star$ is also optimal
for $H$. The equivalence established above shows that
$\beta(t)=B_{g^\star}(m_T(t))$ satisfies
\eqref{rep:eq:sufficiency}. For the reverse implication, suppose that a codebook
$g^\star\in\mathcal G_\varepsilon$ with distinct
prediction values is optimal for $H$ and satisfies
\eqref{rep:eq:sufficiency}.
The equivalence established above gives
$J_{g^\star}(T)=0$.
Evaluating the minimum in
\eqref{rep:eq:deficiency_identity} at this codebook gives
\[
0\le\Delta_\varepsilon(T;P)
\le
\bigl[L_H(g^\star)-V_\varepsilon(P;H)\bigr]
+J_{g^\star}(T)
=0.
\]
Thus $\Delta_\varepsilon(T;P)=0$. The corresponding summary predictor is
$(Q_{T,g^\star},g^\star)$, with channel defined by
\eqref{rep:eq:rr}. The privacy verification following
that equation applies to every $t\in\mathcal T$,
including values with zero probability.
When $k=1$, the selected index is always $1$ and
the midpoint conditions are empty.
This proves part~(iii) of Theorem~\ref{rep:thm:exact}.
\end{proof}
\subsection{Exact Three-Point Calculations}
\label{rep:app:examples}

For the distribution in Example~\ref{rep:ex:three_point},
$H=Y$ is uniform on $\{0,1/2,1\}$ and
$\varepsilon=\log2$. Hence
\[
\mu=\frac12,
\qquad
\E[Y^2]=\frac5{12},
\qquad
\Var(Y)=\frac16,
\qquad
c=e^\varepsilon-1=1.
\]

\emph{Optimal private prediction.}
Lemma~\ref{rep:lem:finite} provides an optimal codebook
for which every index is selected with positive
probability before randomization.
Since $H$ has three possible values, this codebook
has at most three indices.
Selecting the nearest prediction value assigns
consecutive representation values to the same index.
An optimal predictor therefore uses one of the four
partitions listed below. For a partition into consecutive groups
$C_1,\ldots,C_k$, define
\[
p_j=\Pp(H\in C_j),
\qquad
q_j=\E[Y\ind\{H\in C_j\}],
\qquad j=1,\ldots,k.
\]
Randomized response to the group index gives
\[
\Pp(Z=j)=\frac{1+p_j}{k+1}.
\]
For this channel, the decoder that minimizes expected
squared prediction error is
\[
g(j)=\E[Y\mid Z=j]
=\frac{1/2+q_j}{1+p_j}.
\]
Its expected squared prediction error is
\[
\E[(Y-g(Z))^2]
=\E[Y^2]-\E[g(Z)^2]
=\frac5{12}
-\frac1{k+1}
\sum_{j=1}^k
\frac{(1/2+q_j)^2}{1+p_j}.
\]
Applying these formulas to the four partitions gives
\begin{center}
\begin{tabular}{@{}lll@{}}
\toprule
Groups before randomization & Decoder values &
Expected squared error\\
\midrule
$\{0,1/2,1\}$
& $(1/2)$
& $1/6$\\
$\{0\}\mid\{1/2,1\}$
& $g_L^\star=(3/8,3/5)$
& $37/240$\\
$\{0,1/2\}\mid\{1\}$
& $g_R^\star=(2/5,5/8)$
& $37/240$\\
$\{0\}\mid\{1/2\}\mid\{1\}$
& $(3/8,1/2,5/8)$
& $5/32$\\
\bottomrule
\end{tabular}
\end{center}
Lemma~\ref{rep:lem:finite} ensures that this comparison
includes an optimal predictor. Therefore,
\[
V_\varepsilon(P;H)
=
\min\left\{
\frac16,\frac{37}{240},\frac{37}{240},\frac5{32}
\right\}
=
\frac{37}{240}.
\]

For any optimal predictor $(Q_{H,g},g)$, an index
never selected before randomization could be removed.
Since its risk $37/240$ is strictly below
$\Var(Y)=1/6$, \eqref{rep:eq:remove_output} shows that
removing such an index would strictly reduce the risk.
This would contradict optimality.
Thus every index of an optimal codebook is selected
with positive probability, and every optimal codebook
with distinct prediction values is covered by the
four-partition calculation.
Consequently, $g_L^\star$ and $g_R^\star$ are the only
optimal codebooks with distinct prediction values
among predictors of the form \eqref{rep:eq:rr}. For $g_L^\star$, the channel matrix is
\[
Q_{H,g_L^\star}
=
\begin{pmatrix}
2/3 & 1/3\\
1/3 & 2/3\\
1/3 & 2/3
\end{pmatrix}.
\]
The rows correspond to $h=0,1/2,1$, and the columns
correspond to $Z=1,2$.
Under this channel,
\[
\Pp(Z=1)=\frac49,
\qquad
\Pp(Z=2)=\frac59.
\]

\emph{The summary $T_{\rm good}$.}
The conditional target mean given $T_{\rm good}(H)$
is
\[
M_{T_{\rm good}}
=
\begin{cases}
0, & H=0,\\
3/4, & H\in\{1/2,1\}.
\end{cases}
\]
For $g_L^\star$, selecting the nearest prediction
value using either $M$ or $M_{T_{\rm good}}$ gives
index $1$ when $H=0$ and index $2$ when
$H\in\{1/2,1\}$.
Hence
\[
Q_{T_{\rm good},g_L^\star}
\bigl(j\mid T_{\rm good}(h)\bigr)
=
Q_{H,g_L^\star}(j\mid h),
\qquad
h\in\{0,1/2,1\},\quad j=1,2.
\]
The summary predictor therefore has expected squared
prediction error $37/240$.
Together with
$V_\varepsilon(P;T_{\rm good})\ge V_\varepsilon(P;H)$,
this gives
\[
V_\varepsilon(P;T_{\rm good})=\frac{37}{240},
\qquad
\Delta_\varepsilon(T_{\rm good};P)=0.
\]
The reconstruction error is
\[
\E[(M-M_{T_{\rm good}})^2]
=
\frac23\left(\frac14\right)^2
=
\frac1{24}.
\]

The midpoints of $g_L^\star$ and $g_R^\star$ are
\[
b_L=\frac{39}{80},
\qquad
b_R=\frac{41}{80}.
\]
For either
$g^\star\in\{g_L^\star,g_R^\star\}$,
\[
2\gamma_2(g_2^\star-g_1^\star)
=
2\cdot\frac13\cdot\frac9{40}
=
\frac3{20}.
\]
For $b=b_L$ or $b=b_R$, the expectations appearing
in \eqref{rep:eq:jensen_gap} are
\[
\begin{aligned}
\E[(M-b)_+]
&=\frac13(1/2-b)_++\frac13(1-b),\\
\E[(M_{T_{\rm good}}-b)_+]
&=\frac23(3/4-b).
\end{aligned}
\]
Substituting the two midpoint values into
\eqref{rep:eq:jensen_gap} gives
\[
\begin{aligned}
J_{g_L^\star}(T_{\rm good})
&=\frac3{20}
\left(\frac7{40}-\frac7{40}\right)
=0,\\
J_{g_R^\star}(T_{\rm good})
&=\frac3{20}
\left(\frac{13}{80}-\frac{19}{120}\right)
=\frac1{1600}.
\end{aligned}
\]

\emph{The summary $T_{\rm cross}$.}
The conditional target mean given $T_{\rm cross}(H)$
is $M_{T_{\rm cross}}=1/2$ with probability one.
For any prediction $U$ generated by a channel and
decoder using $T_{\rm cross}(H)$,
\eqref{rep:eq:mean_reduction} gives
\[
\E[(Y-U)^2]
=
\frac16+\E[(U-1/2)^2]
\ge\frac16.
\]
The constant prediction $1/2$ attains this lower
bound and satisfies local differential privacy for
every query privacy budget.
In particular, at $\varepsilon=\log2$,
\[
V_\varepsilon(P;T_{\rm cross})=\frac16,
\qquad
\Delta_\varepsilon(T_{\rm cross};P)
=
\frac16-\frac{37}{240}
=
\frac1{80}.
\]
Since $M=Y$,
\[
\E[(M-M_{T_{\rm cross}})^2]
=
\E[(Y-1/2)^2]
=
\frac16.
\]
For this summary,
\[
\E[(M_{T_{\rm cross}}-b_L)_+]=\frac1{80},
\qquad
\E[(M_{T_{\rm cross}}-b_R)_+]=0.
\]
Equation~\eqref{rep:eq:jensen_gap} therefore gives
\[
\begin{aligned}
J_{g_L^\star}(T_{\rm cross})
&=\frac3{20}
\left(\frac7{40}-\frac1{80}\right)
=\frac{39}{1600},\\
J_{g_R^\star}(T_{\rm cross})
&=\frac3{20}
\left(\frac{13}{80}-0\right)
=\frac{39}{1600}.
\end{aligned}
\]
The constant prediction corresponds to the codebook
$g_{\rm cross}^\star=(1/2)$, which is optimal for
$T_{\rm cross}(H)$.
For this codebook,
\[
J_{g_{\rm cross}^\star}(T_{\rm cross})=0,
\qquad
L_H(g_{\rm cross}^\star)-V_\varepsilon(P;H)
=
\frac16-\frac{37}{240}
=
\frac1{80}.
\]
The sum of these two quantities equals
$\Delta_\varepsilon(T_{\rm cross};P)$.
Thus $g_{\rm cross}^\star$ attains the minimum in
\eqref{rep:eq:deficiency_identity}.

\emph{Equal entropy and summaries determined by both maps.}
Both $T_{\rm good}(H)$ and $T_{\rm cross}(H)$ take
the values $0$ and $1$ with probabilities $1/3$
and $2/3$, respectively.
Their entropy is therefore
\[
-\frac13\log\frac13-\frac23\log\frac23,
\]
although their private-task deficiencies differ. For the summary map
\[
T_{\rm right}(h)=\ind\{h=1\},
\qquad h\in\{0,1/2,1\},
\]
the conditional target mean is $1/4$ when
$T_{\rm right}(H)=0$ and $1$ when
$T_{\rm right}(H)=1$.
Consequently,
\[
B_{g_R^\star}(M)
=
1+T_{\rm right}(H)
=
B_{g_R^\star}(M_{T_{\rm right}}).
\]
Theorem~\ref{rep:thm:exact}(iii) therefore gives
$\Delta_\varepsilon(T_{\rm right};P)=0$. For any deterministic summary map $S$, if $S(H)$
is determined by $T_{\rm good}(H)$ alone, then
$S(1/2)=S(1)$.
If $S(H)$ is also determined by $T_{\rm right}(H)$
alone, then $S(0)=S(1/2)$.
Thus
\[
S(0)=S(1/2)=S(1),
\]
so $S(H)$ is constant.
Its minimum private prediction error is
$\Var(Y)=1/6$, and its deficiency is
\[
\Delta_\varepsilon(S;P)
=
\frac16-\frac{37}{240}
=
\frac1{80}.
\]
\subsection{Posterior Contraction for Arbitrary Private Outputs}
\label{approx:app:contraction}

\begin{proof}[Proof of Lemma~\ref{approx:lem:contraction}]
Fix $0<\varepsilon<\infty$, and write $r=e^\varepsilon$ and
$c=r-1$. Let $Q$ be any input randomization channel satisfying
pure $\varepsilon$-local differential privacy, with standard
Borel output space $\mathcal Z$.
Generate $Z\mid(H,Y)\sim Q(\cdot\mid H)$, and let $P_H$ and
$\nu=P_Z$ denote the marginal distributions of $H$ and $Z$,
respectively.

\emph{Conditional distributions given the channel output.}
Fix $h\in\mathcal H$ and a measurable set $B\subseteq\mathcal Z$.
Applying the local privacy inequality in both directions gives
\[
r^{-1}Q(B\mid h')
\le Q(B\mid h)
\le rQ(B\mid h'),
\qquad h'\in\mathcal H.
\]
Integrating these inequalities with respect to $P_H(dh')$
and using
\[
\nu(B)=\int_{\mathcal H}Q(B\mid h')\,P_H(dh')
\]
gives
\[
r^{-1}\nu(B)\le Q(B\mid h)\le r\nu(B).
\]
Since $h$ and $B$ were arbitrary, these bounds hold for every
$h\in\mathcal H$ and every measurable $B\subseteq\mathcal Z$. In particular, $Q(\cdot\mid h)$ is absolutely continuous with
respect to $\nu$ for every $h$.
The measurable Radon--Nikodym theorem on standard Borel spaces
therefore gives a jointly measurable density $q$ satisfying
\[
Q(B\mid h)=\int_B q(h,z)\,\nu(dz),
\qquad h\in\mathcal H,\quad B\subseteq\mathcal Z
\text{ measurable}.
\]
The bounds on $Q(B\mid h)$ imply
$r^{-1}\le q(h,z)\le r$ for $\nu$-almost every $z$, for each
fixed $h$.
For every fixed pair $h,h'$, local privacy also gives
$q(h,z)\le r q(h',z)$ for $\nu$-almost every $z$.
Applying Fubini's theorem to these density inequalities with
respect to $P_H(dh)P_H(dh')\nu(dz)$ shows that, for
$\nu$-almost every $z$, the first bounds hold for
$P_H$-almost every $h$ and the pairwise inequality holds for
$P_H\otimes P_H$-almost every $(h,h')$. For such an output $z$, define
\[
q_-(z)=\operatorname*{ess\,inf}_{h\sim P_H}q(h,z),
\qquad
q_+(z)=\operatorname*{ess\,sup}_{h\sim P_H}q(h,z).
\]
Taking the essential supremum over $h$ and then the essential
infimum over $h'$ in the pairwise density inequality gives
\[
r^{-1}\le q_-(z)\le q_+(z)\le r,
\qquad
q_+(z)\le r q_-(z).
\]
The joint distribution of $(H,Z)$ satisfies
\[
P_{H,Z}(dh,dz)
=P_H(dh)Q(dz\mid h)
=q(h,z)P_H(dh)\nu(dz).
\]
Since $\nu$ is the marginal distribution of $Z$, this factorization
gives
\[
\int_{\mathcal H}q(h,z)\,P_H(dh)=1
\quad\text{for }\nu\text{-almost every }z.
\]
Choose a measurable set $\mathcal Z_0\subseteq\mathcal Z$ with
$\nu(\mathcal Z_0)=1$ on which the density bounds and this
normalization hold.
For $z\in\mathcal Z_0$, define
\[
\Pi_z(dh)=q(h,z)P_H(dh),
\]
and set $\Pi_z=P_H$ outside $\mathcal Z_0$.
The factorization of $P_{H,Z}$ and the normalization show that
$\Pi_z$ is a measurable version of the conditional distribution
of $H$ given $Z=z$.

\emph{Range of the conditional-mean prediction.}
Fix $z,z'\in\mathcal Z_0$.
Both $\Pi_z$ and $\Pi_{z'}$ have strictly positive densities
with respect to $P_H$, so their likelihood ratio is
\[
L(h)=\frac{d\Pi_z}{d\Pi_{z'}}(h)
    =\frac{q(h,z)}{q(h,z')}
\quad\text{for }P_H\text{-almost every }h.
\]
For these fixed outputs, define
\[
\ell=\frac{q_-(z)}{q_+(z')},
\qquad
u=\frac{q_+(z)}{q_-(z')}.
\]
Then $0<\ell\le L(h)\le u$ for $\Pi_{z'}$-almost every $h$,
and
\[
\frac{u}{\ell}
=\frac{q_+(z)}{q_-(z)}
 \frac{q_+(z')}{q_-(z')}
\le r^2.
\]
Since $\int_{\mathcal H}L(h)\,\Pi_{z'}(dh)=1$, we also have
$\ell\le1\le u$. For probability measures $\pi,\pi'$ on $\mathcal H$, use the
convention
\[
\TV(\pi,\pi')
=\sup_{C\subseteq\mathcal H\ {\rm measurable}}
|\pi(C)-\pi'(C)|.
\]
Suppose $u>\ell$.
Convexity of $x\mapsto(x-1)_+$ on $[\ell,u]$ gives
\[
(L(h)-1)_+
\le\frac{u-1}{u-\ell}\bigl(L(h)-\ell\bigr)
\quad\text{for }\Pi_{z'}\text{-almost every }h.
\]
Using
$\TV(\Pi_z,\Pi_{z'})
=\int_{\mathcal H}(L(h)-1)_+\,\Pi_{z'}(dh)$
and integrating the preceding inequality gives the first bound in
\begin{equation}\label{approx:eq:posterior_tv}
\TV(\Pi_z,\Pi_{z'})
\le\frac{(u-1)(1-\ell)}{u-\ell}
\le\frac{\sqrt{u/\ell}-1}{\sqrt{u/\ell}+1}
\le\frac{r-1}{r+1}
=\rho.
\end{equation}
For the second inequality, set $s=u/\ell>1$.
The arithmetic--geometric mean inequality gives
$s\ell+\ell^{-1}\ge2\sqrt{s}$, and hence
\[
\frac{(u-1)(1-\ell)}{u-\ell}
=\frac{s+1-s\ell-\ell^{-1}}{s-1}
\le\frac{s+1-2\sqrt{s}}{s-1}
=\frac{\sqrt{s}-1}{\sqrt{s}+1}.
\]
The last inequality in \eqref{approx:eq:posterior_tv} uses
$u/\ell\le r^2$.
If $u=\ell$, normalization forces $L=1$
$\Pi_{z'}$-almost surely, so
$\TV(\Pi_z,\Pi_{z'})=0\le\rho$. Define the conditional-mean decoder by
\[
g_{P,Q}(z)=\int_{\mathcal H}m(h)\,\Pi_z(dh),
\qquad z\in\mathcal Z.
\]
Conditional independence of $Y$ and $Z$ given $H$, followed by
the law of total expectation, gives
$g_{P,Q}(Z)=\E[Y\mid Z]$ with probability one.
Since $0\le m(h)\le1$, the variational characterization of
total variation and \eqref{approx:eq:posterior_tv} give
\[
|g_{P,Q}(z)-g_{P,Q}(z')|
\le\TV(\Pi_z,\Pi_{z'})
\le\rho,
\qquad z,z'\in\mathcal Z_0.
\]
Thus the values of $g_{P,Q}$ on $\mathcal Z_0$ lie in an interval
of length at most $\rho$.
Since $\nu(\mathcal Z_0)=1$, the conditional-mean prediction
$\E[Y\mid Z]$ lies in this interval with probability one.

\emph{Consequences for an optimal finite codebook.}
For the finite optimal predictor $(Q_{H,g^\star},g^\star)$
in Section~\ref{sec:approximation}, let $Z$ denote the output
of $Q_{H,g^\star}$.
Every output has positive probability:
\[
\Pp(Z=j)\ge\frac{1}{k+c}>0,
\qquad j=1,\ldots,k.
\]
Part~(ii) of the proof in Appendix~\ref{rep:app:reduction}
shows that every optimal predictor of the form
\eqref{rep:eq:rr} uses its conditional-mean decoder.
Hence $g^\star(j)=\E[Y\mid Z=j]$ for every $j$.
Since each output has positive probability, all decoder values
lie in the interval given by the range bound, and
$W=g_k^\star-g_1^\star\le\rho$.
For $k\ge2$,
\[
\gamma=\frac{c}{k+c}\le\frac{c}{2+c}=\rho.
\]
For $k=1$, $W=0$.
In both cases, $\gamma W\le\rho^2=a$. The variance of $g^\star(Z)$ is at most its expected squared
distance from the midpoint of $[g_1^\star,g_k^\star]$,
which is at most $W^2/4$.
The constant prediction $\mu$ using $T(H)$ satisfies local
differential privacy and has expected squared error $\Var(Y)$.
Using this feasible predictor and applying the law of total
variance to the optimal conditional-mean decoder gives
\[
\Delta_\varepsilon(T;P)
\le\Var(Y)-V_\varepsilon(P;H)
=\Var(g^\star(Z))
 \le W^2/4
 \le a/4.
\]
\end{proof}
\subsection{Routing Identity and Approximation Bounds}
\label{approx:app:routing}

\begin{proof}[Proof of Theorem~\ref{approx:thm:upper}]
Fix $0<\varepsilon<\infty$. Let $g^\star$ be the optimal codebook
with distinct prediction values fixed in Section~\ref{sec:approximation},
and retain the notation $\gamma,b_j,d_j,W$ from that section. We first prove \eqref{approx:eq:routing_upper}.
Let $s:\mathcal H\to\mathbb R$ be measurable with $v_s<\infty$.
For $j=1,\ldots,k-1$, define
\[
C_j(s)
=\{B_{g^\star}(M)\le j<B_{g^\star}(s(H))\}
\cup\{B_{g^\star}(s(H))\le j<B_{g^\star}(M)\}.
\]
The loss $\ell_{\varepsilon,g^\star}$ in
\eqref{rep:eq:induced_loss} includes the averaging over randomized
response. For adjacent selected indices, it gives
\[
\E\!\left[
\ell_{\varepsilon,g^\star}(Y,j+1)
-\ell_{\varepsilon,g^\star}(Y,j)\mid H
\right]
=
\gamma\left[(M-g_{j+1}^\star)^2-(M-g_j^\star)^2\right]
=2\gamma d_j(b_j-M).
\]
On $\{B_{g^\star}(M)\le j<B_{g^\star}(s(H))\}$, the
smallest-index convention gives $M\le b_j<s(H)$, so the
conditional expected error increases by $2\gamma d_j|M-b_j|$
when the selected index changes from $j$ to $j+1$.
On $\{B_{g^\star}(s(H))\le j<B_{g^\star}(M)\}$, we have
$s(H)\le b_j<M$, and changing the selected index from $j+1$
to $j$ gives the same increase.
Since $(Q_{H,g^\star},g^\star)$ attains
$V_\varepsilon(P;H)$, summing these adjacent differences from
$B_{g^\star}(M)$ to $B_{g^\star}(s(H))$ and taking expectations
gives
\begin{equation}\label{approx:eq:crossing}
\mathcal E_{g^\star}(s)
=2\gamma\sum_{j=1}^{k-1}
d_j\E[|M-b_j|\ind_{C_j(s)}].
\end{equation}
This identity also applies when several midpoints are crossed.
If $M=b_j$, the contribution from that midpoint is zero. Write $e=|M-s(H)|$. On $C_j(s)$, we have $|M-b_j|\le e$.
Thus \eqref{approx:eq:crossing} gives
\[
0\le\mathcal E_{g^\star}(s)
\le2\gamma W\E e
\le2a\E|M-s(H)|,
\]
where $\gamma W\le a$ follows from
Lemma~\ref{approx:lem:contraction}.
For $\tau>0$, split the expectation in
\eqref{approx:eq:crossing} over $\{e\le\tau\}$ and its complement.
Using \eqref{approx:eq:boundary} and
$e\ind\{e>\tau\}\le e^2/\tau$, we obtain
\begin{align*}
2\gamma\sum_{j=1}^{k-1}d_j
\E[|M-b_j|\ind_{C_j(s)}\ind\{e\le\tau\}]
&\le2\gamma\tau\sum_{j=1}^{k-1}d_j
\Pp(|M-b_j|\le\tau)
\le8\tau^2,\\
2\gamma\sum_{j=1}^{k-1}d_j
\E[|M-b_j|\ind_{C_j(s)}\ind\{e>\tau\}]
&\le2\gamma W\E[e\ind\{e>\tau\}]
\le\frac{2av_s}{\tau}.
\end{align*}
If $v_s>0$, taking $\tau=(av_s)^{1/3}/2$ gives
\[
\mathcal E_{g^\star}(s)
\le2(av_s)^{2/3}+4(av_s)^{2/3}
=6(av_s)^{2/3}.
\]
If $v_s=0$, or equivalently $\delta_s=0$, then $e=0$ with
probability one, and the absolute-error bound gives
$\mathcal E_{g^\star}(s)=0$.
If $0<\delta_s<\infty$, take $\tau=\delta_s$ in the two
bounds above. Since $e\le\delta_s$ with probability one, the
contribution from $\{e>\tau\}$ is zero, giving
$\mathcal E_{g^\star}(s)\le8\delta_s^2$.
If $\delta_s=\infty$, the bound by $8\delta_s^2$ is vacuous.
These bounds prove \eqref{approx:eq:routing_upper}. We next prove \eqref{approx:eq:intrinsic_upper}.
Using $2(x-b)_+=|x-b|+x-b$ and $\E M_T=\E M$ in
\eqref{rep:eq:jensen_gap} gives
\begin{equation}\label{approx:eq:conditional_l1}
J_{g^\star}(T)
=\gamma\sum_{j=1}^{k-1}d_j
\{\E|M-b_j|-\E|M_T-b_j|\}
\le\gamma W\E|M-M_T|
\le a u_T.
\end{equation}
The first inequality is the triangle inequality, and the second
uses $\gamma W\le a$.
For $s=m_T\circ T$, we have $s(H)=M_T$ and
$\mathcal E_{g^\star}(s)=J_{g^\star}(T)$.
Applying \eqref{approx:eq:routing_upper} to this score and
combining it with \eqref{approx:eq:conditional_l1},
\eqref{rep:eq:fixed_codebook_bound}, and the cap
\eqref{approx:eq:cap} proves \eqref{approx:eq:intrinsic_upper}. Finally, suppose that $s=\varphi\circ T$ for a measurable map
$\varphi:\mathcal T\to\mathbb R$.
The assumption $v_s<\infty$ and boundedness of $M$ imply that
$s(H)$ is square-integrable.
Since $\E[M-M_T\mid T]=0$ and $s(H)$ is determined by $T(H)$,
expanding the squared difference gives
\begin{equation}\label{approx:eq:projection}
\E[(M-s(H))^2]
=v_T+\E[(M_T-s(H))^2].
\end{equation}
By the Cauchy--Schwarz inequality and
\eqref{approx:eq:projection},
\[
u_T\le\sqrt{v_T}\le\sqrt{v_s}.
\]
Combining \eqref{approx:eq:conditional_l1} with
\eqref{approx:eq:comparison} therefore gives
$\Delta_\varepsilon(T;P)\le a\sqrt{v_s}$.
The bounds by $6(av_s)^{2/3}$ and $8\delta_s^2$ follow from
\eqref{approx:eq:routing_upper} and
\eqref{approx:eq:comparison}.
Together with the cap \eqref{approx:eq:cap}, these inequalities
prove \eqref{approx:eq:score_upper}. When $k=1$, the sums in \eqref{approx:eq:crossing} and
\eqref{approx:eq:conditional_l1} are empty, so
$\mathcal E_{g^\star}(s)=J_{g^\star}(T)=0$.
Then \eqref{rep:eq:fixed_codebook_bound} gives
$\Delta_\varepsilon(T;P)=0$.
At $\varepsilon=0$, every admissible channel has the same
output distribution for all input values. Its output is therefore
independent of $Y$, so the constant prediction $\mu$ is optimal and
\[
V_0(P;H)=V_0(P;T)=\Var(Y).
\]
Choosing $g^\star=(\mu)$ gives
$\Delta_0(T;P)=\mathcal E_{g^\star}(s)=0$
for every summary and score.
\end{proof}

\subsection{Lower Bound Using Four Representation Values}
\label{approx:app:lower}

\begin{proof}[Proof of Theorem~\ref{approx:thm:modulus}]
Fix $0<\varepsilon\le\log4$.
Taking the supremum in \eqref{approx:eq:intrinsic_upper} over
distributions and summaries satisfying $v_T\le v$, and using
$u_T\le\sqrt{v_T}\le\sqrt v$, gives
\[
\Omega_\varepsilon(v)
\le\min\{a/4,\ a\sqrt v,\ 6(av)^{2/3}\}
\le6\Gamma_a(v).
\]
The last inequality follows by comparing the three terms with
those in \eqref{approx:eq:gamma}. For the lower bound, take $0<w,h\le1/4$ with $h\ge aw$.
Let $H$ take values in $\{1,\ldots,4\}$ with
$\Pp(H=i)=p_i$, and let $Y\mid H=i$ be Bernoulli with
mean $m_i$, where
\begin{equation}\label{approx:eq:lower_family}
\begin{aligned}
(m_1,m_2,m_3,m_4)
&=(1/4,\ 1/2-h,\ 1/2+h,\ 3/4),\\
(p_1,p_2,p_3,p_4)
&=((1-w)/2,\ w/2,\ w/2,\ (1-w)/2).
\end{aligned}
\end{equation}
Define the summary map by
\[
T(1)=1,\qquad T(2)=T(3)=2,\qquad T(4)=3.
\]
The target mean is $\mu=1/2$.
The summary values $1,2,3$ have probabilities
$(1-w)/2,w,(1-w)/2$ and conditional target means
$1/4,1/2,3/4$, respectively.
The difference $M-M_T$ equals $-h$ at $H=2$, $h$ at $H=3$,
and zero otherwise. Hence
\begin{equation}\label{approx:eq:lower_errors}
v_T=wh^2,\qquad u_T=wh,\qquad\delta_T=h.
\end{equation}
We first compute $V_\varepsilon(P;T)$.
Parts~(i)--(iii) of Lemma~\ref{rep:lem:finite} provide an
optimal predictor using $T(H)$ with a conditional-mean decoder,
distinct prediction values, and positive selection probability
for every index before randomization.
Since $M_T$ has three possible values, this predictor uses at
most three indices. Selecting the nearest prediction value
assigns consecutive values of $M_T$ to each index. Thus its
assignment gives one of the following partitions of the summary
values:
\[
\{1,2,3\},\qquad
\{1\}\mid\{2,3\},\qquad
\{1,2\}\mid\{3\},\qquad
\{1\}\mid\{2\}\mid\{3\}.
\]
For each partition, apply randomized response to the group
index and use the conditional-mean decoder for that channel.
These four predictors satisfy the local privacy constraint,
and the list includes an optimal predictor. Their minimum
expected squared prediction error therefore equals
$V_\varepsilon(P;T)$. Equation~\eqref{rep:eq:explained_variance} gives the reduction
in expected squared prediction error relative to the constant
prediction $\mu$ for each of these predictors.
For either binary partition, this reduction is
\begin{equation}\label{approx:eq:coarse_oracle_gain}
\Phi_0=\frac{a(1-w)^2}{16(1-aw^2)}.
\end{equation}
For the partition into three singleton groups, it is
\[
\Phi_3=\frac{c^2(1-w)^2}
{16(r+2)(r+1-(r-1)w)}.
\]
Since $a>0$ and $w<1$, we have $\Phi_0>0$, and
\[
\frac{\Phi_3}{\Phi_0}
=\frac{r+1+(r-1)w}{r+2}
\le1.
\]
The inequality follows from
$(r-1)w\le3/4<1$, since $r\le4$ and $w\le1/4$.
The constant predictor gives no reduction. Consequently,
\[
V_\varepsilon(P;T)
=\Var(Y)-\max\{0,\Phi_0,\Phi_3\}
=\Var(Y)-\Phi_0.
\]

To bound $V_\varepsilon(P;H)$, partition the representation
values into $\{1,2\}$ and $\{3,4\}$, each having probability
$1/2$. Apply binary randomized response to the group index
and use its conditional-mean decoder.
By \eqref{rep:eq:explained_variance}, this predictor has expected
squared prediction error $\Var(Y)-\Phi_{\rm bin}$, where
\[
\Phi_{\rm bin}
=a\left(\frac{1-w}{4}+wh\right)^2.
\]
Since this predictor is admissible,
$V_\varepsilon(P;H)\le\Var(Y)-\Phi_{\rm bin}$.
Combining this inequality with the exact value of
$V_\varepsilon(P;T)$ gives
\begin{align}
\Delta_\varepsilon(T;P)
&\ge\Phi_{\rm bin}-\Phi_0\notag\\
&=\frac a2(1-w)wh+aw^2h^2
-\frac{a^2(1-w)^2w^2}{16(1-aw^2)}\notag\\
&\ge\left(\frac38-\frac1{15}\right)awh
=\frac{37}{120}awh.
\label{approx:eq:lower_gap}
\end{align}
The last inequality uses $1-w\ge3/4$, nonnegativity of
$aw^2h^2$, and
\[
\frac{a^2(1-w)^2w^2}{16(1-aw^2)}
\le\frac{a^2w^2}{15}
\le\frac{awh}{15}.
\]
Here $1-aw^2\ge15/16$ follows from $a\le1$ and $w\le1/4$,
and the last inequality follows from $aw\le h$. For $v>0$, choose
\begin{equation}\label{approx:eq:lower_parameters}
w=\min\{1/4,(v/a^2)^{1/3}\},\qquad
h=\min\{1/4,\sqrt{v/w}\}.
\end{equation}
These choices have the following three forms:
\[
(w,h)=
\begin{cases}
((v/a^2)^{1/3},\ a(v/a^2)^{1/3}),
&0<v\le a^2/64,\\
(1/4,\ 2\sqrt v),
&a^2/64\le v\le1/64,\\
(1/4,\ 1/4),
&v\ge1/64.
\end{cases}
\]
All three choices have $0<w,h\le1/4$.
In the first two cases, $wh^2=v$; in the third,
$wh^2=1/64\le v$.
The condition $h\ge aw$ holds by equality in the first case,
by $v\ge a^2/64$ in the second, and by $a\le1$ in the third.
The corresponding values of $awh$ are
$(av)^{2/3}$, $(a/2)\sqrt v$, and $a/16$, respectively.
By the definition of $\Gamma_a(v)$ in
\eqref{approx:eq:gamma}, each is at least $\Gamma_a(v)/16$.
Since $v_T=wh^2\le v$, the constructed distribution and summary
belong to the class in \eqref{approx:eq:modulus_definition}.
Combining this fact with \eqref{approx:eq:lower_gap} gives
\[
\Omega_\varepsilon(v)
\ge\Delta_\varepsilon(T;P)
\ge\frac{37}{120}awh
\ge\frac{37}{1920}\Gamma_a(v).
\]
At $v=0$, every admissible pair $(P,T)$ satisfies $v_T=0$,
so \eqref{approx:eq:intrinsic_upper} gives
$\Delta_\varepsilon(T;P)=0$ and hence
$\Omega_\varepsilon(0)=0$.
At $\varepsilon=0$, every admissible channel has the same
output distribution for all input values. Its output is therefore
independent of $Y$, so the constant prediction $\mu$ is optimal and
\[
V_0(P;H)=V_0(P;T)=\Var(Y).
\]
Thus $\Omega_0(v)=0$ for every $v\ge0$.
\end{proof}
For $0<\varepsilon\le\log4$ and $0<w\le1/4$, set $h=aw$.
Equations~\eqref{approx:eq:lower_errors} and
\eqref{approx:eq:lower_gap} give
\[
\Delta_\varepsilon(T;P)
\ge\frac{37}{120}a u_T
=\frac{37}{120}(a v_T)^{2/3}
=\frac{37}{120}\delta_T^2.
\]
For this family, the upper bounds involving $u_T$, $v_T$, and
$\delta_T$ in \eqref{approx:eq:intrinsic_upper} therefore differ
from the deficiency by at most universal constant factors. For every admissible distribution and summary, the law of total
variance and $0\le M\le1$ give
\[
v_T=\E[(M-M_T)^2]
=\Var(M)-\Var(M_T)
\le\Var(M)\le1/4.
\]
Thus the class in \eqref{approx:eq:modulus_definition} is the
same for every $v\ge1/4$, and
\[
\Omega_\varepsilon(v)=\Omega_\varepsilon(1/4),
\qquad v\ge1/4.
\]

\subsection{Minimum Private Prediction Errors for the Four-Point Family}
\label{approx:app:four_point}

We compute the two minimum private prediction errors in
Example~\ref{approx:ex:four_point}.
Fix $\varepsilon=\log2$ and $0<t\le1/8$, and write
\[
(h_1,h_2,h_3,h_4)=(0,1/2-t,1/2+t,1).
\]
Define
\[
A=(1-t)/2,\qquad B=t/2,\qquad
u=(1-t)/4,\qquad z=t^2/2.
\]
The probabilities of these representation values are
$(A,B,B,A)$, respectively, and $\mu=\E[Y]=1/2$.
Their centered first moments satisfy
\[
\left(\E[(Y-\mu)\ind\{H=h_i\}]\right)_{i=1}^4
=(-u,-z,z,u).
\]
Using $Y=H$ and $M_T=T(H)$ gives
\[
\begin{aligned}
\Var(Y)
&=2A(1/2)^2+2Bt^2
=\frac{1-t}{4}+t^3,\\
v_T&=2Bt^2=t^3,\qquad
u_T=2Bt=t^2,\qquad
\delta_T=t.
\end{aligned}
\]

\emph{Minimum error using $H$.}
At $\varepsilon=\log2$, we have $K_\varepsilon=3$.
Lemma~\ref{rep:lem:finite} therefore provides an optimal
predictor with at most three outputs, a conditional-mean decoder,
distinct prediction values, and positive selection probability
for every index before randomization.
Since $M=H$, its nearest-value selection rule partitions the
four ordered values into at most three nonempty consecutive groups.
The table below lists all seven such partitions.
A group $C\subseteq\{1,2,3,4\}$ represents the set
$\{h_i:i\in C\}$. For each partition, apply randomized response to the group
index and use the conditional-mean decoder for that channel.
Equation~\eqref{rep:eq:explained_variance} gives the reductions
in expected squared prediction error relative to the constant
prediction $\mu$ shown in the table.
\begin{center}
\begin{tabular}{@{}ll@{}}
\toprule
Groups of representation indices & Reduction in prediction error\\
\midrule
$\{1,2,3,4\}$ & $0$\\
$\{1\}\mid\{2,3,4\}$ & $F_T$\\
$\{1,2\}\mid\{3,4\}$ & $F_H$\\
$\{1,2,3\}\mid\{4\}$ & $F_T$\\
$\{1\}\mid\{2\}\mid\{3,4\}$ & $F_{31}$\\
$\{1\}\mid\{2,3\}\mid\{4\}$ & $F_3$\\
$\{1,2\}\mid\{3\}\mid\{4\}$ & $F_{31}$\\
\bottomrule
\end{tabular}
\end{center}
The reductions are
\begin{align*}
F_T&=\frac{(1-t)^2}{4(9-t^2)},\\
F_H&=\frac{(1-t+2t^2)^2}{36}
=\frac49(u+z)^2,\\
F_3&=\frac{(1-t)^2}{16(3-t)},\\
F_{31}&=\frac14\left\{
\frac{u^2}{1+A}+\frac{z^2}{1+B}
+\frac23(u+z)^2\right\}.
\end{align*}
All seven predictors satisfy the local privacy constraint,
and the list contains an optimal predictor.
Their minimum expected squared prediction error therefore
equals $V_{\log2}(P;H)$. On the stated range of $t$, we have $F_T,F_3>0$ and
\[
\frac{F_T}{F_3}=\frac4{3+t}>1.
\]
Since $A,B,u,z\ge0$ and $u+z>0$,
\[
\begin{aligned}
F_{31}
&\le\frac14\left\{u^2+z^2+\frac23(u+z)^2\right\}\\
&\le\frac5{12}(u+z)^2
<\frac49(u+z)^2
=F_H.
\end{aligned}
\]
Subtracting $F_T$ from $F_H$ gives
\begin{equation}\label{approx:eq:four_point_gap}
F_H-F_T
=\frac{t^2(35-34t+31t^2+4t^3-4t^4)}{36(9-t^2)}
>0,
\qquad 0<t\le1/8.
\end{equation}
The denominator is positive, and the polynomial in parentheses
is at least $35-34/8-4/8^4>0$.
Thus
\[
\begin{aligned}
V_{\log2}(P;H)
&=\Var(Y)-\max\{0,F_T,F_H,F_3,F_{31}\}\\
&=\Var(Y)-F_H.
\end{aligned}
\]

\emph{Minimum error using $T(H)$.}
The summary has values $0,1/2,1$, with probabilities
$A,2B,A$ and conditional target means $0,1/2,1$, respectively.
Applying Lemma~\ref{rep:lem:finite} to $T(H)$ gives an optimal
predictor whose index assignment is one of the four consecutive
partitions of these three values.
The corresponding rows of the table keep indices $2$ and $3$
in the same group and have reductions $0,F_T,F_T,F_3$.
Each of these predictors is admissible using $T(H)$.
Since $F_T>F_3>0$,
\[
V_{\log2}(P;T)
=\Var(Y)-\max\{0,F_T,F_3\}
=\Var(Y)-F_T.
\]

\emph{Deficiency and limiting coefficient.}
The two minimum prediction errors give
\[
\Delta_{\log2}(T;P)
=V_{\log2}(P;T)-V_{\log2}(P;H)
=F_H-F_T.
\]
Since $v_T^{2/3}=t^2$, \eqref{approx:eq:four_point_gap} yields
\[
\lim_{t\downarrow0}
\frac{\Delta_{\log2}(T;P)}{v_T^{2/3}}
=\frac{35}{36\cdot9}
=\frac{35}{324}.
\]
\section{Proofs for Learning with Finitely Many Representation Values}
\label{learn:app:proofs}

We prove the learning results in Section~\ref{sec:learning}.
The upper and lower bounds in Theorem~\ref{learn:thm:minimax}
use the same benchmark $V_\varepsilon(P;H)$, defined in
\eqref{eq:oracle} by minimizing over all admissible private
channels and decoders. Throughout this appendix, for $i\in[d]$, write
\[
 p_i=\Pp(H=i),\qquad
 m_i=m(i),\qquad
 q_i=\E[Y\ind\{H=i\}].
\]
For $p_i>0$, $m_i=\E[Y\mid H=i]$; for $p_i=0$, choose
$m_i$ arbitrarily in $[0,1]$. Thus $q_i=p_i m_i$ for every
$i\in[d]$. We use the representation of an optimal private predictor by a
finite decoder codebook in Lemma~\ref{rep:lem:finite}, the range
bound for conditional-mean decoders in
Lemma~\ref{approx:lem:contraction}, and the weighted probability
bound near optimal codebook midpoints in
Lemma~\ref{approx:lem:boundary}.

\subsection{Exact Ordered Optimization}
\label{learn:app:ordered}
We show that the dynamic program in Section~\ref{learn:sec:algorithm}
minimizes $R_{\widetilde P}(Q,g)$ over $\mathcal C_\rho(s)$ for
any fixed score map $s:[d]\to[0,1]$. Taking $s=\widetilde s$
gives the optimization claim in Proposition~\ref{learn:prop:algorithm}. Fix a finite $\varepsilon\ge0$ and the sanitized probability law
$\widetilde P$ defined in Section~\ref{learn:sec:algorithm}.
Write $\widetilde\E$ and $\widetilde\Var$ for expectation and
variance under $\widetilde P$, and put $c=e^\varepsilon-1$. Let $x_1<\cdots<x_{d_s}$ be the distinct values of $s(H)$ having
positive probability under $\widetilde P$. For each such score,
define the corresponding group of representation values by
\[
 C_\ell=\{h\in[d]:s(h)=x_\ell\},
 \qquad \ell=1,\ldots,d_s.
\]
For an interval $I=\{i,\ldots,j\}$ of group indices, where
$1\le i\le j\le d_s$, let $C_I=\bigcup_{\ell\in I}C_\ell$
and define
\[
 \begin{aligned}
 \widetilde p_I
 &=\widetilde P(H\in C_I)
 =\sum_{\ell\in I}\sum_{h\in C_\ell}\widetilde p_h,\\
 \widetilde q_I
 &=\widetilde\E[Y\ind\{H\in C_I\}]
 =\sum_{\ell\in I}\sum_{h\in C_\ell}\widetilde q_h.
 \end{aligned}
\]
These quantities determine $G(I)$ and $\eta(I)$ through
\eqref{learn:eq:interval}.
\begin{lemma}[Ordered optimizer]
\label{learn:lem:ordered}
The dynamic program \eqref{learn:eq:dp}, including the final
maximization of $E[k,i,d_s]/(k+c)$, returns a predictor attaining
\[
 \inf_{(Q,g)\in\mathcal C_\rho(s)} R_{\widetilde P}(Q,g).
\]
For $\varepsilon>0$, there exists an optimal predictor with
$k\le\min\{d_s,K_\varepsilon\}$ outputs for which each index
is selected with positive probability under $\widetilde P$
before randomization. Its decoder satisfies
$g_j=\widetilde\E[Y\mid Z=j]\in[0,1]$ for $j=1,\ldots,k$.
At $\varepsilon=0$, one output with decoder value
$\widetilde\mu$ attains the minimum.
\end{lemma}

\begin{proof}
At $\varepsilon=0$, we have $\rho=0$, so the decoder must be
constant. The one-interval partition with decoder value
$\widetilde\mu$ attains the minimum risk $\widetilde\Var(Y)$.
Assume henceforth that $\varepsilon>0$.

\emph{Existence of a minimizer without the span constraint.}
Remove the constraint $g_k-g_1\le\rho$ from $\mathcal C_\rho(s)$,
retaining the ordered intervals and nondecreasing real decoder
values. For a partition of $[0,1]$ into successive intervals
$A_1,\ldots,A_k$, write
\[
 I_j=\{\ell\in\{1,\ldots,d_s\}:x_\ell\in A_j\},
 \qquad j=1,\ldots,k.
\]
If $I_j=\varnothing$, set
$\widetilde p_{I_j}=\widetilde q_{I_j}=0$ and
$\eta(I_j)=\widetilde\mu$. Let $J$ be the index for which $s(H)\in A_J$. The channel $Q$
applies randomized response to $J$ and produces the output $Z$.
Averaging over randomized response and expanding the squares gives
\begin{equation}\label{learn:eq:ordered-risk}
 \begin{aligned}
 (k+c)R_{\widetilde P}(Q,g)
 &=\sum_{j=1}^k\widetilde\E[(Y-g_j)^2]
   +c\,\widetilde\E[(Y-g_J)^2]\\
 &=(k+c)\widetilde\E[Y^2]+\sum_{j=1}^k
 \left\{(1+c\widetilde p_{I_j})g_j^2
          -2(\widetilde\mu+c\widetilde q_{I_j})g_j\right\}.
 \end{aligned}
\end{equation}
For this partition, fitting the decoder is a weighted isotonic
least-squares problem with positive weights
$(1+c\widetilde p_{I_j})/(k+c)$ and unconstrained minimizers
$\eta(I_j)$. The constant prediction $\widetilde\mu$ is feasible, so it
suffices to consider predictors with risk
$R\le\widetilde\Var(Y)$. Suppose $\widetilde P(J=j)=0$
and $g_j=b$. Then $k\ge2$. Extend an adjacent interval over
$A_j$, remove output $j$, and apply randomized response to the
remaining $k-1$ indices. This preserves the decoder value
$g_J$ selected before randomization with probability one under
$\widetilde P$.
The sum in the first line of \eqref{learn:eq:ordered-risk}
loses one term $\widetilde\E[(Y-b)^2]$. Thus the new risk is
\begin{equation}\label{learn:eq:delete}
 R'=\frac{(k+c)R-\widetilde\E[(Y-b)^2]}{k+c-1}\le R,
\end{equation}
where the inequality follows from
$\widetilde\E[(Y-b)^2]\ge\widetilde\Var(Y)\ge R$.
This deletion preserves the order of the decoder values.
Repeating it leaves at most $d_s$ intervals, each selected
with positive probability. There are finitely many partitions of $\{1,\ldots,d_s\}$ into
consecutive nonempty sets. For each such partition, the risk
in \eqref{learn:eq:ordered-risk} depends only on the group
assignments and the decoder values. As a function of $g$,
it is a coercive quadratic on the closed set
$\{g\in\mathbb R^k:g_1\le\cdots\le g_k\}$ and therefore attains
its minimum. Taking the smallest of these minima gives a
minimizer of the enlarged problem.

\emph{Conditional-mean decoder and span bound.}
Among the minimizers of the enlarged problem, choose one with
the fewest outputs and denote its risk by $R$. If two adjacent
decoder values both equal $b$, merge their intervals and remove
one output. This preserves $g_J$ at every input
and removes one copy of $\widetilde\E[(Y-b)^2]$ from the sum in
\eqref{learn:eq:ordered-risk}. Hence \eqref{learn:eq:delete}
again gives $R'\le R$. The merged predictor is feasible for the
enlarged problem, so optimality forces $R'=R$. This contradicts
the choice of a minimizer with the fewest outputs.

Thus $g_1<\cdots<g_k$, and the order constraints are locally
inactive. Setting the partial derivatives with respect to $g_j$
in \eqref{learn:eq:ordered-risk} to zero gives $g_j=\eta(I_j)$.
Randomized response gives
\[
 \widetilde P(Z=j)=\frac{1+c\widetilde p_{I_j}}{k+c}>0,
 \qquad
 \widetilde\E[Y\ind\{Z=j\}]
 =\frac{\widetilde\mu+c\widetilde q_{I_j}}{k+c}.
\]
Dividing the second expression by the first gives
\[
 g_j=\eta(I_j)=\widetilde\E[Y\mid Z=j]\in[0,1],
 \qquad j=1,\ldots,k.
\]
Since every output has positive probability,
Lemma~\ref{approx:lem:contraction} applied under $\widetilde P$
gives $g_k-g_1\le\rho$. The chosen minimizer therefore belongs
to $\mathcal C_\rho(s)$, so the enlarged and original problems
have the same minimum.

\emph{Bound on the number of outputs.}
We adapt the comparison in part~(iv) of the proof of
Lemma~\ref{rep:lem:finite} in Appendix~\ref{rep:app:reduction}.
For the chosen minimizer, define
\[
 u_j=\widetilde q_{I_j}-\widetilde\mu\,\widetilde p_{I_j},
 \qquad j=1,\ldots,k.
\]
Since the intervals partition the score range, their probabilities
sum to one and their target moments sum to $\widetilde\mu$.
Hence, using \eqref{learn:eq:interval},
\[
 \sum_{j=1}^k u_j=0,
 \qquad
 g_j-\widetilde\mu=\frac{cu_j}{1+c\widetilde p_{I_j}}.
\]
If all $u_j$ vanish, strict ordering of the decoder values
implies $k=1$. Otherwise, put
\[
 U=\sum_{j:u_j>0}u_j=-\sum_{j:u_j<0}u_j>0.
\]
Since $c>0$, the sign of $u_j$ is the sign of
$g_j-\widetilde\mu$. Thus the indices with $u_j\le0$ form
an initial block and those with $u_j>0$ form a final block.
Both blocks are nonempty. Merging the intervals within each
block gives two consecutive intervals with probabilities
$p_-,p_+>0$, respectively, where $p_-+p_+=1$. Apply binary randomized response to the two interval indices.
The conditional-mean decoder has values
\[
 \widetilde\mu-\frac{cU}{1+cp_-}
 <\widetilde\mu<
 \widetilde\mu+\frac{cU}{1+cp_+}.
\]
These values are ordered, and
Lemma~\ref{approx:lem:contraction} bounds their span by $\rho$.
The binary predictor therefore belongs to $\mathcal C_\rho(s)$. Let $\Phi_k$ and $\Phi_2$ denote the reductions in risk relative
to the constant prediction $\widetilde\mu$ for the chosen
minimizer and the binary predictor, respectively.
Equation~\eqref{rep:eq:explained_variance} under $\widetilde P$
gives
\[
 \begin{aligned}
 \Phi_k
 &=\frac{c^2}{k+c}\sum_{j=1}^k
   \frac{u_j^2}{1+c\widetilde p_{I_j}}
 \le\frac{2c^2U^2}{k+c},\\
 \Phi_2
 &=\frac{c^2U^2}{(1+cp_-)(1+cp_+)}
 \ge\frac{4c^2U^2}{(c+2)^2}.
 \end{aligned}
\]
For the first inequality, the positive and negative $u_j$
each contribute at most $U^2$ to $\sum_j u_j^2$, and
$1+c\widetilde p_{I_j}\ge1$. The second uses
$p_-p_+\le1/4$ and $p_-+p_+=1$.
Thus $\Phi_2\ge\Phi_k$ whenever
\[
 \frac4{(c+2)^2}\ge\frac2{k+c}
 \quad\Longleftrightarrow\quad
 k\ge\frac{e^{2\varepsilon}+3}{2}.
\]
If $k>2$ satisfied this inequality, the binary predictor would
have risk at most $R$ and hence equal to $R$ by optimality.
This would give a minimizer with fewer outputs, contrary to
our choice. Since $k$ is an integer, $k\le K_\varepsilon$.

\emph{Optimality of the dynamic program.}
For a partition into $k$ intervals of positive selection
probability with $g_j=\eta(I_j)$, substituting
\eqref{learn:eq:interval} into \eqref{learn:eq:ordered-risk}
gives
\[
 R_{\widetilde P}(Q,g)
 =\widetilde\E[Y^2]-\frac1{k+c}\sum_{j=1}^k G(I_j).
\]
For each final interval, the recurrence \eqref{learn:eq:dp}
allows exactly those preceding intervals whose decoder values
do not exceed that of the final interval. Starting from
$E[1,0,j]=G((0,j])$, induction on $k$ shows that
$\max_i E[k,i,d_s]$ is the largest sum of gains over partitions
of $\{1,\ldots,d_s\}$ into $k$ consecutive nonempty sets with
nondecreasing decoder values $\eta(I_j)$, whenever such a
partition exists. Maximizing $E[k,i,d_s]/(k+c)$ over the
feasible final states therefore minimizes the risk across
the output counts $1\le k\le\min\{d_s,K_\varepsilon\}$. To extend each candidate partition to $[0,1]$, place each
internal boundary at the first score in the block to its right
and assign the boundary to that block, as in
Section~\ref{learn:sec:algorithm}. This defines an index for
every representation value and preserves the assignments at
$x_1,\ldots,x_{d_s}$, so the risk under $\widetilde P$ is
unchanged. Each candidate uses a conditional-mean decoder for
an $\varepsilon$-locally private channel. By
Lemma~\ref{approx:lem:contraction}, its span is at most $\rho$.
Thus every candidate belongs to $\mathcal C_\rho(s)$, and
the preceding construction shows that the candidates include
a minimizer over this class. The dynamic program therefore
attains the stated infimum.
\end{proof}
\subsection{Pilot Estimation and Codebook Index Selection}
\label{learn:app:pilot}

We first bound the excess risk of selecting a codebook index
using a perturbed score. For the pilot in
Section~\ref{learn:sec:algorithm}, this bound separates the
error in estimating $M$ from the effect of adding privacy noise.

\begin{lemma}[Index selection with a perturbed score]
\label{learn:lem:routing}
Fix a finite $\varepsilon\ge0$. Let
$s,\widetilde s:[d]\to\mathbb R$ be possibly random score maps
such that the pair $(s,\widetilde s)$ is independent of the test
pair $(H,Y)\sim P$. Suppose that
\[
 \E[(M-s(H))^2]\le v,\qquad
 \E[|s(H)-\widetilde s(H)|]\le u
\]
for some finite $v,u\ge0$. These expectations average over the
score maps and the independent representation value $H$. For $\varepsilon>0$, choose a codebook $g^\star$ with distinct
prediction values satisfying $L_H(g^\star)=V_\varepsilon(P;H)$,
as provided by Lemma~\ref{rep:lem:finite}.
At $\varepsilon=0$, take $g^\star=(\mu)$.
For the channel $Q_{g^\star,\widetilde s}$ in
\eqref{approx:eq:score_channel},
\[
 \E[R_P(Q_{g^\star,\widetilde s},g^\star)]-V_\varepsilon(P;H)
 \le\min\{2a\sqrt v,16(av)^{2/3}\}+4au.
 \tag{\ref{learn:eq:routing}}
\]
The outer expectation averages over the score maps. For $n\ge2$ and $n\kappa\ge1$, the pilot scores
\[
 s(i)=s_i=\frac{A_i+1/2}{A_i+B_i+1},
 \qquad \widetilde s(i)=\widetilde s_i,\qquad i\in[d],
\]
with $\widetilde s_i$ defined in \eqref{learn:eq:pilot},
satisfy the bounds in \eqref{learn:eq:pilot-moments}.
\end{lemma}

\begin{proof}
\emph{Excess risk from index selection.}
Let $k$ be the number of prediction values in $g^\star$.
If $k=1$, every score selects index $1$, so the excess risk
in \eqref{learn:eq:routing} is zero. This includes
$\varepsilon=0$. Suppose $k\ge2$. Use the midpoints $b_j$, gaps $d_j$, and
weight $\gamma_k=c/(k+c)$ from Section~\ref{sec:approximation}.
Lemma~\ref{approx:lem:contraction} and
\eqref{approx:eq:boundary} give
\begin{equation}\label{learn:eq:boundary}
 \gamma_k\sum_{j=1}^{k-1}d_j\le a,\qquad
 \gamma_k\sum_{j=1}^{k-1}d_j\Pp(|M-b_j|\le z)\le4z
 \quad(z\ge0).
\end{equation}
At $z=0$, the second inequality follows from
$\Pp(M=b_j)=0$ in Lemma~\ref{approx:lem:boundary}.
Define
\[
 e=|M-s(H)|,\qquad
 \delta=|s(H)-\widetilde s(H)|,\qquad
 r_j=|M-b_j|.
\]
With the smallest-index tie convention, the event that replacing
$M$ by $\widetilde s(H)$ crosses midpoint $b_j$ is
\[
 C_j(\widetilde s)
 =\{M\le b_j<\widetilde s(H)\}
  \cup\{\widetilde s(H)\le b_j<M\}.
\]
Conditional on the score maps, the test pair has law $P$ and
$\widetilde s$ is bounded on the finite set $[d]$.
Applying the crossing identity \eqref{approx:eq:crossing} in
Appendix~\ref{approx:app:routing} to $\widetilde s$ and then
averaging over the score maps gives
\[
 \E[\mathcal E_{g^\star}(\widetilde s)]
 =2\gamma_k\sum_{j=1}^{k-1}
 d_j\E[r_j\ind_{C_j(\widetilde s)}].
\]
On $C_j(\widetilde s)$, we have
$r_j\le|M-\widetilde s(H)|\le e+\delta$.
Thus \eqref{learn:eq:boundary} and the Cauchy-Schwarz inequality
give
\[
 \E[\mathcal E_{g^\star}(\widetilde s)]
 \le2a(\E e+\E\delta)
 \le2a\sqrt v+2au.
\]
For the second bound, fix $\tau>0$.
On a crossing for which $r_j>2\delta$, the inequality
$r_j\le e+\delta$ implies $r_j\le2e$.
Splitting these crossings according to whether $e\le\tau$ gives
\[
 r_j\ind_{C_j(\widetilde s)}
 \le 2\delta
    +2\tau\ind\{r_j\le2\tau\}
    +2e\ind\{e>\tau\}.
\]
Taking expectations and summing with weights $2\gamma_k d_j$
yields
\[
 \E[\mathcal E_{g^\star}(\widetilde s)]
 \le 4a\E\delta
   +4\tau\gamma_k\sum_{j=1}^{k-1}d_j\Pp(r_j\le2\tau)
   +4a\E[e\ind\{e>\tau\}]
 \le 4au+32\tau^2+\frac{4av}{\tau}.
\]
The last inequality uses \eqref{learn:eq:boundary} with
$z=2\tau$ and $e\ind\{e>\tau\}\le e^2/\tau$.
For $v>0$, we have $av>0$ since $k\ge2$ implies
$\varepsilon>0$. Taking $\tau=(av)^{1/3}/2$ gives
\[
 \E[\mathcal E_{g^\star}(\widetilde s)]
 \le 16(av)^{2/3}+4au.
\]
Since $2au\le4au$, combining the two bounds proves
\eqref{learn:eq:routing}. If $v=0$, the first bound already
gives $\E[\mathcal E_{g^\star}(\widetilde s)]\le2au$.

\emph{Mean squared error before adding noise.}
We now prove \eqref{learn:eq:pilot-moments}. Assume $n\ge2$
and $n\kappa\ge1$, so $\bar\alpha=\min\{1,\alpha\}>0$.
For the pilot scores, take
\[
 v=\E[(M-s(H))^2],\qquad
 u=\E[|s(H)-\widetilde s(H)|].
\]
For $i\in[d]$, define the pilot count
\[
 N_i=\sum_{\ell=1}^{n_1}\ind\{H_\ell=i\}=A_i+B_i.
\]
For $p_i>0$, conditional on $N_i$, the $N_i$ targets in $A_i$
are independent draws from the distribution of $Y$ given $H=i$.
Since $Y^2\le Y$,
\[
 \E[A_i\mid N_i]=N_i m_i,\qquad
 \Var(A_i\mid N_i)\le N_i m_i(1-m_i).
\]
Using $s_i=(A_i+1/2)/(N_i+1)$ gives
\[
 \begin{aligned}
 \E[(s_i-m_i)^2\mid N_i]
 &=\frac{\Var(A_i\mid N_i)+(1/2-m_i)^2}{(N_i+1)^2}\\
 &\le\frac{N_i m_i(1-m_i)+(1/2-m_i)^2}{(N_i+1)^2}
 \le\frac1{4(N_i+1)}.
 \end{aligned}
\]
The last inequality uses $m_i(1-m_i)\le1/4$ and
$(1/2-m_i)^2\le1/4$. If $p_i=0$, then $N_i=0$ and
$s_i=1/2$ with probability one, so the same bound holds
for every choice of $m_i\in[0,1]$. Since $N_i$ has the binomial distribution with parameters
$n_1$ and $p_i$, integrating
$\E[x^{N_i}]=(1-p_i+p_i x)^{n_1}$ over $[0,1]$ gives
\begin{equation}\label{learn:eq:count-identity}
 p_i\E\!\left[\frac1{N_i+1}\right]
 =\int_0^1 p_i(1-p_i+p_i x)^{n_1}\,dx
 =\frac{1-(1-p_i)^{n_1+1}}{n_1+1}.
\end{equation}
The test representation $H$ is independent of the pilot sample.
Consequently,
\[
 v=\sum_{i=1}^d p_i\E[(s_i-m_i)^2]
 \le\frac14\sum_{i=1}^d p_i\E\!\left[\frac1{N_i+1}\right]
 \le\min\left\{\frac14,\frac{d}{4(n_1+1)}\right\}.
\]
The two bounds follow from $1/(N_i+1)\le1$ and
\eqref{learn:eq:count-identity}, respectively.

\emph{Expected absolute change due to privacy noise.}
For nonnegative $x,y,x',y'$,
\begin{equation}\label{learn:eq:ratio}
 \left|\frac{x'+1/2}{x'+y'+1}
       -\frac{x+1/2}{x+y+1}\right|
 \le\frac{|x'-x|+|y'-y|}{x+y+1}.
\end{equation}
After putting the fractions over a common denominator, the
numerator of their difference is
\[
 (x'-x)(y'+1/2)-(y'-y)(x'+1/2).
\]
Both $y'+1/2$ and $x'+1/2$ are at most $x'+y'+1$,
which gives \eqref{learn:eq:ratio} by the triangle inequality. Apply \eqref{learn:eq:ratio} with $(x,y)=(A_i,B_i)$ and
$(x',y')=(\widetilde A_i,\widetilde B_i)$. Clipping each
noisy sum at zero cannot increase its distance from the original
nonnegative sum. Conditional on the pilot sample, each Laplace
noise variable has expected absolute value $2/\bar\alpha$.
Since $A_i+B_i=N_i$, we obtain
\[
 \E[|\widetilde s_i-s_i|\mid (H_\ell,Y_\ell)_{\ell=1}^{n_1}]
 \le\frac4{\bar\alpha(N_i+1)}.
\]
Averaging over the pilot sample and the independent test
representation, then applying \eqref{learn:eq:count-identity},
gives
\[
 u=\sum_{i=1}^d p_i\E[|\widetilde s_i-s_i|]
 \le\frac4{\bar\alpha}
     \sum_{i=1}^d p_i\E\!\left[\frac1{N_i+1}\right]
 \le\frac{4d}{\bar\alpha(n_1+1)}.
\]
Since $s_i,\widetilde s_i\in[0,1]$ for every $i$, we also
have $u\le1$. This completes the proof of
\eqref{learn:eq:pilot-moments}.
\end{proof}

\subsection{Private Calibration of the Channel and Decoder}
\label{learn:app:calibration}

For a fixed score map $s$, we compare the population risk of the
predictor fitted under $\widetilde P$ with the infimum of the
population risk over $\mathcal C_\rho(s)$. We then apply this
comparison conditionally on the private pilot to prove the upper
bound in Theorem~\ref{learn:thm:minimax}.

\begin{lemma}[Calibration bound]
\label{learn:lem:calibration}
Fix integers $d,N\ge1$, a finite $\varepsilon\ge0$,
$\bar\alpha>0$, and a score map $s:[d]\to[0,1]$.
Apply the calibration and ordered optimization steps of
Section~\ref{learn:sec:algorithm} with score map $s$ to $N$
independent records drawn from $P$. The resulting predictor
$(\widehat Q,\widehat g)$ satisfies
\begin{equation}\label{learn:eq:calibration-bound}
\begin{aligned}
\E[R_P(\widehat Q,\widehat g)]
\le{}&\inf_{(Q,g)\in\mathcal C_\rho(s)}R_P(Q,g)
      +\frac3N+\frac{24}{(N\bar\alpha)^2}\\
&+14a\sqrt{\frac{\pi}{2N}}
  +\frac{15}{2}a
   \min\left\{2,\frac{20d}{N\bar\alpha}\right\}.
\end{aligned}
\end{equation}
The outer expectation averages over the calibration records
and the independent noise in \eqref{learn:eq:calibration-noise}.
\end{lemma}

\begin{proof}
Let $\widehat P$ be the empirical distribution of the calibration
records and $\widetilde P$ the binary-target distribution defined
by the sanitized histogram $\widetilde z$.
For a distribution $\nu$ of $(H,Y)$, write $\nu F=\int F\,d\nu$
and $\nu w=\int w(h)\,\nu(dh,dy)$ when $w$ depends only on $h$.
Write $\E_{\nu,Q}$ for expectation when $(H,Y)\sim\nu$ and
$Z\mid(H,Y)\sim Q(\cdot\mid H)$.

\emph{Errors in the histogram and target mean.}
Define $D_z=\|\widetilde z-\widehat z\|_1$, where $\widehat z$
is the fractional histogram in Section~\ref{learn:sec:algorithm}.
Both arrays are nonnegative and sum to one, so $D_z\le2$. Consider one column $x$ of $\widehat z$. Let $v$ be its noisy
version and $v_+$ its coordinatewise positive part. Let $w$ be
the column obtained by rescaling $v_+$ to have total mass $b$,
placing that mass on representation value $1$ if $v_+=0$.
In either case,
$\|w-v_+\|_1=|b-\|v_+\|_1|$. Since $x$ is nonnegative,
$\|v_+-x\|_1\le\|v-x\|_1$. Hence
\[
 \|w-x\|_1
 \le |b-\|v_+\|_1|+\|v_+-x\|_1
 \le |b-\|x\|_1|+2\|v-x\|_1.
\]
For columns $1$ and $0$, the original masses are $\widehat\mu$
and $1-\widehat\mu$, and the prescribed masses are $\widetilde\mu$
and $1-\widetilde\mu$, respectively. Summing the two bounds gives
\[
 D_z\le2|\widetilde\mu-\widehat\mu|+2\|\xi\|_1,
 \qquad \xi=(\xi_{ib})_{i\in[d],\,b\in\{0,1\}}.
\]
Clipping the noisy mean to $[0,1]$ gives
$|\widetilde\mu-\widehat\mu|\le|\xi_\mu|$.
A centered Laplace variable of scale $\sigma$ has expected absolute
value $\sigma$ and second moment $2\sigma^2$. Thus the noise scales in
\eqref{learn:eq:calibration-noise} give
$\E D_z\le(4+16d)/(N\bar\alpha)$. Since $d\ge1$,
\begin{equation}\label{learn:eq:repair}
 \E D_z\le\min\left\{2,\frac{20d}{N\bar\alpha}\right\},
 \qquad
 \E[(\widetilde\mu-\widehat\mu)^2]\le\frac8{(N\bar\alpha)^2}.
\end{equation}

\emph{Squared loss for centered decoders.}
For each realization of the calibration records and noise,
consider any $(Q,g)\in\mathcal C_\rho(s)$ with $k$ outputs
satisfying $\E_{\widetilde P,Q}[g(Z)]=\widetilde\mu$.
We call such a decoder centered under $\widetilde P$. Define
\[
 \beta_j=g(j)-\widetilde\mu,\qquad
 u(h)=\sum_{j=1}^kQ(j\mid h)\beta_j,\qquad
 v(h)=\sum_{j=1}^kQ(j\mid h)\beta_j^2.
\]
Averaging squared loss over the channel output gives
\begin{equation}\label{learn:eq:centered-loss}
\begin{aligned}
 \sum_{j=1}^k Q(j\mid h)(y-g(j))^2
 &=(y-\widetilde\mu)^2+F_{Q,g}(h,y),\\
 F_{Q,g}(h,y)&=v(h)-2(y-\widetilde\mu)u(h).
\end{aligned}
\end{equation}
The first term is common to all predictors. We bound the change
in the expectation of $F_{Q,g}$ when $P$ is replaced by
$\widetilde P$. Let $t_1<\cdots<t_L$ be all distinct scores in $s([d])$,
including those with zero probability under $\widetilde P$.
For a function $w$ constant on each score group, write $w_\ell$
for its value when $s(h)=t_\ell$ and define
\[
 \operatorname{TV}_{\rm line}(w)
 =\sum_{\ell=1}^{L-1}|w_{\ell+1}-w_\ell|,
 \qquad \osc(w)=\max_h w(h)-\min_h w(h).
\]
We claim that, for every $h\in[d]$,
\begin{equation}\label{learn:eq:variation}
 |u(h)|\le a,\quad 0\le v(h)\le a,\quad
 \operatorname{TV}_{\rm line}(u)\le a,\quad
 \operatorname{TV}_{\rm line}(v)\le\rho^3.
\end{equation}
Centering and the decoder order imply
$\beta_1\le0\le\beta_k$. Since $\beta_k-\beta_1\le\rho$,
we have $|\beta_j|\le\rho$ and $0\le v(h)\le\rho^2=a$.
For $k=1$, centering gives $\beta_1=0$, so $u=v=0$. For $k\ge2$, let $J(h)$ be the interval index selected using
$s(h)$ before randomization. With $c=e^\varepsilon-1$,
randomized response gives, for any real $b_1,\ldots,b_k$,
\begin{equation}\label{learn:eq:ordered-average}
 \sum_{j=1}^k Q(j\mid h)b_j
 =\frac{\sum_{j=1}^k b_j}{k+c}+\frac{c}{k+c}b_{J(h)}.
\end{equation}
Since $J(h)$ is nondecreasing in $s(h)$ and $c/(k+c)\le\rho$,
taking $b_j=\beta_j$ gives
\[
 \osc(u)=\operatorname{TV}_{\rm line}(u)
 \le\rho(\beta_k-\beta_1)\le a.
\]
As $\widetilde P u=0$, this implies $|u(h)|\le a$ for every $h$.
The sequence $\beta_j^2$ first decreases and then increases,
allowing equality. Its total variation is at most
$\beta_1^2+\beta_k^2\le(\beta_k-\beta_1)^2\le\rho^2$.
Taking $b_j=\beta_j^2$ in \eqref{learn:eq:ordered-average}
therefore gives the last bound in \eqref{learn:eq:variation}.

\emph{Uniform bounds for the predictor-dependent term.}
Define
\[
 \begin{aligned}
 D_p&=\sup_{x\in[0,1]}
 \left|(P-\widehat P)\bigl[\ind\{s(H)\le x\}\bigr]\right|,\\
 D_q&=\sup_{x\in[0,1]}
 \left|(P-\widehat P)\bigl[Y\ind\{s(H)\le x\}\bigr]\right|.
 \end{aligned}
\]
For $b=1$ or $b=Y$, write
$S_\ell=(P-\widehat P)[b\ind\{s(H)\le t_\ell\}]$.
Summation by parts gives
\[
 (P-\widehat P)[b\,w(H)]
 =w_L S_L+\sum_{\ell=1}^{L-1}(w_\ell-w_{\ell+1})S_\ell.
\]
For $b=1$, $S_L=0$ and $|S_\ell|\le D_p$.
For $b=Y$, $S_L=\mu-\widehat\mu$ and $|S_\ell|\le D_q$
for all $\ell$, including $\ell=L$. Thus \eqref{learn:eq:variation}
gives
\[
 \begin{aligned}
 |(P-\widehat P)(v+2\widetilde\mu u)|
 &\le(\rho^3+2a)D_p\le3aD_p,\\
 |(P-\widehat P)[Y u(H)]|
 &\le(|u_L|+\operatorname{TV}_{\rm line}(u))D_q\le2aD_q.
 \end{aligned}
\]
Combining these bounds in \eqref{learn:eq:centered-loss} gives
\begin{equation}\label{learn:eq:empirical-process}
 |(P-\widehat P)F_{Q,g}|\le3aD_p+4aD_q=:B_0.
\end{equation}
For fixed $h$, $F_{Q,g}(h,y)$ is affine in $y$, so
\[
 \widehat P F_{Q,g}
 =\sum_{i=1}^d\sum_{b=0}^1\widehat z_{ib}F_{Q,g}(i,b)
\]
even when the observed targets are nonbinary.
By \eqref{learn:eq:variation}, $|F_{Q,g}(i,b)|\le3a$.
Subtracting the corresponding sum with $\widetilde z$ gives
\begin{equation}\label{learn:eq:noise-process}
 |(\widehat P-\widetilde P)F_{Q,g}|\le3aD_z.
\end{equation}
Both bounds hold simultaneously for every candidate centered
under $\widetilde P$, including candidates chosen using the
calibration records and noise.

\emph{Expected errors of the empirical distribution functions.}
The Dvoretzky-Kiefer-Wolfowitz inequality with its sharp
constant \citep{massart1990} gives
$\Pp(D_p>x)\le2e^{-2Nx^2}$ for $x>0$.
Integrating this bound gives $\E D_p\le\sqrt{\pi/(2N)}$. To bound $\E D_q$, index the calibration records by
$\ell=1,\ldots,N$ and denote them collectively by $D_{\rm cal}$.
Let $U_1,\ldots,U_N$ be independent uniform random variables
on $[0,1]$, independent of the records, and define
\[
 W_\ell=
 \begin{cases}
 s(H_\ell),& U_\ell\le Y_\ell,\\
 2,& U_\ell>Y_\ell.
 \end{cases}
\]
The $W_\ell$ are independent and identically distributed.
Let $G_W$ and $\widehat G_W$ be their common distribution
function and empirical distribution function, respectively.
For $x\in[0,1]$,
\[
 \begin{aligned}
 G_W(x)&=P[Y\ind\{s(H)\le x\}],\\
 \E[\widehat G_W(x)\mid D_{\rm cal}]
 &=\widehat P[Y\ind\{s(H)\le x\}].
 \end{aligned}
\]
Conditional Jensen's inequality gives
\[
 D_q\le\E\!\left[
 \sup_{x\in\mathbb R}|\widehat G_W(x)-G_W(x)|
 \,\middle|\,D_{\rm cal}\right].
\]
Taking expectations and applying the same distribution-function
bound to the $W_\ell$ yields
\begin{equation}\label{learn:eq:cdf-mean}
 \E D_p\le\sqrt{\frac{\pi}{2N}},\qquad
 \E D_q\le\sqrt{\frac{\pi}{2N}}.
\end{equation}

\emph{Centering a fixed predictor under the sanitized law.}
Fix a nonrandom predictor $(Q,g)\in\mathcal C_\rho(s)$ with
$k$ outputs. Adding a constant $\lambda$ to all decoder
values preserves their order and span. Since the class permits
real decoder values, the shifted predictor remains admissible.
Moreover,
\[
 R_P(Q,g+\lambda)-R_P(Q,g)
 =2\lambda\bigl(\E_{P,Q}[g(Z)]-\mu\bigr)+\lambda^2.
\]
Choosing $\lambda=\mu-\E_{P,Q}[g(Z)]$ cannot increase the risk.
Thus, when taking the infimum over $\mathcal C_\rho(s)$, we may
restrict attention to predictors with $\E_{P,Q}[g(Z)]=\mu$. For such a predictor, define
\[
 u_0(h)=\sum_{j=1}^kQ(j\mid h)g(j),\qquad
 e=\widetilde\mu-\widetilde P u_0,\qquad
 g_e(j)=g(j)+e.
\]
Then $\E_{\widetilde P,Q}[g_e(Z)]=\widetilde\mu$ and
$R_P(Q,g_e)=R_P(Q,g)+e^2$. To bound the expected increase
in risk, write
\[
 e=(\widehat\mu-\widehat P u_0)
   +(\widetilde\mu-\widehat\mu)
   +(\widehat P-\widetilde P)u_0.
\]
Equation~\eqref{learn:eq:ordered-average} with $b_j=g(j)$
gives $\osc(u_0)\le\rho(g(k)-g(1))\le a$ for $k\ge2$.
For $k=1$, $u_0$ is constant.
The first summand is the sample mean of $N$ independent copies
of $Y-u_0(H)$, which has mean zero and lies in an interval of
length at most $1+a$. Its variance is at most its mean squared
distance from the midpoint of that interval, so
\[
 \E[(\widehat\mu-\widehat P u_0)^2]\le\frac{(1+a)^2}{4N}.
\]
The second summand is bounded in mean square by
\eqref{learn:eq:repair}. For the third, the input marginals of
$\widehat P$ and $\widetilde P$ each sum to one and differ in
$\ell_1$ norm by at most $D_z$, since they are the row sums
of $\widehat z$ and $\widetilde z$. Subtracting the midpoint
of the range of $u_0$ from $u_0$ therefore gives
\[
 |(\widehat P-\widetilde P)u_0|
 \le \tfrac12\osc(u_0)D_z\le aD_z/2.
\]
Using $(x+y+z)^2\le3(x^2+y^2+z^2)$, $D_z^2\le2D_z$,
and $a^2\le a$, we obtain
\begin{equation}\label{learn:eq:centering}
 \E[e^2]\le
 \frac{3(1+a)^2}{4N}+\frac{24}{(N\bar\alpha)^2}
 +\frac32a\,\E D_z.
\end{equation}

\emph{Comparison with the fitted predictor.}
The algorithm uses the conditional-mean decoder under
$\widetilde P$, so
$\E_{\widetilde P,\widehat Q}[\widehat g(Z)]=\widetilde\mu$
by the law of total expectation.
Write $\widehat F=F_{\widehat Q,\widehat g}$ and $F_e=F_{Q,g_e}$.
By Lemma~\ref{learn:lem:ordered},
\[
 R_{\widetilde P}(\widehat Q,\widehat g)
 \le R_{\widetilde P}(Q,g_e).
\]
The common term in \eqref{learn:eq:centered-loss} cancels,
so $\widetilde P\widehat F\le\widetilde P F_e$.
Since both decoders are centered under $\widetilde P$,
\eqref{learn:eq:empirical-process} and
\eqref{learn:eq:noise-process} give
\[
 P\widehat F
 \le\widetilde P\widehat F+B_0+3aD_z
 \le\widetilde P F_e+B_0+3aD_z
 \le P F_e+2B_0+6aD_z.
\]
Adding $P[(Y-\widetilde\mu)^2]$ to both sides yields
\[
 R_P(\widehat Q,\widehat g)
 \le R_P(Q,g_e)+2B_0+6aD_z
 =R_P(Q,g)+e^2+2B_0+6aD_z.
\]
By \eqref{learn:eq:cdf-mean},
$2\E B_0\le14a\sqrt{\pi/(2N)}$. Taking expectations and using
\eqref{learn:eq:centering} and $(1+a)^2\le4$ gives
\[
\E[R_P(\widehat Q,\widehat g)]
\le R_P(Q,g)+\frac3N+\frac{24}{(N\bar\alpha)^2}
+14a\sqrt{\frac{\pi}{2N}}+\frac{15}{2}a\,\E D_z.
\]
Applying \eqref{learn:eq:repair} and taking the infimum over
the fixed predictors in $\mathcal C_\rho(s)$ proves
\eqref{learn:eq:calibration-bound}.
\end{proof}

\begin{proof}[Upper bound in Theorem~\ref{learn:thm:minimax}]
We prove the upper bound for every $d\ge1$, $n\ge1$, and
finite $\alpha,\varepsilon\ge0$. Fix $P\in\mathcal P_d$.
The constant prediction $1/2$ has risk at most $1/4$ since
$Y\in[0,1]$, so its excess risk is also at most $1/4$.
If $n=1$ or $n\kappa<1$, including $\alpha=0$, the learner
returns this prediction. In these cases $1/n=1$ or
$B(n\kappa)=1$, so $S_{n,d}(\alpha,\varepsilon)\ge1$. Suppose $n\ge2$ and $n\kappa\ge1$. Let $\widetilde s$ be the
private pilot score map in \eqref{learn:eq:pilot} and choose
$g^\star=(g_1^\star,\ldots,g_k^\star)$ as in
Lemma~\ref{learn:lem:routing}.
We first verify that
$(Q_{g^\star,\widetilde s},g^\star)\in\mathcal C_\rho(\widetilde s)$.
For $k=1$, including $\varepsilon=0$, this holds directly.
For $k\ge2$, the decoder values are strictly increasing and
Lemma~\ref{approx:lem:contraction} bounds their span by $\rho$.
The nearest-index rule assigns a midpoint tie to the smaller
index, whereas each internal interval boundary belongs to the
interval on its right. Since $\widetilde s([d])$ is finite
and each midpoint $b_j$ lies in $(0,1)$, choose $\eta>0$ so
that $b_j+\eta<1$ and $(b_j,b_j+\eta]$ contains no attained
score for any $j<k$. With boundaries $b_j+\eta$, a score
$\widetilde s(h)$ lies to the left of boundary $j$ exactly
when $\widetilde s(h)\le b_j$. Thus the two rules select the
same index for every $h\in[d]$. Let $\Lambda$ denote the sum of the four terms following the
infimum in \eqref{learn:eq:calibration-bound}. Conditional on
$\widetilde s$, the calibration records remain independent draws
from $P$ and the calibration noise is independent of these records.
Applying Lemma~\ref{learn:lem:calibration} with $s=\widetilde s$
gives
\[
 \E[R_P(\widehat Q,\widehat g)\mid\widetilde s]
 \le\inf_{(Q,g)\in\mathcal C_\rho(\widetilde s)}R_P(Q,g)
      +\Lambda
 \le R_P(Q_{g^\star,\widetilde s},g^\star)+\Lambda.
\]
Averaging over the pilot, subtracting $V_\varepsilon(P;H)$,
and applying \eqref{learn:eq:routing} gives
\[
 \E[R_P(\widehat Q,\widehat g)]-V_\varepsilon(P;H)
 \le\min\{2a\sqrt v,16(av)^{2/3}\}+4au+\Lambda,
\]
where $v$ and $u$ are the two expectations in
\eqref{learn:eq:pilot-moments}. Since $n_1+1\ge n/2$, \eqref{learn:eq:pilot-moments} gives
\[
 \begin{aligned}
 \min\{2a\sqrt v,16(av)^{2/3}\}
 &\le\min\left\{a,\sqrt2\,a\sqrt{d/n},
            16\,2^{-2/3}(ad/n)^{2/3}\right\}
 \le11\Gamma_a(d/n),\\
 4au&\le32a\min\{1,d/(n\bar\alpha)\}.
 \end{aligned}
\]
The comparison with \eqref{approx:eq:gamma} uses
$16\,2^{-2/3}\le11$. Since $N\ge n/2$ and $14\sqrt\pi\le25$,
\eqref{learn:eq:calibration-bound} gives
\[
 \Lambda\le
 \frac6n+\frac{96}{(n\bar\alpha)^2}+\frac{25a}{\sqrt n}
 +300a\min\{1,d/(n\bar\alpha)\}.
\]
Since $\bar\alpha=\min\{1,\alpha\}\ge\kappa$, we have
$n\bar\alpha\ge t=n\kappa\ge1$. Combining the bounds and
using \eqref{learn:eq:scales} gives
\[
 \E[R_P(\widehat Q,\widehat g)]-V_\varepsilon(P;H)
 \le\frac6n+\frac{25a}{\sqrt n}+11\Gamma_a(d/n)
 +96B(t)+332L_d(t,a)
 \le512S_{n,d}(\alpha,\varepsilon).
\]
The last inequality follows from \eqref{learn:eq:rate}. Proposition~\ref{learn:prop:algorithm} establishes both privacy
guarantees for the learner. The constant predictor also satisfies
both requirements. Choosing the predictor with the smaller of
the two public bounds $512S_{n,d}(\alpha,\varepsilon)$ and $1/4$
uses no training data. Since the bounds hold uniformly over
$\mathcal P_d$, the definition \eqref{eq:minimax} gives the upper
bound in \eqref{learn:eq:minimax}.
\end{proof}
\subsection{Lower Bounds Against Unrestricted Query Channels}
\label{learn:app:lower}

We prove the lower bound in Theorem~\ref{learn:thm:minimax}
for learners that may choose any channel in
$\mathcal Q_\varepsilon([d])$ and any measurable decoder with
values in $[0,1]$. In the proof of Lemma~\ref{learn:lem:paired},
we use the following bound to compare the supremum of the
explained variance under the posterior predictive distribution
with that under a reference distribution having the same input
marginal.

\begin{lemma}[Stability of the explained variance]
\label{learn:lem:moment-stability}
Fix an integer $d\ge1$ and a finite $\varepsilon\ge0$.
Call a pair of vectors $(p,q)\in\mathbb R^d\times\mathbb R^d$
admissible if
\[
 \sum_{i=1}^d p_i=1,\qquad 0\le q_i\le p_i
 \quad\text{for every }i\in[d].
\]
Let $P\in\mathcal P_d$ have moments
$p_i=\Pp(H=i)$ and $q_i=\E[Y\ind\{H=i\}]$.
For $Q\in\mathcal Q_\varepsilon([d])$, generate
$Z\mid(H,Y)\sim Q(\cdot\mid H)$. The variance explained by $Z$,
\[
 \Phi_Q(p,q)=\Var(\E[Y\mid Z]),
\]
depends on $P$ only through $(p,q)$. Define
\[
 \Phi(p,q)=\sup_{Q\in\mathcal Q_\varepsilon([d])}\Phi_Q(p,q).
\]
For any two admissible pairs $(p,q)$ and $(p',q')$ and every
$Q\in\mathcal Q_\varepsilon([d])$ with a standard Borel output
space,
\begin{equation}\label{learn:eq:moment-stability}
 |\Phi_Q(p,q)-\Phi_Q(p',q')|
 \le a\bigl(\|p-p'\|_1+2\|q-q'\|_1\bigr).
\end{equation}
The same bound holds with $\Phi$ in place of $\Phi_Q$.
Moreover,
\[
 V_\varepsilon(P;H)=\Var_P(Y)-\Phi(p,q).
\]
\end{lemma}

\begin{proof}
Every admissible pair is realized by a distribution with
$\Pp(H=i,Y=1)=q_i$ and $\Pp(H=i,Y=0)=p_i-q_i$.
Fix $Q\in\mathcal Q_\varepsilon([d])$ and write
$Q_i=Q(\cdot\mid i)$.
For any $P$ with moments $(p,q)$, define the measures
\[
 \nu=\sum_{i=1}^d p_iQ_i,\qquad
 \lambda=\sum_{i=1}^d q_iQ_i.
\]
For every measurable output set $B$, conditioning on $(H,Y)$
gives
\[
 \nu(B)=\Pp(Z\in B),\qquad
 \lambda(B)=\E[Y\ind\{Z\in B\}].
\]
Thus $g=g_{P,Q}$ is determined $\nu$-almost everywhere by
$d\lambda=g\,d\nu$. With $\mu=\sum_iq_i$, we obtain
\[
 \Phi_Q(p,q)=\int g^2\,d\nu-\mu^2,
\]
which depends only on $(p,q)$ and $Q$. For a finite output
space, this identity becomes
\[
 \Phi_Q(p,q)
 =\sum_{z:\,\nu(\{z\})>0}
   \frac{\bigl(\sum_iq_iQ(z\mid i)\bigr)^2}
        {\sum_ip_iQ(z\mid i)}
   -\mu^2.
\]
For fixed $Q$, the conditional mean minimizes squared prediction
error, and the law of total variance gives
$R_P(Q,g)=\Var_P(Y)-\Phi_Q(p,q)$.
Taking the infimum over $Q$ in \eqref{eq:oracle} proves the
identity for $V_\varepsilon(P;H)$.

At $\varepsilon=0$, all $Q_i$ coincide, so $g(Z)=\mu$ almost
surely and $\Phi_Q(p,q)=\Phi(p,q)=0$ for every admissible pair.
Assume henceforth that $\varepsilon>0$.

\emph{Comparison for a fixed channel.}
Use primes for the measures, decoder, and target mean associated
with $(p',q')$ and the same channel $Q$. For a bounded measurable
function $w$ on the output space, write $(Qw)_i=\int w\,dQ_i$.
Since $d\lambda=g\,d\nu$ and $d\lambda'=g'\,d\nu'$,
\[
 \int g^2\,d\nu-\int (g')^2\,d\nu'
 =\int(g+g')\,d(\lambda-\lambda')
  -\int gg'\,d(\nu-\nu').
\]
Subtracting $\mu^2-(\mu')^2=(\mu+\mu')\sum_i(q_i-q_i')$ gives
\begin{equation}\label{learn:eq:moment-difference}
\begin{aligned}
\Phi_Q(p,q)-\Phi_Q(p',q')
&=\sum_i(q_i-q_i')
  \bigl[(Qg)_i-\mu+(Qg')_i-\mu'\bigr]\\
&\quad-\sum_i(p_i-p_i')\bigl(Q(gg')\bigr)_i.
\end{aligned}
\end{equation}

\emph{Bounds on the two sums.}
By \eqref{eq:query-privacy}, the measures $Q_i$ have the same
null sets. Both $\nu$ and $\nu'$ therefore have these null sets,
even if some input probabilities vanish.
By Lemma~\ref{approx:lem:contraction}, each conditional-mean
prediction lies almost surely in an interval of length at most
$\rho$. We may therefore choose versions of $g$ and $g'$ in
$[0,1]$ with $\osc(g),\osc(g')\le\rho$, where
$\osc(w)=\sup w-\inf w$, without changing any integral in
\eqref{learn:eq:moment-difference}. For any $i,j\in[d]$ and measurable $B$, put $x=Q_i(B)$,
$y=Q_j(B)$, and $r=e^\varepsilon$. Applying
\eqref{eq:query-privacy} to $B$ and its complement gives
$x\le ry$ and $1-y\le r(1-x)$. Adding yields
$(r+1)(x-y)\le r-1$. Interchanging $i$ and $j$ gives
$\TV(Q_i,Q_j)=\sup_B|Q_i(B)-Q_j(B)|\le\rho$.
For nonconstant $w$, applying the total variation bound to
$(w-\inf w)/\osc(w)\in[0,1]$ gives
\[
 |(Qw)_i-(Qw)_j|
 \le\osc(w)\TV(Q_i,Q_j)\le\rho\,\osc(w).
\]
The inequality also holds for constant $w$.
Since $\mu=\sum_i p_i(Qg)_i$ lies between the smallest and
largest entries of $Qg$, we have
\[
 |(Qg)_i-\mu|\le\rho\,\osc(g)\le a,\qquad
 |(Qg')_i-\mu'|\le\rho\,\osc(g')\le a.
\]
Thus the first sum in \eqref{learn:eq:moment-difference} has
absolute value at most $2a\|q-q'\|_1$. Since $g,g'$ take values in $[0,1]$,
$\osc(gg')\le\osc(g)+\osc(g')\le2\rho$.
The entries of $Q(gg')$ therefore lie in an interval of length
at most $2a$. Subtracting its midpoint from each entry leaves
the second sum unchanged because $\sum_i(p_i-p_i')=0$.
Its absolute value is consequently at most $a\|p-p'\|_1$.
Combining the two bounds proves \eqref{learn:eq:moment-stability}.
Finally,
\[
 |\Phi(p,q)-\Phi(p',q')|
 \le\sup_{Q\in\mathcal Q_\varepsilon([d])}
      |\Phi_Q(p,q)-\Phi_Q(p',q')|,
\]
so the same bound holds for $\Phi$.
\end{proof}
\subsubsection{Lower Bounds for Mean Estimation and Partition Selection}

Write $\KL$ for Kullback-Leibler divergence and
$\operatorname{Ber}(p)$ for the Bernoulli distribution with
mean $p$. For $0\le h\le1/4$,
\begin{equation}\label{learn:eq:bernoulli-kl}
 \KL\bigl(\operatorname{Ber}(1/2+h),\operatorname{Ber}(1/2-h)\bigr)
 =2h\log\frac{1+2h}{1-2h}\le16h^2.
\end{equation}
The equality follows from the definition of $\KL$. For the
inequality, use
\[
 \log\frac{1+2h}{1-2h}
 =2\int_0^{2h}\frac{dx}{1-x^2}
 \le\frac{4h}{1-4h^2}\le8h.
\]

\begin{lemma}[Sampling lower bounds]
\label{learn:lem:ordinary}
Fix integers $n,d\ge1$ and a finite $\alpha\ge0$.
\begin{enumerate}
\item[(i)] For every finite $\varepsilon\ge0$,
\[
 \mathfrak R_{n,d}(\alpha,\varepsilon)\ge\frac1{128n}.
\]
\item[(ii)] If $d\ge3$ and $0\le\varepsilon\le\log4$, then
\[
 \mathfrak R_{n,d}(\alpha,\varepsilon)\ge\frac{a}{108\sqrt n}.
\]
\end{enumerate}
Both lower bounds hold for Bernoulli targets even if the learner
knows the input marginal and has no training privacy constraint.
\end{lemma}

\begin{proof}
Fix any randomized learner $\mathcal A$ whose released channels
satisfy \eqref{eq:query-privacy}. In each part we construct two
distributions $P_+$ and $P_-$ on $[d]\times\{0,1\}$ with the
same input marginal.
For a fixed admissible predictor $(Q,g)$, define
\[
 L_\pm(Q,g)=R_{P_\pm}(Q,g)-V_\varepsilon(P_\pm;H).
\]
Suppose $L_+(Q,g)+L_-(Q,g)\ge2b$ for every such predictor,
where $b\ge0$. For each training sample $D$, write
$p_\pm(D)=P_\pm^n(\{D\})$. The learner uses the same
distribution of released predictors for a given $D$ under
either law, even when supplied with the common input marginal.
Since $L_+,L_-\ge0$,
\[
 p_+(D)L_+(Q,g)+p_-(D)L_-(Q,g)
 \ge2b\min\{p_+(D),p_-(D)\}.
\]
Apply this inequality to the predictor released by $\mathcal A(D)$.
Averaging over the learner's randomness for each $D$ and summing
over the possible samples gives, by \eqref{eq:excess},
\begin{equation}\label{learn:eq:sample-overlap}
 \begin{aligned}
 \frac{\mathcal E_n(\mathcal A,P_+)+\mathcal E_n(\mathcal A,P_-)}2
 &\ge b\sum_D\min\{p_+(D),p_-(D)\}\\
 &=b\bigl(1-\TV(P_+^n,P_-^n)\bigr).
 \end{aligned}
\end{equation}
The equality follows from $2\min\{x,y\}=x+y-|x-y|$.
The worst-case expected excess risk is at least this average.
In both parts, set $h=1/(4\sqrt n)$.

\emph{(i) Mean estimation.}
Under $P_\pm$, let $H$ be uniform on $[d]$ and independent of
$Y\sim\operatorname{Ber}(1/2\pm h)$. For any fixed $(Q,g)$,
$Y$ is independent of $Z$, and $Z$ has the same distribution
under both laws. The constant prediction $1/2\pm h$ is optimal
under $P_\pm$, so
\[
 \begin{aligned}
 L_\pm(Q,g)&=\E[(g(Z)-(1/2\pm h))^2],\\
 L_+(Q,g)+L_-(Q,g)&=2\E[(g(Z)-1/2)^2]+2h^2\ge2h^2.
 \end{aligned}
\]
By additivity of $\KL$ for independent records and
\eqref{learn:eq:bernoulli-kl},
$\KL(P_+^n,P_-^n)\le16nh^2=1$. Pinsker's inequality gives
$\TV(P_+^n,P_-^n)\le1/\sqrt2$. Applying
\eqref{learn:eq:sample-overlap} with $b=h^2$ gives the lower
bound
\[
 h^2(1-1/\sqrt2)\ge\frac1{128n}.
\]

\emph{(ii) Partition selection.}
At $\varepsilon=0$, the bound follows from $a=0$ and
nonnegativity of excess risk. Suppose $0<\varepsilon\le\log4$.
For $|x|\le1/4$, let $P_x$ assign probability $1/3$ to each
of $H=1,2,3$ and zero to all other representation values.
Conditional on $H=i$, the target is Bernoulli with mean $m_i$,
where
\[
 (m_1,m_2,m_3)=(1/4,\,1/2+x,\,3/4).
\]
Take $P_+=P_h$ and $P_-=P_{-h}$. Write $r=e^\varepsilon$
and $D_r=(r+2)(2r+1)$.

We first compute $V_\varepsilon(P_0;H)$. By parts~(i)-(iii)
of Lemma~\ref{rep:lem:finite}, there exists an optimal predictor
that selects the index of the prediction value nearest to $M$,
applies randomized response to that index, and uses the
conditional-mean decoder. The selected index is nondecreasing
in $M$, and each index is selected with positive probability
before randomization. Thus it suffices to consider the one-group
partition, the two binary partitions
\[
 \mathcal B_L=(\{1\},\{2,3\}),\qquad
 \mathcal B_R=(\{1,2\},\{3\}),
\]
and the partition into three singletons. Each partition gives
a feasible channel by the privacy calculation following
\eqref{rep:eq:rr}. For $d>3$, assign every remaining input to
the group containing $1$. This preserves privacy on $[d]$ and
leaves the risk unchanged. Under $P_0$, the target has mean $1/2$ and variance $1/4$.
The centered first moments
$\E[(Y-1/2)\ind\{H=i\}]$ for $i=1,2,3$ are
$-1/12,0,1/12$, respectively. The one-group partition explains
zero variance. Let $\Phi_2$ and $\Phi_3$ denote the variances
explained by either binary partition and by the partition into
three singletons, respectively. Summing the moments within each
group and applying \eqref{rep:eq:explained_variance} gives
\[
 \Phi_2=\frac{(r-1)^2}{16D_r},\qquad
 \Phi_3=\frac{(r-1)^2}{24(r+2)^2}.
\]
Since $\Phi_3/\Phi_2=(4r+2)/(3r+6)\le1$ for $r\le4$,
both binary partitions are optimal under $P_0$. The partition
into three singletons is also optimal at $r=4$. Thus
\begin{equation}\label{learn:eq:selection-oracle}
 v_0:=V_\varepsilon(P_0;H)
 =\frac14-\frac{(r-1)^2}{16D_r}.
\end{equation}

Let $Q_L$ and $Q_R$ be the channels for $\mathcal B_L$ and
$\mathcal B_R$, with groups indexed in the displayed order.
The conditional-mean formula preceding
\eqref{rep:eq:explained_variance} gives their decoders under $P_0$,
\[
 \begin{aligned}
 g_L^\star
 &=\left(\frac12-\frac{r-1}{4(r+2)},\,
          \frac12+\frac{r-1}{4(2r+1)}\right),\\
 g_R^\star&=(1-g_L^\star(2),\,1-g_L^\star(1)).
 \end{aligned}
\]
Keep both channels and decoders fixed as $x$ varies.
Only the conditional distribution of $Y$ given $H=2$ varies
with $x$. Since $Y^2=Y$, expanding \eqref{eq:risk} gives,
for every fixed predictor $(Q,g)$,
\begin{equation}\label{learn:eq:selection-risk}
 R_{P_x}(Q,g)-R_{P_0}(Q,g)
 =\frac{x}{3}\left(1-2\int g(z)\,Q(dz\mid2)\right).
\end{equation}
For $H=2$, the mean prediction of $(Q_L,g_L^\star)$ is
\[
 \frac{g_L^\star(1)+r g_L^\star(2)}{r+1}
 =\frac12+\frac{(r-1)^2}{4D_r}.
\]
The mean prediction of $(Q_R,g_R^\star)$ at the same input is
one minus this value. Since both predictors attain
\eqref{learn:eq:selection-oracle} at $x=0$,
\eqref{learn:eq:selection-risk} gives
\[
 R_{P_x}(Q_L,g_L^\star)=v_0-c_rx,\qquad
 R_{P_x}(Q_R,g_R^\star)=v_0+c_rx,
\]
where
\[
 c_r=\frac{(r-1)^2}{6D_r}\ge\frac{2a}{27}.
\]
The inequality follows from $a=(r-1)^2/(r+1)^2$ and
$27(r+1)^2-12D_r=3(r-1)^2\ge0$. Using $(Q_L,g_L^\star)$ at $x=h$ and $(Q_R,g_R^\star)$ at
$x=-h$ gives $V_\varepsilon(P_\pm;H)\le v_0-c_rh$.
For every fixed admissible predictor, \eqref{learn:eq:selection-risk}
also gives
\[
 R_{P_+}(Q,g)+R_{P_-}(Q,g)=2R_{P_0}(Q,g)\ge2v_0.
\]
Subtracting the two minimum private prediction errors yields
$L_+(Q,g)+L_-(Q,g)\ge2c_rh$. Since $P_+$ and $P_-$ differ only at $H=2$, the divergence for
one record is $1/3$ times the Bernoulli divergence in
\eqref{learn:eq:bernoulli-kl}. By additivity and Pinsker's
inequality,
\[
 \KL(P_+^n,P_-^n)\le\frac{16nh^2}{3}=\frac13,\qquad
 \TV(P_+^n,P_-^n)\le\frac1{\sqrt6}<\frac12.
\]
Applying \eqref{learn:eq:sample-overlap} with $b=c_rh$ gives
the lower bound
\[
 c_rh(1-1/\sqrt6)\ge\frac{c_r}{8\sqrt n}
 \ge\frac{a}{108\sqrt n}.
\]
Both bounds hold for every learner satisfying the query privacy
constraint. Taking the infimum over the learners in
\eqref{eq:minimax} proves the two claims.
\end{proof}
\subsubsection{Lower Bounds Using Pairs of Representation Values}

We use the same family of distributions to prove the lower
bounds involving $\Gamma_a(d/n)$ and $L_d(t,a)$. Within each
pair of representation values, an unknown sign determines
which member has the larger conditional target mean. Fix integers $n\ge1$ and $d\ge4$ and let
$0\le\varepsilon\le\log4$. Put $d_0=\lfloor(d-2)/2\rfloor$.
Since $d_0\ge1$ and $d\le2d_0+3$, we have $d_0\ge d/5$.
Choose $w$ and $h$ satisfying
\begin{equation}\label{learn:eq:paired-conditions}
 0<w,h\le1/4,\qquad h\ge aw.
\end{equation}
Label $2+2d_0$ elements of $[d]$ by $L$, $R$, and
$(i,\sigma)$ for $i=1,\ldots,d_0$ and $\sigma\in\{-1,1\}$.
For $\omega\in\{-1,1\}^{d_0}$, let $P_\omega$ be the joint
distribution of $(H,Y)$ with $Y\in\{0,1\}$ and
\[
\begin{array}{c|ccc}
 j & L & R & (i,\sigma)\\
 \hline
 P_\omega(H=j) & (1-w)/2 & (1-w)/2 & w/(2d_0)\\
 P_\omega(Y=1\mid H=j) & 1/4 & 3/4 & 1/2+\sigma h\omega_i
\end{array}.
\]
Any remaining representation value has probability zero.
The input marginal $p$ is common to all
$P_\omega$ and may be supplied to the learner. Within each pair,
the two conditional means average to $1/2$. Thus under every
$P_\omega$, the target has mean $1/2$ and variance $1/4$.

\begin{lemma}[Excess risk under uncertainty about the signs]
\label{learn:lem:paired}
Let $\Omega$ be uniform on $\{-1,1\}^{d_0}$. Given
$\Omega=\omega$, draw $D\sim P_\omega^n$. Let $W$ be a
statistic of $D$ and the learner's independent randomness.
Define $u_i(W)=\E[\Omega_i\mid W]$
and suppose that
\[
 \E[|u_i(W)|]\le\frac1{16},\qquad i=1,\ldots,d_0.
\]
Let the learner choose $\Theta$ using only $W$, possibly with
additional independent randomness, so that $\Theta$ and $\Omega$
are conditionally independent given $W$. Suppose every realized
predictor has a channel $Q_\Theta\in\mathcal Q_\varepsilon([d])$
and a measurable decoder $g_\Theta$ with values in $[0,1]$.
Then
\[
 \E\!\left[R_{P_\Omega}(Q_\Theta,g_\Theta)
             -V_\varepsilon(P_\Omega;H)\right]\ge\frac{awh}{6}.
\]
The expectation averages over the sign vector, the training
sample, and the learner's randomness.
\end{lemma}

\begin{proof}
At $\varepsilon=0$, the bound follows from $a=0$ and
nonnegativity of excess risk. Suppose $0<\varepsilon\le\log4$.

\emph{Reference distribution and comparison predictors.}
Let $P_{\rm ref}$ be obtained from $P_\omega$ by setting
the conditional target mean at every $(i,\sigma)$ to $1/2$.
Write
$q^{\rm ref}_j=P_{\rm ref}(H=j,Y=1)$.
Under $P_{\rm ref}$, $M$ takes the values
$1/4,1/2,3/4$ with probabilities $(1-w)/2,w,(1-w)/2$,
respectively. This is the distribution of $M_T$ for the family
\eqref{approx:eq:lower_family} in Appendix~\ref{approx:app:lower}.
Since $Y$ is Bernoulli with mean $1/2$ in both cases,
\eqref{rep:eq:risk_expansion} gives identical risks for each
fixed codebook. By \eqref{rep:eq:finite_oracle}, the minimum
private prediction errors also agree. Thus the comparison of
partitions following \eqref{approx:eq:coarse_oracle_gain} gives
\begin{equation}\label{learn:eq:central-gain}
 \Phi_0:=\Phi(p,q^{\rm ref})
 =\frac{a(1-w)^2}{16(1-aw^2)}.
\end{equation}

For each fixed $\omega$, group $L$ with the paired values
having conditional mean $1/2-h$ and $R$ with those having
conditional mean $1/2+h$. Assign any remaining value to the
first group. Each group contains one member of every pair
and has probability $1/2$. Thus the group index and $Y$ have
the same joint distribution as for the binary partition
$\{1,2\}\mid\{3,4\}$ in Appendix~\ref{approx:app:lower}.
Apply binary randomized response to the group index and use
the conditional-mean decoder. The risk of this feasible
predictor bounds the minimum private prediction error from above,
\[
 V_\varepsilon(P_\omega;H)\le\frac14-\Phi_{\rm bin},
 \qquad
 \Phi_{\rm bin}=a\left(\frac{1-w}{4}+wh\right)^2.
\]
By the calculation of $\Phi_{\rm bin}-\Phi_0$ in
\eqref{approx:eq:lower_gap}, the conditions in
\eqref{learn:eq:paired-conditions} imply
\begin{equation}\label{learn:eq:paired-gain}
 \Phi_{\rm bin}-\Phi_0\ge\frac{37}{120}awh.
\end{equation}

\emph{Prediction given $W$.}
Given $\Omega=\omega$, draw a test pair from $P_\omega$
independently of the training sample and learner's randomness.
Its conditional distribution given $W$ is
\[
 \overline P_W=\sum_\omega\Pp(\Omega=\omega\mid W)P_\omega.
\]
This posterior predictive distribution has the common input
marginal $p$. Its conditional target mean at $(i,\sigma)$ is
$1/2+\sigma h u_i(W)$. Write $q_j(W)=\overline P_W(H=j,Y=1)$.
Only the entries for paired values can differ from $q^{\rm ref}$,
and
\[
 q_{(i,\sigma)}(W)-q^{\rm ref}_{(i,\sigma)}
 =\frac{w}{2d_0}\sigma h u_i(W).
\]
Thus $\|q(W)-q^{\rm ref}\|_1=(wh/d_0)\sum_i|u_i(W)|$.
By Lemma~\ref{learn:lem:moment-stability},
\[
 \Phi_{\rm post}(W):=\Phi(p,q(W))
 \le\Phi_0+\frac{2awh}{d_0}\sum_{i=1}^{d_0}|u_i(W)|.
\]
Taking expectations and using $\E[|u_i(W)|]\le1/16$ gives
$\E[\Phi_{\rm post}(W)]\le\Phi_0+awh/8$. Conditional independence gives
$\Pp(\Omega=\omega\mid W,\Theta)=\Pp(\Omega=\omega\mid W)$
almost surely.
Since the risk in \eqref{eq:risk} is linear in the test
distribution for a fixed predictor,
\[
 \E[R_{P_\Omega}(Q_\Theta,g_\Theta)\mid W,\Theta]
 =R_{\overline P_W}(Q_\Theta,g_\Theta)
 \ge V_\varepsilon(\overline P_W;H)
 =\frac14-\Phi_{\rm post}(W).
\]
The inequality uses feasibility of the realized predictor.
The last equality follows from Lemma~\ref{learn:lem:moment-stability}
since $Y$ is Bernoulli with mean $1/2$ under $\overline P_W$.
Taking expectations and using
$V_\varepsilon(P_\omega;H)\le1/4-\Phi_{\rm bin}$ for every
$\omega$ and \eqref{learn:eq:paired-gain} gives
\[
 \E\!\left[R_{P_\Omega}(Q_\Theta,g_\Theta)
          -V_\varepsilon(P_\Omega;H)\right]
 \ge\Phi_{\rm bin}-\E[\Phi_{\rm post}(W)]
 \ge\left(\frac{37}{120}-\frac18\right)awh
 \ge\frac{awh}{6}.
\]
\end{proof}
To bound $\E[|u_i(W)|]$, we use the following identity.
Let $S$ be uniform on $\{-1,1\}$ and let $\mathsf P_+$ and
$\mathsf P_-$ be the conditional distributions of $W$ given
$S=1$ and $S=-1$, respectively. Then
\begin{equation}\label{learn:eq:posterior-tv}
 \E[|\E[S\mid W]|]=\TV(\mathsf P_+,\mathsf P_-).
\end{equation}
Indeed, let $\nu=\mathsf P_++\mathsf P_-$ and
$f_\pm=d\mathsf P_\pm/d\nu$. Then $W$ has distribution
$\nu/2$, and Bayes' rule gives
$\E[S\mid W]=f_+(W)-f_-(W)$ almost surely. Hence
$\E[|\E[S\mid W]|]=\frac12\int|f_+-f_-|\,d\nu$,
which equals the total variation distance.

\begin{lemma}[Sampling lower bound for $d$ representation values]
\label{learn:lem:public-complexity}
For integers $n\ge1$ and $d\ge4$, finite $\alpha\ge0$, and
$0\le\varepsilon\le\log4$,
\[
 \mathfrak R_{n,d}(\alpha,\varepsilon)
 \ge\frac{\Gamma_a(d/n)}{5120}.
\]
The bound holds for Bernoulli targets even if the learner knows
the input marginal and has no training privacy constraint.
\end{lemma}

\begin{proof}
For $a=0$, $\Gamma_a(d/n)=0$ and the bound follows from
nonnegativity of excess risk. Suppose $a>0$ and put $x=d_0/n$.
Taking $v=x/2048$ in \eqref{approx:eq:lower_parameters} gives
\[
 w=\min\left\{\frac14,\left(\frac{x}{2048a^2}\right)^{1/3}\right\},
 \qquad h=\min\left\{\frac14,\sqrt{\frac{x}{2048w}}\right\}.
\]
The case analysis following \eqref{approx:eq:lower_parameters}
gives \eqref{learn:eq:paired-conditions} and
$wh^2\le x/2048$, so $nwh^2/d_0\le1/2048$.

\emph{Information about each sign in the training sample.}
Take $W=D$. Conditional on $\Omega_i=\pm1$, the distribution
of $D$ is
\[
 \mathsf P_{i,\pm}
 =2^{-(d_0-1)}\sum_{\omega:\,\omega_i=\pm1}P_\omega^n,
\]
since the same sign vector determines the distribution of
all $n$ records. For each $\omega$ with $\omega_i=1$, let
$\omega^{(i)}$ be the vector obtained by changing only sign $i$.
The distributions $P_\omega$ and $P_{\omega^{(i)}}$ differ
only at the two members of pair $i$, of total probability
$w/d_0$. At these values the two Bernoulli means are
interchanged. The two directions of the Bernoulli divergence
in \eqref{learn:eq:bernoulli-kl} agree by symmetry. Thus
additivity over independent records gives
\[
 \KL(P_\omega^n,P_{\omega^{(i)}}^n)
 \le\frac{16nwh^2}{d_0}\le\frac1{128}.
\]
Pairing each $\omega$ with $\omega^{(i)}$ in the two mixtures
and using joint convexity of $\KL$ gives
$\KL(\mathsf P_{i,+},\mathsf P_{i,-})\le1/128$.
By \eqref{learn:eq:posterior-tv} with $S=\Omega_i$ and
Pinsker's inequality,
\[
 \E[|u_i(D)|]=\TV(\mathsf P_{i,+},\mathsf P_{i,-})
 \le\sqrt{\tfrac12\KL(\mathsf P_{i,+},\mathsf P_{i,-})}
 \le\frac1{16}.
\]

\emph{From average to worst-case excess risk.}
For any randomized learner $\mathcal A$ satisfying the query
privacy constraint, Lemma~\ref{learn:lem:paired} with $W=D$
and $\Theta=\mathcal A(D)$ gives
\[
 \sup_{P\in\mathcal P_d}\mathcal E_n(\mathcal A,P)
 \ge 2^{-d_0}\sum_\omega\mathcal E_n(\mathcal A,P_\omega)
 \ge\frac{awh}{6}.
\]
Substituting $v=x/2048$ in the three cases following
\eqref{approx:eq:lower_parameters} gives
\[
 awh=
 \begin{cases}
  2048^{-2/3}(ax)^{2/3},&0<x\le32a^2,\\
  a\sqrt{x}/(64\sqrt2),&32a^2<x\le32,\\
  a/16,&x>32.
 \end{cases}
\]
Since $6\max\{2048^{2/3},64\sqrt2,16\}\le1024$,
the definition \eqref{approx:eq:gamma} gives
$awh/6\ge\Gamma_a(x)/1024$ in every case.
For $0\le\lambda\le1$, each term in the minimum defining
$\Gamma_a(\lambda v)$ is at least $\lambda$ times the
corresponding term for $\Gamma_a(v)$. Taking $\lambda=d_0/d$
and $v=d/n$ gives
\[
 \Gamma_a(d_0/n)\ge\frac{d_0}{d}\Gamma_a(d/n)
 \ge\frac15\Gamma_a(d/n).
\]
Taking the infimum over learners in \eqref{eq:minimax} proves
the claim.
\end{proof}
For $d\ge4$ and $0\le\varepsilon\le\log4$, multiply the two
bounds in Lemma~\ref{learn:lem:ordinary} by $128$ and $108$,
respectively, and the bound in
Lemma~\ref{learn:lem:public-complexity} by $5120$.
Adding the three inequalities gives
\[
 \frac1n+\frac a{\sqrt n}+\Gamma_a(d/n)
 \le(128+108+5120)\mathfrak R_{n,d}(\alpha,\varepsilon).
\]
Since $128+108+5120=5356\le8192$, we obtain
\begin{equation}\label{learn:eq:ordinary-lower}
 \mathfrak R_{n,d}(\alpha,\varepsilon)\ge
 \frac{n^{-1}+a n^{-1/2}+\Gamma_a(d/n)}{8192}.
\end{equation}

\subsubsection{Lower Bounds Under Training Privacy}

To derive the lower bounds involving $B(t)$ and $L_d(t,a)$ in
\eqref{learn:eq:rate}, we bound how much the distribution of
the released predictor can change when the distribution of a
training record changes.

\begin{lemma}[Coupling bound for the released predictor]
\label{learn:lem:private-coupling}
Fix an integer $n\ge1$ and a finite $\alpha\ge0$. Let
$\mathcal A$ satisfy pure $\alpha$-central differential privacy
under replacement of one complete training record, as in
\eqref{eq:training-privacy}. Let $P_0$ and $P_1$ be two
distributions of $(H,Y)$. For $j=0,1$, write $P_j^n\mathcal A$
for the distribution of $\mathcal A(D)$ when $D\sim P_j^n$.
Then, with $\kappa=\tanh(\alpha/2)$,
\begin{equation}\label{learn:eq:private-coupling}
 \TV(P_0^n\mathcal A,P_1^n\mathcal A)
 \le\min\{1,n\kappa\TV(P_0,P_1)\}.
\end{equation}
\end{lemma}

\begin{proof}
For a fixed training sample $D$ and a measurable set $E$ of
predictors, write $K_D(E)=\Pp\{\mathcal A(D)\in E\}$.
Suppose $D$ and $D'$ differ in one record. Put $x=K_D(E)$
and $y=K_{D'}(E)$. Apply \eqref{eq:training-privacy} to $E$
for the ordered pair $(D,D')$ and to $E^c$ for $(D',D)$.
This gives
\[
 x\le e^\alpha y,\qquad 1-y\le e^\alpha(1-x).
\]
Adding gives $(e^\alpha+1)(x-y)\le e^\alpha-1$.
Interchanging $D$ and $D'$ yields
$|x-y|\le(e^\alpha-1)/(e^\alpha+1)=\kappa$. For arbitrary $D,D'$, let $d_{\rm H}(D,D')$ be the number
of positions at which the records differ. Replacing these
records one at a time and applying the triangle inequality gives
\[
 |K_D(E)-K_{D'}(E)|\le\kappa\,d_{\rm H}(D,D').
\]
By the maximal coupling theorem, two records with respective
distributions $P_0$ and $P_1$ can be drawn jointly so that
they differ with probability $\TV(P_0,P_1)$. Taking $n$
independent copies of this pair gives coupled samples
$D\sim P_0^n$ and $D'\sim P_1^n$. Thus
\[
 |(P_0^n\mathcal A)(E)-(P_1^n\mathcal A)(E)|
 =\bigl|\E[K_D(E)-K_{D'}(E)]\bigr|
 \le\kappa\,\E[d_{\rm H}(D,D')]
 =n\kappa\TV(P_0,P_1).
\]
Taking the supremum over $E$ and using the fact that total
variation distance is at most one proves
\eqref{learn:eq:private-coupling}.
\end{proof}

\begin{lemma}[Lower bounds from training privacy]
\label{learn:lem:private-costs}
Fix integers $n,d\ge1$ and a finite $\alpha\ge0$. Let
$t=n\tanh(\alpha/2)$ as in \eqref{learn:eq:scales}.
\begin{enumerate}
\item[(i)] For every finite $\varepsilon\ge0$,
\[
 \mathfrak R_{n,d}(\alpha,\varepsilon)\ge\frac{B(t)}{256}.
\]
\item[(ii)] If $d\ge4$ and $0\le\varepsilon\le\log4$, then
\[
 \mathfrak R_{n,d}(\alpha,\varepsilon)\ge\frac{L_d(t,a)}{960}.
\]
\end{enumerate}
Both bounds hold for Bernoulli targets even when the learner
knows the input marginal.
\end{lemma}

\begin{proof}
Fix $\mathcal A\in\mathfrak A_{\alpha,\varepsilon}$.
In each part, the input marginal is common to all distributions
being compared. Hence \eqref{learn:eq:private-coupling} applies
to the same learner even when this marginal is supplied.
For every $t\ge0$, the definitions in \eqref{learn:eq:scales},
including the values at $t=0$, give
\[
 B(t)=\frac1{\max\{1,t\}^2},\qquad
 L_d(t,a)=\frac{ad}{\max\{d,t\}}.
\]

\emph{(i) Estimation of the target mean.}
Under $P_\pm$, let $H$ be uniform on $[d]$ and independent of
$Y\sim\operatorname{Ber}(1/2\pm h)$, where
\[
 h=\frac1{4\max\{1,2t\}}.
\]
The two Bernoulli means differ by $2h$, so
$\TV(P_+,P_-)=2h$. For the distributions
$\nu_\pm=P_\pm^n\mathcal A$ of the released predictor,
\eqref{learn:eq:private-coupling} gives
\[
 \delta:=\TV(\nu_+,\nu_-)\le2th\le\frac14.
\]
For each possible release $\theta$, define
\[
 L_\pm(\theta)=R_{P_\pm}(Q_\theta,g_\theta)
              -V_\varepsilon(P_\pm;H).
\]
As in the mean-estimation argument in the proof of
Lemma~\ref{learn:lem:ordinary}, $Z$ has the same distribution
under both laws for fixed $\theta$ and is independent of $Y$.
Thus
\[
 L_+(\theta)+L_-(\theta)
 =2\E[(g_\theta(Z)-1/2)^2]+2h^2\ge2h^2.
\]
Let $E=\{\theta:L_+(\theta)\le L_-(\theta)\}$.
Then $L_-(\theta)\ge h^2$ on $E$ and
$L_+(\theta)\ge h^2$ on $E^c$. Since
$\nu_+(E)-\nu_-(E)\le\delta$, we obtain
\[
 \frac{\mathcal E_n(\mathcal A,P_+)+\mathcal E_n(\mathcal A,P_-)}2
 \ge\frac{h^2}{2}\bigl(\nu_+(E^c)+\nu_-(E)\bigr)
 \ge\frac{h^2}{2}(1-\delta)
   \ge\frac{3h^2}{8}.
\]
Since $\max\{1,2t\}\le2\max\{1,t\}$, we have
$h^2\ge B(t)/64$. The worst-case expected excess risk is at
least the displayed average and hence at least $B(t)/256$.

\emph{(ii) Estimation of the sign vector.}
Use the family $P_\omega$ of Lemma~\ref{learn:lem:paired} with
\[
 d_0=\lfloor(d-2)/2\rfloor,\qquad
 h=\frac14,\qquad w=\frac{d_0}{4\max\{d_0,2t\}}.
\]
Since $0<w\le1/4$ and $a\le1$, these choices satisfy
\eqref{learn:eq:paired-conditions}. Let $\Omega$ be uniform on
$\{-1,1\}^{d_0}$. Given $\Omega=\omega$, draw $D\sim P_\omega^n$.
Take $W=\Theta=\mathcal A(D)$ in Lemma~\ref{learn:lem:paired}.
The conditional distribution of $W$ given $\Omega=\omega$
is $\nu_\omega=P_\omega^n\mathcal A$. Fix $i\in\{1,\ldots,d_0\}$ and let $\omega^{(i)}$ be obtained
from $\omega$ by reversing sign $i$. The two distributions of
one record differ only at the two members of pair $i$.
These have total probability $w/d_0$, and at each member the
conditional Bernoulli means differ by $2h$. Hence
\[
 \TV(P_\omega,P_{\omega^{(i)}})=\frac{2wh}{d_0}.
\]
By \eqref{learn:eq:private-coupling},
\[
 \TV(\nu_\omega,\nu_{\omega^{(i)}})
 \le\frac{2twh}{d_0}
 =\frac{t}{8\max\{d_0,2t\}}\le\frac1{16}.
\]
Let $\nu_{i,\pm}$ denote the distribution of $W$ given
$\Omega_i=\pm1$. These distributions are uniform mixtures
of the $\nu_\omega$ with the specified sign. Pairing vectors
that agree in every other coordinate and using convexity of
total variation gives
\[
 \TV(\nu_{i,+},\nu_{i,-})
 \le 2^{-(d_0-1)}\sum_{\omega:\,\omega_i=1}
       \TV(\nu_\omega,\nu_{\omega^{(i)}})
 \le\frac1{16}.
\]
By \eqref{learn:eq:posterior-tv},
$\E[|u_i(W)|]=\TV(\nu_{i,+},\nu_{i,-})\le1/16$ for every $i$.
Lemma~\ref{learn:lem:paired} therefore gives
\[
 \sup_{P\in\mathcal P_d}\mathcal E_n(\mathcal A,P)
 \ge 2^{-d_0}\sum_\omega\mathcal E_n(\mathcal A,P_\omega)
 \ge\frac{awh}{6}=\frac{aw}{24}.
\]
Using $d_0\ge d/5$ and $\max\{d_0,2t\}\le2\max\{d,t\}$ gives
\[
 \frac{aw}{24}
 =\frac{ad_0}{96\max\{d_0,2t\}}
 \ge\frac{ad}{960\max\{d,t\}}=\frac{L_d(t,a)}{960}.
\]
Taking the infimum over learners in \eqref{eq:minimax}
proves both claims.
\end{proof}

\begin{proof}[Lower bound in Theorem~\ref{learn:thm:minimax}]
The proof of \eqref{learn:eq:ordinary-lower} uses only the
query privacy constraint, so the bound also holds for learners
satisfying both privacy constraints. Multiply
\eqref{learn:eq:ordinary-lower} by $8192$ and parts~(i) and~(ii)
of Lemma~\ref{learn:lem:private-costs} by $256$ and $960$,
respectively. Adding the three inequalities and using
\eqref{learn:eq:rate} gives
\[
 S_{n,d}(\alpha,\varepsilon)
 \le(8192+256+960)\mathfrak R_{n,d}(\alpha,\varepsilon)
 \le16384\,\mathfrak R_{n,d}(\alpha,\varepsilon).
\]
Each lower bound allows arbitrary channels satisfying
\eqref{eq:query-privacy} and measurable decoders with values
in $[0,1]$. Each construction uses Bernoulli targets and
a common input marginal within the family of distributions
being compared. Thus the lower bound in \eqref{learn:eq:minimax}
also holds when the learner knows the input marginal.
\end{proof}

\subsection{Zero Privacy Budgets and a Constant Representation}
\label{learn:app:endpoints}

\begin{proof}[Proof of Proposition~\ref{learn:prop:endpoints}]
\emph{Zero training privacy budget.}
Suppose $\alpha=0$. Fix a learner
$\mathcal A\in\mathfrak A_{0,\varepsilon}$ and write
$\Theta=\mathcal A(D)$. Let $P_0$ and $P_1$ have the same input
marginal, with $Y=j$ almost surely under $P_j$ for $j=0,1$.
Since $\kappa=0$, \eqref{learn:eq:private-coupling} gives
$P_0^n\mathcal A=P_1^n\mathcal A$.
The test representation $H$ is independent of $\Theta$ and
has the same distribution under both laws. Hence the prediction
$U=g_\Theta(Z)$ also has the same distribution under both laws. Under $P_j$, the constant prediction $j$ gives
$V_\varepsilon(P_j;H)=0$. Thus
\[
 \frac{\mathcal E_n(\mathcal A,P_0)+\mathcal E_n(\mathcal A,P_1)}2
 =\frac12\E[U^2+(1-U)^2]
 =\frac14+\E[(U-1/2)^2]  \ge\frac14.
\]
The worst-case expected excess risk is at least this average.
A fixed one-output predictor with decoder value $1/2$ satisfies
both privacy constraints and has squared error at most $1/4$
for every $Y\in[0,1]$. Therefore
$\mathfrak R_{n,d}(0,\varepsilon)=1/4$.

\emph{Zero query privacy budget or a constant representation.}
Suppose $\varepsilon=0$ or $d=1$. In the first case,
\eqref{eq:query-privacy} in both directions gives
$Q(\cdot\mid h)=Q(\cdot\mid h')$ for all $h,h'\in[d]$.
In the second case, $H$ has only one possible value.
In either case, for every fixed admissible predictor $(Q,g)$,
$Z$ is independent of $Y$. Expanding around $\mu=\E[Y]$ gives
\[
 R_P(Q,g)=\Var(Y)+\E[(g(Z)-\mu)^2].
\]
The constant prediction $\mu$ therefore attains
$V_\varepsilon(P;H)=\Var(Y)$. For a learner that releases
a one-output predictor with decoder value $\widetilde\mu$,
the expected excess risk is $\E[(\widetilde\mu-\mu)^2]$. Write $t=n\kappa$ as in \eqref{learn:eq:scales}.
The mean-estimation bounds in part~(i) of
Lemma~\ref{learn:lem:ordinary} and part~(i) of
Lemma~\ref{learn:lem:private-costs} give
\[
 \mathfrak R_{n,d}(\alpha,\varepsilon)
 \ge\max\left\{\frac1{128n},\frac{B(t)}{256}\right\}
 \ge\frac{n^{-1}+B(t)}{384}.
\]
For the upper bound, use a one-output channel, which satisfies
\eqref{eq:query-privacy} for every $\varepsilon\ge0$.
If $t<1$, take $\widetilde\mu=1/2$. Then $B(t)=1$ and the
expected excess risk is at most $1/4$. If $t\ge1$, then $\alpha>0$. Set $\bar\alpha=\min\{1,\alpha\}$
and define
\[
 \overline Y=\frac1n\sum_{i=1}^nY_i,\qquad
 \widetilde\mu=\clip_{[0,1]}(\overline Y+\xi),\qquad
 \xi\sim\Lap\!\left(\frac1{n\bar\alpha}\right),
\]
where $\xi$ is independent of $D$. Replacing one complete
record changes $\overline Y$ by at most $1/n$. The Laplace
mechanism therefore satisfies pure $\bar\alpha$-central
differential privacy. Clipping preserves this guarantee,
and $\bar\alpha\le\alpha$. Clipping cannot increase the squared error since $\mu\in[0,1]$.
By independence and $\E[\xi]=0$,
\[
 \E[(\widetilde\mu-\mu)^2]
 \le\E[(\overline Y+\xi-\mu)^2]
 =\frac{\Var(Y)}n+\frac2{(n\bar\alpha)^2}
 \le\frac1{4n}+2B(t),
\]
where $\Var(Y)\le1/4$, $n\bar\alpha\ge n\kappa=t$, and
$B(t)=t^{-2}$ for $t\ge1$.
The bounds hold uniformly over $\mathcal P_d$. Thus for all $t\ge0$,
$\mathfrak R_{n,d}(\alpha,\varepsilon)\le2(n^{-1}+B(t))$.
Together with the lower bound, this proves the stated order
in both cases.
\end{proof}
\section{Experimental Protocol and Additional Diagnostics}
\label{app:empirical}

This appendix gives the calculations of minimum private prediction
error, the simulation protocol, privacy accounting for the compared
methods, and measurements of running time and memory use for the
experiments in Section~\ref{sec:experiments}.

\subsection{Exact Calculation of Minimum Private Prediction Errors}

For the recorded rational distributions and rational privacy
ratios $r=e^\varepsilon$, the calculation enumerates each
partition of the at most four representation values into
nonempty groups once, including partitions whose groups are
not consecutive in conditional-mean order. The enumeration is
performed separately for $H$ and $T(H)$.
Each partition defines randomized response on the index of the
group containing the input, as in \eqref{rep:eq:rr}, followed by
the conditional-mean decoder $g(z)=\E[Y\mid Z=z]$ under the known
distribution. The resulting risks are computed with exact
rational arithmetic. For $\varepsilon>0$, parts~(i)--(iii) of
Lemma~\ref{rep:lem:finite} ensure that the enumerated predictors
include an optimal private predictor. At $\varepsilon=0$, the
one-group partition attains $\Var(Y)$.

A separate dynamic program over partitions that are consecutive
in conditional-mean order uses 64-bit floating-point (float64)
arithmetic to approximate the same minimum errors.
There are 930 combinations of a distribution, summary, and query
privacy budget. Comparing the results for both $H$ and $T(H)$
gives 1,860 comparisons.
After conversion of the rational results to float64, the largest
absolute discrepancy between the two calculations of optimized
explained variance is $2.78\times10^{-17}$. The float64 estimate of $\Delta_\varepsilon(T;P)$ subtracts the
optimized explained variance using $T(H)$ from that using $H$.
The numerical diagnostic marks this difference as unresolved
when its absolute value is at most
\[
 64\epsilon_{\mathrm{mach}}\max\{1,\E[Y^2]\},
 \qquad \epsilon_{\mathrm{mach}}=2^{-52}.
\]
Nine cases have strictly positive exact deficiency but are
unresolved by this criterion. These deficiencies are plotted
using floating-point conversions of their exact rational values.

A separate diagnostic examines the number of outputs among optimal
randomized-response partitions. It uses $H\in[4]$,
$p_i=\Pp(H=i)$, and
$Y\mid H=i\sim\operatorname{Ber}(m_i)$, where
\[
 (p_1,p_2,p_3,p_4)=(3/10,1/5,1/5,3/10),\qquad
 (m_1,m_2,m_3,m_4)=(0,1/2,1/2,1).
\]
For $e^\varepsilon=1,5/4,3/2,2,3,4$, the fewest outputs among
optimal randomized-response partitions are $1,2,2,2,2,3$,
respectively.
At $e^\varepsilon=4$, the partition
$\{1\},\{2,3\},\{4\}$ attains
$V_{\log4}(P;H)=163/760$.
The smallest risk among randomized-response partitions with
at most two outputs is $127/589$.
The increase caused by this restriction is therefore
\[
 \frac{127}{589}-\frac{163}{760}=\frac{27}{23560}.
\]
This diagnostic was added after inspection of the experimental
design and is not included in the 1,860 comparisons above.

\subsection{Configuration Grid and Methods}

The main protocol was saved before the learning simulations were run.
For each configuration, $p_i=\Pp(H=i)$ and
$Y\mid H=i\sim\operatorname{Ber}(m_i)$.
All tested values of $d$ are powers of two.
For $j\in\{0,\ldots,d-1\}$, $\pi_d(j)$ is the integer obtained
by reversing the $\log_2d$ binary digits of $j$, including leading
zeros. The balanced family is defined by
\[
 p_i=\frac1d,\qquad
 m_i=0.05+\frac{0.90\,\pi_d(i-1)}{d-1},
 \qquad i\in[d].
\]
Its four sweeps vary one parameter at a time over
\begin{align*}
 n&\in\{128,256,512,1024,2048,4096,8192,16384\},\\
 d&\in\{4,8,16,32,64\},\\
 \alpha&\in\{0,0.05,0.1,0.25,0.5,1\},\\
 \varepsilon&\in\{0,0.1,0.25,0.5,\log2,1,\log4\},
\end{align*}
with the other parameters fixed at
$(n,d,\alpha,\varepsilon)=(2048,16,1,\log4)$.
Training samples for different configurations are drawn
independently, including repeated default settings in different
sweeps, so their Monte Carlo estimates need not coincide. The uneven family has
\[
 p_i=\frac{i^{-1.3}}{\sum_{j=1}^{32}j^{-1.3}},
 \qquad
 m_i=0.02+\frac{0.36\,\pi_{32}(i-1)}{31},
 \qquad i\in[32].
\]
It uses $n\in\{128,512,2048,8192\}$ with
$(\alpha,\varepsilon)=(0.25,\log2)$.
Its target mean and minimum private prediction error satisfy
\[
 \mu\approx0.1306350949,\qquad
 V_{\log2}(P;H)\approx0.1125124219.
\]
The 26 balanced configurations, four uneven configurations, and
20 local-alternative configurations described below give
50 configurations in total.

The noise scales below apply for $\alpha>0$, with
$\bar\alpha=\min\{1,\alpha\}$.
At $\alpha=0$, the five methods with training privacy return
a one-output channel with decoder value $1/2$.
The method without training privacy continues to fit the
empirical distribution.
All partition optimizations use the ordered dynamic program
\eqref{learn:eq:dp}, with nondecreasing conditional-mean decoder
values and without the additional output cap $K_\varepsilon$.

\emph{Pilot and calibration.}
This method uses the pilot scores, calibration moments, and
histogram repair in Section~\ref{learn:sec:algorithm}.
The fixed split assigns the first $n_1=\lfloor n/2\rfloor$
records to the pilot and the remaining $N=\lceil n/2\rceil$
records to calibration, with the privacy allocation specified
there.
When calibration is performed with $\varepsilon>0$, the
recorded implementation searches all $1\le k\le d_s$, where
$d_s$ is the number of distinct pilot scores with positive
probability under the sanitized calibration law.
Lemma~\ref{learn:lem:ordered} shows that restricting this search
to $k\le\min\{d_s,K_\varepsilon\}$ preserves the minimum risk
under that law in exact arithmetic.

\emph{Private histogram.}
This method uses all $n$ records to compute
\[
 \widehat z^{\mathrm{all}}_{i0}
 =\frac1n\sum_{\ell=1}^n(1-Y_\ell)\ind\{H_\ell=i\},
 \qquad
 \widehat z^{\mathrm{all}}_{i1}
 =\frac1n\sum_{\ell=1}^nY_\ell\ind\{H_\ell=i\},
 \qquad i\in[d].
\]
The vector of $2d$ entries has replacement $\ell_1$ sensitivity
$2/n$.
The method adds independent $\Lap(2/(n\bar\alpha))$ noise to
each entry, clips negative entries to zero, and divides the
entire array by its total mass.
If all clipped entries are zero, the resulting law assigns
probability $1/(2d)$ to each $(i,b)\in[d]\times\{0,1\}$.
The method orders representation values by their conditional
target means under this law and optimizes the channel and decoder
over consecutive groups in that order.
A representation value with zero probability under the law
receives score $1/2$.

\emph{Private constant mean.}
The sample target mean has replacement sensitivity $1/n$.
The method adds independent $\Lap(1/(n\bar\alpha))$ noise to
$n^{-1}\sum_{\ell=1}^nY_\ell$ and clips the result to $[0,1]$.
It returns a one-output channel whose decoder equals this
clipped estimate.

\emph{Without separate mean.}
This method uses the same private pilot and the same two
training blocks as pilot and calibration.
It allocates the full calibration budget $\bar\alpha$ to the
calibration fractional histogram, adding independent
$\Lap(2/(N\bar\alpha))$ noise to each entry.
The histogram is clipped and normalized using the rule for
the private histogram method, including its uniform fallback.
The channel and decoder are then fitted under this law using
the pilot-score order.
Thus the comparison changes both target-mean estimation and
the allocation of the calibration privacy budget.

\emph{Fixed index order.}
This method discards the pilot block and uses the original
$N$ calibration records.
It estimates the calibration histogram and target mean using
\eqref{learn:eq:calibration-noise} and applies the histogram
repair in Section~\ref{learn:sec:algorithm}.
It fits the channel and decoder over partitions into
consecutive groups in the numerical order $1,\ldots,d$.

\emph{Fit without training privacy.}
This method uses the full-sample empirical law with probabilities
$\widehat z^{\mathrm{all}}_{ib}$, without adding training noise.
It uses the conditional-mean ordering and optimization described
for the private histogram method.
Its fitted channel satisfies the query privacy constraint. Every fitted query channel is defined on all of $[d]$, including
representation values absent from the training sample.
At $\varepsilon=0$, each fitted channel has one output with the
corresponding mean estimate as decoder; the data-independent
fallbacks remain as specified above.
Under exact arithmetic and the stated noise distributions,
each of the five methods with training privacy satisfies pure
$\alpha$-central differential privacy when released individually,
and every realized query channel satisfies pure
$\varepsilon$-local differential privacy.
The experiments use float64 arithmetic and public simulation
seeds for reproducibility. Their numerical and timing diagnostics
do not certify privacy for a finite-precision implementation
or for releasing all compared fits jointly.

\subsection{Uncertainty and Validation}

Each fixed configuration uses 256 independently drawn training
data sets, each containing $n$ records.
Within each replicate, all methods use the same data set, and
their random-number generators are initialized with the same
noise seed.
For one method and configuration, $\bar x$ and $s_x^2$ denote
the sample mean and unbiased sample variance of the 256
population risks evaluated by \eqref{exp:eq:risk}.
The approximate pointwise 95\% Monte Carlo interval is
\[
 \bar x\pm t_{0.975,255}\frac{s_x}{\sqrt{256}},
\]
where $t_{0.975,\nu}$ denotes the $0.975$ quantile of the
Student-$t$ distribution with $\nu$ degrees of freedom.
The same formula is applied to per-fit excess risks.
For paired comparisons, it is applied to the 256 within-replicate
risk differences, computed as comparator risk minus the risk
of pilot and calibration. Positive differences therefore favor
pilot and calibration.
These intervals quantify uncertainty over training samples and
fitting randomness; \eqref{exp:eq:risk} already averages over
the test pair and the randomized query output.
No correction for multiple comparisons is applied.

For the local-alternative plots, sample moments are computed
separately for each sign, after any reported normalization.
The two signs use independently generated training data sets.
The sign-specific means $\bar x_\pm$ and sample variances
$s_\pm^2$ are each based on 256 fits.
The equally weighted estimate and its estimated standard error are
\[
 \bar x=\frac{\bar x_-+\bar x_+}{2},\qquad
 v_\pm=\frac{s_\pm^2}{256},\qquad
 \widehat{\operatorname{SE}}=\frac{\sqrt{v_-+v_+}}{2}.
\]
When $v_-+v_+>0$, the interval is
$\bar x\pm t_{0.975,\nu}\widehat{\operatorname{SE}}$, with
Welch--Satterthwaite degrees of freedom
\[
 \nu=\frac{(v_-+v_+)^2}{v_-^2/255+v_+^2/255}.
\]
When both variances vanish, the reported interval has zero
half-width.

The raw results contain exactly one record for each of the
76,800 expected combinations of configuration, replicate,
and method.
A separate validation routine recomputed all 300 method summaries
and 250 paired comparisons from the raw records.
For the 20 local-alternative configurations, the numerically
computed minimum private prediction errors differ from
\eqref{exp:eq:local_minimum_error} by at most
$2.78\times10^{-17}$. For 72 separate validation fits, the largest absolute difference
between \eqref{exp:eq:risk} and the direct Bernoulli loss sum
\[
 \sum_{i=1}^d\sum_{z=1}^k
 p_i\widehat Q(z\mid i)
 \left[
 m_i\bigl(1-\widehat g(z)\bigr)^2
 +(1-m_i)\widehat g(z)^2
 \right]
\]
is at most $1.12\times10^{-16}$.

Numerical checks evaluate the sensitivity bounds on selected
record replacements and the query privacy inequalities, within
floating-point tolerance, on all declared representation values
for the fitted channels examined.
The general guarantees for the ideal algorithms follow from
Proposition~\ref{learn:prop:algorithm} and the privacy accounting
above: training privacy holds for all neighboring training data
sets for the five methods subject to this constraint, and query
privacy holds for all input pairs for every realized channel
of all six methods.

\subsection{Local Alternatives and Error Decomposition}
\label{exp:app:local_alternatives}

The experiments use $\alpha=1$, $\varepsilon=\log2$, and
joint distributions $P_\theta$ on $[4]\times\{0,1\}$.
For $|\theta|\le1/16$, the distribution $P_\theta$ is defined by
$\Pp_{P_\theta}(H=i)=p_i$ and
$Y\mid H=i\sim\operatorname{Ber}(m_{\theta,i})$, where
\[
 \begin{aligned}
 (p_1,p_2,p_3,p_4)&=(1/3,1/6,1/6,1/3),\\
 (m_{\theta,1},m_{\theta,2},m_{\theta,3},m_{\theta,4})
 &=(1/4,1/2+\theta,1/2+\theta,3/4).
 \end{aligned}
\]
The tested parameters are
\[
 \theta=\pm\frac{\eta}{\sqrt n},\qquad
 \eta\in\{1/2,1\},\qquad
 n\in\{256,1024,4096,16384,65536\}.
\]
The marginal target mean and variance are
\[
 \mu_\theta=\frac12+\frac{\theta}{3},\qquad
 \Var_{P_\theta}(Y)=\frac14-\frac{\theta^2}{9}.
\]
States $2$ and $3$ have the same conditional target mean.
Lemma~\ref{rep:lem:finite} therefore provides an optimal
predictor whose assignment partitions the three distinct
conditional means into consecutive groups. Each of these
conditional means has probability $1/3$.
With group labels $0,1$, the two binary assignments are
\[
 b_L=(0,1,1,1),\qquad b_R=(0,0,0,1),
\]
where entry $i$ is the group index selected at $H=i$ before
randomized response.
For each assignment, the decoder predicts the conditional
target mean given the randomized output under $P_\theta$.
By \eqref{rep:eq:explained_variance}, the corresponding
reductions in risk relative to constant prediction
$\mu_\theta$ are
\[
 \Phi_L(\theta)=\frac{(3+4\theta)^2}{2880},\qquad
 \Phi_R(\theta)=\frac{(3-4\theta)^2}{2880}.
\]
The partition $\{1\},\{2,3\},\{4\}$ has reduction
$\Phi_3(\theta)=1/384+\theta^2/72$, and the one-group partition
has reduction zero.
Since
\[
 \max\{\Phi_L(\theta),\Phi_R(\theta)\}-\Phi_3(\theta)
 =\frac{1+16|\theta|-16\theta^2}{1920}>0
 \qquad (|\theta|\le1/16),
\]
the minimum private prediction error is
\begin{equation}\label{exp:eq:local_minimum_error}
 V_{\log2}(P_\theta;H)
 =\frac14-\frac{\theta^2}{9}
  -\frac{(3+4|\theta|)^2}{2880}.
\end{equation}
The assignment $b_L$ is optimal for $\theta>0$, and $b_R$ is
optimal for $\theta<0$; they tie at $\theta=0$.
The tested laws approach this tie as $n$ increases.
Using the assignment optimal for the other sign, with its
conditional-mean decoder computed under the current law
$P_\theta$, gives excess risk
\[
 |\Phi_L(\theta)-\Phi_R(\theta)|=\frac{|\theta|}{60}.
\]

For a realized fitted predictor $(\widehat Q,\widehat g)$ from
the compared methods, $k$ denotes its number of query outputs.
The following calculation treats the channel and decoder as
fixed. Its randomized-response channel is
$\varepsilon$-locally private and every output has positive
probability under the simulation law $P$.
With $(H,Y)\sim P$ and
$Z\mid(H,Y)\sim\widehat Q(\cdot\mid H)$, its population
conditional-mean decoder is
\[
 g_{P,\widehat Q}(z)=\E[Y\mid Z=z],
 \qquad z=1,\ldots,k.
\]
This decoder minimizes squared error with $\widehat Q$ fixed.
Since $\E[Y-g_{P,\widehat Q}(Z)\mid Z]=0$, the cross term
vanishes when squared loss is expanded around
$g_{P,\widehat Q}(Z)$. Therefore
\begin{equation}\label{exp:eq:decomposition}
\begin{aligned}
 R_P(\widehat Q,\widehat g)-V_\varepsilon(P;H)
 &=R_P(\widehat Q,g_{P,\widehat Q})-V_\varepsilon(P;H)\\
 &\quad+\E_{(H,Y)\sim P}
 \left[
 \E_{Z\sim\widehat Q(\cdot\mid H)}
 \left[\bigl(\widehat g(Z)-g_{P,\widehat Q}(Z)\bigr)^2\right]
 \right].
\end{aligned}
\end{equation}
The first term on the right is the excess risk remaining after
optimizing the decoder for the fitted channel; we call it the
channel component.
The second term is the additional error from using
$\widehat g$ instead of $g_{P,\widehat Q}$; we call it the
decoder component. Both terms are nonnegative.

This diagnostic was added after inspection of the original
learning curves. It uses the known simulation law $P$ to
evaluate the two components for the existing fitted predictors.
The population decoder is used only in this evaluation.
The diagnostic regenerates 15,360 existing fits from their
original data and noise seeds: 20 configurations, 256 replicates
per configuration, and three methods---pilot and calibration,
private histogram, and fitting without training privacy.
These replays add no independent training data sets or fitting
replicates.
Every replayed risk and minimum private prediction error is
numerically identical to its stored floating-point value.
The largest absolute residual in \eqref{exp:eq:decomposition}
is at most $6.25\times10^{-17}$.
All replayed channels have two outputs. Their assignments
include the assignment optimal for the current sign, the
assignment optimal for the other sign, and other binary
partitions. Assignments are compared up to relabelling of
the output indices.

For $\eta=1$, the plotted components are multiplied by
$\sqrt n/a$, where $a=\tanh^2(\varepsilon/2)=1/9$.
Each estimated mean gives equal weight to the two signs,
using 256 fits per sign.
For pilot and calibration, the estimated normalized channel
component is $0.05779$ at $n=256$ and $0.04580$ at $n=65536$.
The corresponding decoder components are $0.41492$ and
$0.01866$, respectively.
The decoder component therefore accounts for most of the
decrease in estimated normalized total excess between these
two sample sizes.
These plots concern the specified distributions at the tested
sample sizes; they do not determine a limiting normalized
channel component or a minimax exponent.

\begin{figure}[t]
\centering
\includegraphics[width=\linewidth]{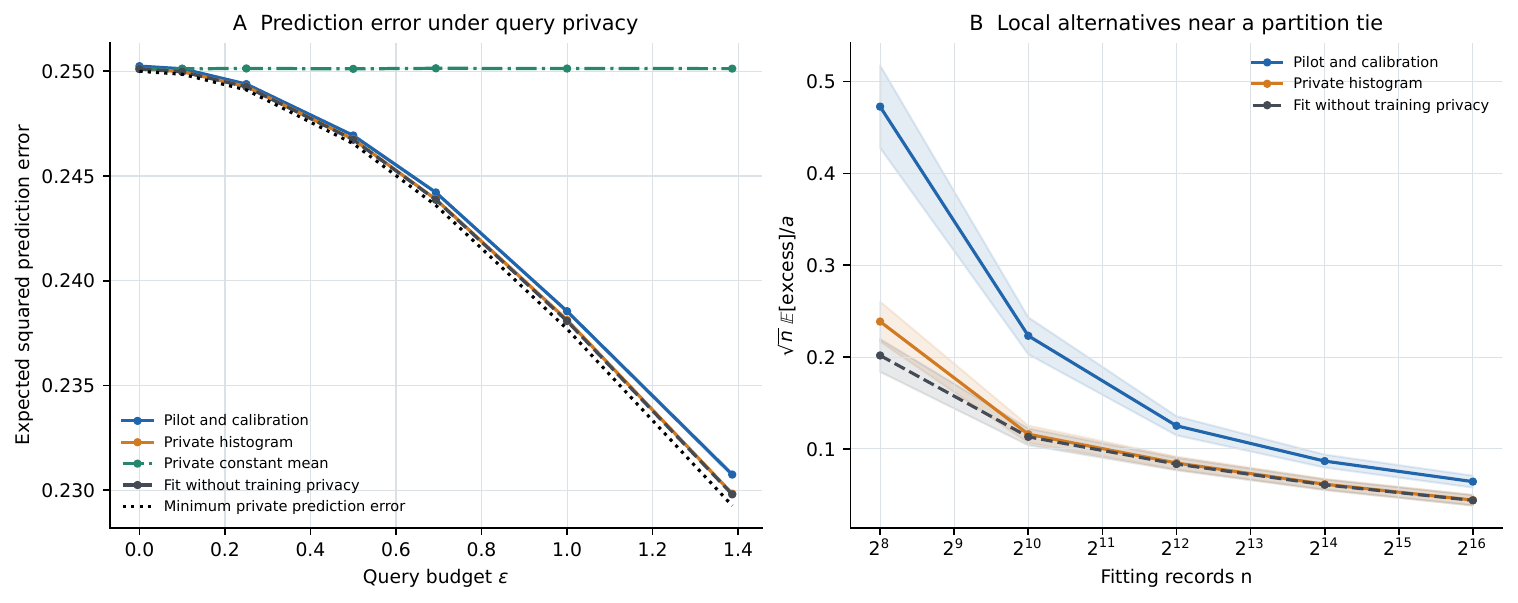}
\caption{Prediction error and local alternatives.
Left: estimated expected squared prediction error on the
balanced family as $\varepsilon$ varies, with
$n=2048$, $d=16$, and $\alpha=1$. The dotted curve is
$V_\varepsilon(P;H)$, and each method point averages 256 fits.
Right: estimated expected total excess risk for the
$\eta=1$ local alternatives, multiplied by $\sqrt n/a$,
with $\alpha=1$, $\varepsilon=\log2$, and $a=1/9$.
Each point gives equal weight to the two signs, with 256 fits
per sign. The distributions in the right panel vary with $n$.
Bands are approximate pointwise 95\% Monte Carlo confidence
intervals.}
\label{exp:fig:absolute}
\end{figure}

\begin{figure}[t]
\centering
\includegraphics[width=\linewidth]{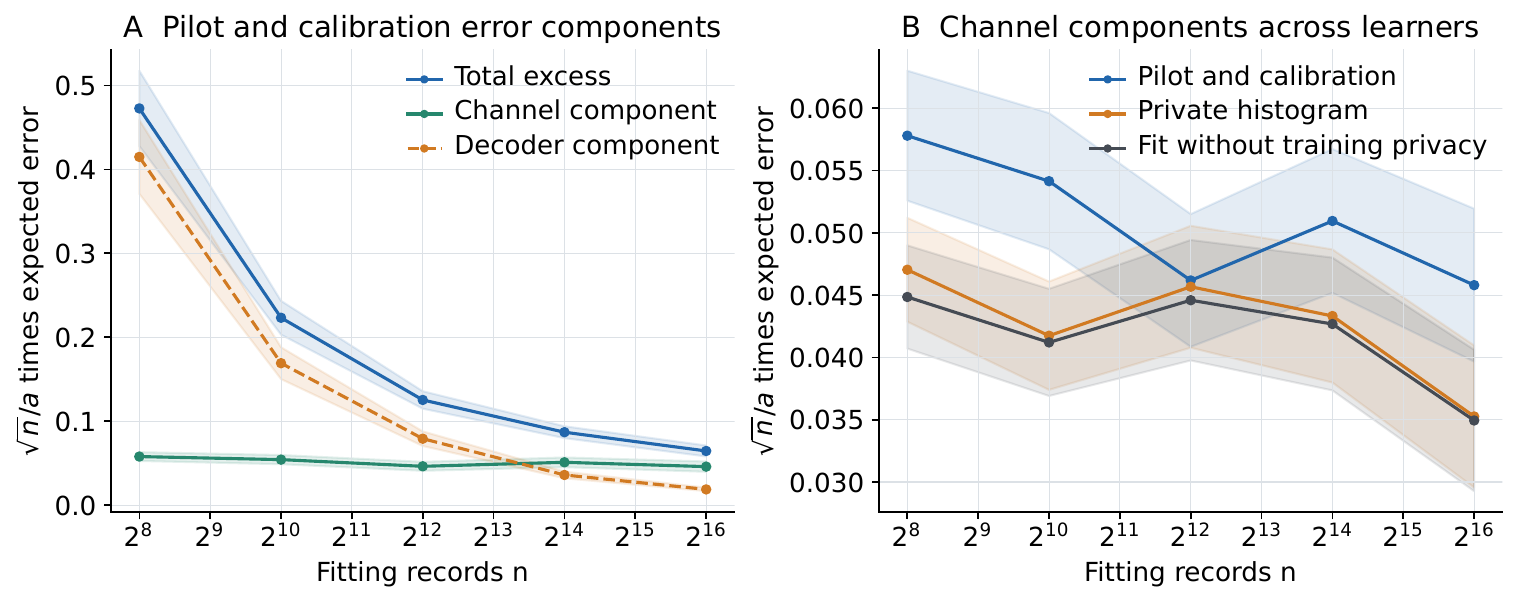}
\caption{Decomposition of excess risk for the local alternatives.
Left: estimated mean total excess risk and the channel and
decoder components in \eqref{exp:eq:decomposition} for pilot
and calibration.
Right: estimated mean channel component for pilot and
calibration, private histogram, and fitting without training
privacy.
Both panels use $\eta=1$, $\alpha=1$, and
$\varepsilon=\log2$; all quantities are multiplied by
$\sqrt n/a$, with $a=1/9$.
Each point gives equal weight to the two signs, using 256
replayed fits per sign.
Bands are approximate pointwise 95\% Monte Carlo confidence
intervals.}
\label{exp:fig:decomposition}
\end{figure}

\subsection{Fitting Time and Memory Allocation}

Separate serial benchmarks compare pilot and calibration with the
private histogram method on the balanced family, with
$n=8192$, $\alpha=1$, $\varepsilon=\log4$, and
\[
 d\in\{4,8,16,32,64,128\}.
\]
For each $d$, both methods and all repetitions use the same
generated training sample.
Each method has one discarded warm-up, nine timed fitting calls,
and one separate fitting call with memory tracing.
The timings measure elapsed fitting time and exclude data generation.
The memory measurement is the peak allocation recorded by Python's
\texttt{tracemalloc} during the separate call.
It excludes allocations made before tracing begins and does not
measure total resident process memory. The recorded environment is Linux x86\_64, Python 3.12.14,
NumPy 2.3.5, SciPy 1.17.0, and Matplotlib 3.10.8.
For pilot and calibration, the median fitting times are
$2.51$ ms at $d=16$, $40.85$ ms at $d=64$, and
$203.32$ ms at $d=128$.
The peak traced allocation at $d=128$ is approximately
$25.11$ MiB.
Both recorded implementations search without the output-count cap
$K_\varepsilon$ in Proposition~\ref{learn:prop:algorithm}.
The capped search was not benchmarked.
The timing and allocation diagnostics are not included in the
private predictor release.
\begin{figure}[t]
\centering
\includegraphics[width=\linewidth]{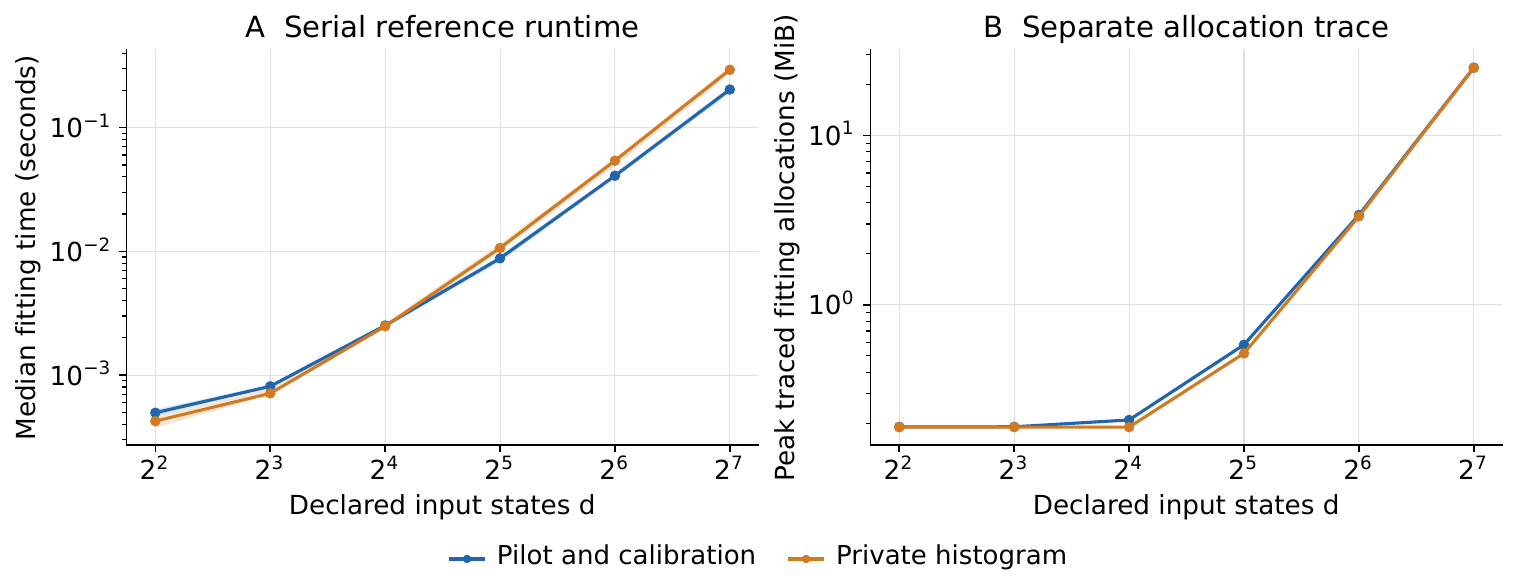}
\caption{Fitting time and memory allocation for pilot and calibration
and the private histogram method, using the original implementations
without the output-count cap.
Both panels use the balanced family with $n=8192$, $\alpha=1$,
and $\varepsilon=\log4$.
Left: median elapsed fitting time over nine serial repetitions;
bands extend from the first to the third quartile.
Right: peak traced allocation from one separate fitting call for
each method and representation size.
Data generation is excluded from the timings, and traced allocation
does not measure total resident process memory.}
\label{exp:fig:runtime}
\end{figure}

\begin{table}[t]
\centering
\begin{tabular}{@{}rrr@{}}
\toprule
Input states & Median fit time (ms) & Peak traced allocation (MiB)\\
\midrule
4 & 0.496 & 0.190\\
8 & 0.811 & 0.190\\
16 & 2.514 & 0.209\\
32 & 8.777 & 0.581\\
64 & 40.846 & 3.389\\
128 & 203.316 & 25.107\\
\bottomrule
\end{tabular}

\caption{Pilot and calibration using the original implementation
without the output-count cap.
Fitting times are medians over nine serial repetitions, and each
peak traced allocation comes from one separate fitting call.
The balanced family, privacy budgets, and sample size are the same
as in Figure~\ref{exp:fig:runtime}.}
\label{exp:tab:runtime}
\end{table}

\emph{Reproduction materials.}
The protocol, code, recorded numerical results, exact calculations
of minimum private prediction error, figures, source hashes, and
reproduction instructions are available in the
\href{https://github.com/MohitKumarRostock/optimal-private-representations}{\emph{Optimal Private Representations}}
repository, version~0.1.0, commit~\href{https://github.com/MohitKumarRostock/optimal-private-representations/tree/307c586f4be26fa7c53602b7742975b7f74279d8}{\texttt{307c586f4be2}}.
All training samples are synthetic, and the random seeds are fixed
and public.

\FloatBarrier
\bibliography{references}
\end{document}